\documentclass{article}

\usepackage{txie}

\usepackage{tikz}
\usepackage{titletoc}
\usepackage{tablefootnote}
\usetikzlibrary{arrows.meta,positioning,calc}

\usepackage{color-edits}
\usepackage[bottom]{footmisc} 
\usepackage{bm}
\addauthor[Tengyang]{tx}{teal}
\addauthor[Sarina]{sx}{orange}

\newcommand{\Lempd}{\hL_\cD}
\newcommand{\MinimaxWarmupM}{M_{\theta,p,3}}
\newcommand{\MinimaxM}{M_{\theta,\mathbf p,N+2}}
\newcommand{\fqiM}{M_{fqi}}
\newcommand{\hvarStar}{h_p^{\ell^\star,\varsigma^\star}}

\allowdisplaybreaks

\title{Closing the Horizon Gaps in Sample-Efficient \\ Offline Reinforcement Learning with Function Approximation}
\author{
  Sarina Xi \qquad Tengyang Xie \\[2pt]
  University of Wisconsin--Madison \\
  \small\texttt{\{sarina.xi, tx\}@cs.wisc.edu}
}
\date{}
\begin{document}
\maketitle
\begin{abstract}
Sample-efficient offline reinforcement learning with function approximation has attracted growing interest. However, how its sample complexity depends on the horizon remains unsettled. For a $\gamma$-discounted Markov decision process with effective horizon $H\ldef1/(1-\gamma)$, under representational and distributional assumptions that allow polynomial sample complexity, the known bounds range from $H$ to $H^4$ for an $\veps\Vmax$-optimal policy, where $\Vmax\ldef\Rmax H$. The two benchmark guarantees are $H^2$ for MSBO and $H^4$ for fitted $Q$-iteration (FQI), while the tightest lower bound is linear in $H$, inherited from the tabular setting. These gaps raise the question of what underlies such horizon differences. We show that one factor of $H$ is information-theoretic and is from offline data access under function approximation, and two more arise from using the last iterate policy of non-convergent FQI iterates. Concretely, under a realizable and Bellman complete function class, and concentrability:
\begin{itemize}
    \item Under function approximation, sample complexity linear in $H$ is sufficient for a learner with generative data access, as in the tabular setting. However, a learner with only i.i.d offline data needs $\Omega(H^2\ln(1/\delta)/\veps^2)$ samples, matching the guarantee of MSBO. This holds even for a class with only two candidate functions. The gap arises as sparse offline data can hide the informative states, which generative access reveals through repeated sampling. 
    \item FQI with its standard output, the stationary greedy policy of its last iterate, has worst-case sample complexity $\Omega(H^4\ln(1/\delta)/\veps^2)$, thus its known guarantee is tight. Our assumptions rule out typical sources of non-convergence in the literature. We show that under exact empirical risk minimization, sampling noise \textit{alone} can sustain a non-convergent cycle with large drift between the Bellman targets, leading to the extra $H^2$. A known non-stationary reverse-order policy built from the same iterates removes this drift and attains the $H^2$ dependence of MSBO.
\end{itemize}

\end{abstract}
\addtocontents{toc}{\protect\setcounter{tocdepth}{-10}}
\section{Introduction}
Sample-efficient learning is key for applying reinforcement learning (RL) in domains where environment interaction is costly, risky, or difficult to obtain, such as healthcare \citep{komorowski2018, gottesman2019, yu2021} and robotics \citep{levine2018, kalashnikov2018}. In such settings, the amount of data required to learn a near-optimal policy with high probability, its sample complexity, can determine whether learning is feasible. The same constraints also render active exploration impractical, motivating offline RL, which learns from a fixed dataset of previously collected transitions. Moreover, practical settings often have large state spaces, making it necessary to use function approximation, which enables generalization across states and actions through a function class, as many deep RL methods do with neural networks. 

A substantial body of work has investigated \textit{when} and \textit{how} offline RL with function approximation admits polynomial finite-sample guarantees. This line of work has shown that such guarantees in a $\gamma$-discounted Markov decision process (MDP) requires both representational assumptions on the function class $\cF$ and distributional assumptions on the data \citep{munos2003, munos2007, munos2008, antos2008, chen2019, xie2021, zanette2021, foster2022}. Standard assumptions include realizability and Bellman completeness of $\cF$, and concentrability, which bounds the mismatch between the data distribution and the distributions induced by candidate policies. Although these assumptions idealize practical settings and the resulting worst-case guarantees need not directly predict empirical performance, such analyses provide a framework for isolating the sources of hardness in offline RL. An unresolved issue is how exactly the sample complexity depends on the effective horizon, $H\ldef1/(1-\gamma)$.

In particular, there are two guarantees, corresponding to different algorithms. Both guarantee an $\veps\Vmax$-optimal policy using $n = O\bigl(C \log(|\cF|/\delta)\cdot H^{p}/\veps^2\bigr)$ samples with probability $1-\delta$ \citep{chen2019, xie2020}, where $C$ is the concentrability coefficient.\footnote{\label{footnote:1}The occupancy-based coefficient of \citet{xie2020} is bounded by the per-step coefficient of \citet{chen2019}; both bounds hold as stated with the latter.} \citet{xie2020} show that the minimax Bellman-residual method MSBO, which minimizes an estimate of the Bellman error of each candidate function in the minimax form of \citet{antos2008}, achieves $H^2$ dependence.\footnote{\citet{xie2020} also analyze MABO, which attains the same horizon dependence but replaces completeness with a realizable class of importance weights. Since this is a different set of assumptions, we state our comparisons through MSBO.} Before that, \citet{chen2019} had established an $H^4$ dependence for fitted Q-iteration (FQI), one of the most widely studied algorithms in this setting, which regresses onto bootstrapped targets computed from its previous iterate and outputs the greedy policy of its last iterate. For the lower bound, the tightest known result is linear in $H$. It is inherited from the tabular setting, with offline or a generative data model, where the minimax sample complexity is $\tilde\Theta(|\cS||\cA| H/\veps^2)$ for a state space $\cS$ and an action space $\cA$ \citep{azar2013, sidford2018, agarwal2020, li2020}.\footnote{This is usually presented as $\tilde\Theta(|\cS||\cA|H^3/\epsilon^2)$ for an $\epsilon$-optimal policy; substituting $\epsilon = \veps\Vmax$ gives the stated form.} The horizon dependence thus ranges from $H$ to $H^4$. This raises the question of whether these gaps reflect fundamental barriers or are artifacts of statistical analysis.

\paragraph{Contributions} We close two horizon gaps under function approximation, assuming realizability, completeness, and concentrability. With generative data access, we establish an upper bound linear in $H$; for offline data, we prove two lower bounds matching existing guarantees. \cref{tab:summary} summarizes our results and prior work. The factor of $H$ separating the generative and offline settings is information-theoretic; the additional factor of $H^2$ is specific to the last-iterate output of FQI.

\begin{table}[ht]
\centering
\small
\setlength{\tabcolsep}{4pt}
\begin{tabular}{@{}lllll@{}}
\toprule
Class & Data & Learner & Upper bound & Lower bound \\
\midrule
Tabular & Generative & Any & $H$\tablefootnote{Per state-action pair.} \citep{azar2013,li2020} & $H$ \citep{azar2013} \\
Tabular & Offline & Any & $H$\tablefootnote{Has a factor of $\abs\cS C^\star$ under single-policy coverage $C^\star$.} \citep{li2024} & $H$ \citep{rashidinejad2022} \\
\midrule
FA\tablefootnote{FA rows have guarantees that depend on $C$ and $\ln\abs\cF$ instead of $\abs\cS$, with $C$ held constant and factors of $\ln\abs\cF$ suppressed.} & Generative & Any & $\bm{H}$ (\cref{thm:generative}) & $\bm{H}$ (\cref{sec:minimax_warmup}) \\
FA & Offline & Any & $H^2$ \citep[MSBO;][]{xie2020} & $\bm{H^2}$ (\cref{thm:minimax}) \\
FA & Offline & FQI, last-iterate & $H^4$ \citep{chen2019} & $\bm{H^4}$ (\cref{thm:fqi}) \\
FA & Offline & FQI, non-stationary & $H^2$ \citep{jiang2023fqi} & $\bm{H^2}$ (\cref{thm:minimax}) \\
\bottomrule
\end{tabular}
\caption{Sample complexity $H$ dependence for an $\veps\Vmax$-optimal policy; FA denotes function approximation. The lower bounds are worst-case and attained on different instances. The bolded results are from this work.}
\label{tab:summary}
\end{table}

\emph{The cost of offline data} (\cref{thm:generative,thm:minimax}). The existing linear-in-$H$ tabular benchmark and the $H^2$ offline guarantee under function approximation do not isolate whether the extra horizon factor is from data access or representation. We show that it is due to data access: realizability and concentrability suffice for a generative learner to learn an $\veps\Vmax$-optimal policy using $\wt O(CH\ln(\abs\cF/\delta)/\veps^2)$ queries. This linear rate rests on the total-variance argument underlying the tabular rate. A single Bellman target can have variance of order $\Vmax^2$. For a fixed policy and its true value function, however, the expected discounted sum of conditional target variances along a trajectory of that policy is $O(\Vmax^2)$ \citep{sobel1982,azar2013}. Thus, the corresponding discounted-average conditional variance is $O(\Vmax^2/H)$.

This saving does not survive on a fixed dataset. Repeated queries allow the learner to identify and exploit the variance structure, whereas concentrability does not guarantee repeated conditional observations in an offline dataset. We show that this distinction has a statistical cost: every offline learner requires $\Omega(H^2\ln(1/\delta)/\veps^2)$ samples in the worst case, even under Bellman completeness, concentrability, and a class of only two functions. This matches MSBO \citep{xie2020} in $H$, $\veps$, and $\delta$, establishing a tight minimax rate for fixed $C$ and $\abs\cF$, and an $H$ separation between generative and offline i.i.d. access under function approximation. \citet{chen2019} already recognized the qualitative benefit of repeated sampling. They mention repeated samples from the same state-action pair can enable learning with realizability as the only representational assumption. Our result quantifies the horizon cost of losing this, which persists under completeness.

\emph{The cost of the Bellman target drift} (\cref{thm:fqi}). The $H^4$ and $H^2$ guarantees for FQI and MSBO leave open whether the extra $H^2$ of FQI is necessary. Crucially, these algorithms differ in their objective: FQI fits each iterate to its predecessor's Bellman target, leaving the drift of that target uncontrolled, whereas MSBO measures each candidate against the best fit to its \textit{own} Bellman target and incurs no drift. At a fixed point of FQI, the drift vanishes and its solution is a minimizer of MSBO \citep{chen2019,xie2020}, thus the additional $H^2$ does not arise there. A lower bound that persists however long FQI is run thus requires iterates that do not converge, and resolving the gap requires determining whether FQI can fail to converge on a fixed dataset with a well-specified class. Known non-convergence examples either violate completeness
\citep{tsitsiklis1996} or arise from single-step semi-gradient updates
in place of exact empirical risk minimization \citep{baird1995}; neither applies in our setting. Furthermore, adversarial-error constructions for approximate value iteration (AVI) do not explain how such errors can arise from sampling \citep{bertsekas1996,scherrer2012}.

We show that sampling noise alone can sustain a cycle under realizability, Bellman completeness, and concentrability. In our construction, the same statistical fluctuation repeatedly favors a competing function over the exact Bellman update, driving exact empirical risk minimization into a cycle from every initialization. Consequently, FQI with the greedy policy of its last iterate requires $\Omega(H^4\ln(1/\delta)/\veps^2)$ samples in the worst case, matching the guarantee of \citet{chen2019} up to logarithmic factors. However, this cost is tied to the stationary greedy policy of the last iterate: a reverse-order non-stationary policy is known to remove the drift term from the performance bound and recover the $H^2$ dependence \citep{jiang2023fqi}, following the analysis of non-stationary policies for AVI \citep{scherrer2012,lesner2015}. On our instance, the two outputs can be compared on the same iterates (\cref{cor:reverse_fqi}).

\section{Setting and Assumptions}
\label{sec:background}
We consider a $\gamma$-discounted MDP $M=(\cS,\cA,P,R,\gamma, d_0)$ with state space $\cS$, finite action space $\cA$, transition function $P:\cS \times \cA \to \Delta(\cS)$, reward function $R:\cS \times \cA \to [0, \Rmax]$, discount factor $\gamma\in(0,1)$, and initial state distribution $d_0\in\Delta(\cS)$. A stationary policy $\pi:\cS\to\Delta(\cA)$ maps each state to a distribution over actions. A non-stationary policy is a sequence $\pi=(\pi_h)_{h\ge0}$ of such maps, with $\pi_h$ used at step $h$. Policies are stationary unless stated otherwise. From $s_0\sim d_0$, following $\pi$ generates a trajectory $a_h\sim\pi_h(s_h)$, $r_h=R(s_h,a_h)$, $s_{h+1}\sim P(\cdot\mid s_h,a_h)$ for $h=0,1,\cdots$, and we write $\E_{P,\pi}$ and $\bbP_{P,\pi}$ for expectation and probability over such trajectories. The discounted expected return of $\pi$ is $J(\pi)=\E_{P, \pi}[\sum_{h=0}^\infty \gamma^h r_h]$, and the value and action-value functions of a stationary policy are
\[
V^\pi(s)=\E_{P, \pi}[\sum_{h=0}^\infty \gamma^h r_h | s_0 = s], \;\;
Q^\pi(s,a)=\E_{P, \pi}[\sum_{h=0}^\infty \gamma^h r_h | s_0 = s, a_0=a].
\]
Both take values in $[0,\Vmax]$, where $\Vmax = \Rmax H$ and $H=1/(1-\gamma)$. The optimal action-value function is $\Qstar(s,a)=\max_\pi Q^\pi(s,a)$ and the optimal value function is $\Vstar(s)=\max_{a\in\cA}\Qstar(s,a)$. It is well known that a deterministic policy $\pistar$ greedy with respect to $\Qstar$, i.e., $\pistar(s)\in\argmax_a\Qstar(s,a)$, maximizes $V^\pi(s)$ simultaneously for all $s$, and hence $J(\pi)$; we write $\Jstar=J(\pistar)$ for the optimal return. The Bellman optimality operator $\cT$ acts on any $f: \cS \times \cA\rightarrow\bbR$ by $(\cT f)(s,a)=R(s,a) + \gamma \E_{s'\sim P(\cdot|s,a)}\big[V_f(s')\big]$, where $V_f(s)\ldef\max_af(s,a)$. It is a $\gamma$-contraction in $\|\cdot\|_\infty$ with unique fixed point $\Qstar$.

\paragraph{Offline data versus generative data access}In \emph{offline RL}, the learner is given a fixed dataset $\cD=\{(s_i,a_i,r_i,s'_i)\}_{i=1}^n$ with $(s_i,a_i)\sim\mu$ i.i.d., $r_i=R(s_i,a_i)$ and $s'_i\sim P(\cdot\mid s_i,a_i)$, and cannot interact with the environment further. With \emph{generative data access}, the learner can draw state-action pairs from $\mu$ and query any pair $(s,a)$ any number of times, each query returning $r=R(s,a)$ and an independent $s'\sim P(\cdot\mid s,a)$. Querying each drawn pair once in the generative setting reproduces an offline dataset. The difference is that a generative learner can obtain several independent transitions from the same pair, whereas an offline dataset contains them only for pairs that $\mu$ happens to draw more than once. In both settings, the goal is to learn an \emph{$\veps\Vmax$-optimal} policy: a $\pi$ with policy loss $\Jstar-J(\pi)\le\veps\Vmax$.

\paragraph{Tabular versus function approximation} In \emph{tabular} RL, $\cS$ and $\cA$ are finite and the learner treats every state-action pair separately, thus its guarantees scale with the size of the state space, as in the $\tilde\Theta(\abs\cS\abs\cA H/\veps^2)$ guarantee under generative access \citep{azar2013,sidford2018,agarwal2020,li2020}. Under \emph{function approximation}, the learner is additionally given a class $\cF\subseteq[0,\Vmax]^{\cS\times\cA}$ of action-value functions to estimate $\Qstar$. This is the standard way to generalize across states when $\cS$ is large, and guarantees typically depend on $\ln\abs\cF$ and the data coverage.

\paragraph{Fitted Q-Iteration} FQI \citep{ernst2005,riedmiller2005}, defined in \cref{algo:fqi}, is a representative algorithm in offline RL with function approximation. It approximates each Bellman update by least-squares regression onto $\cF$, uses the same dataset $\cD$ at each iteration, and outputs the greedy policy of its final iterate.

\begin{algorithm}[ht]
\caption{FQI with a single dataset / batch}
\textbf{input:} Batch $\cD$, function class $\cF$, iteration count $K$, initialization $f_0 \in \cF$.\\
\textbf{loss:} $\Lempd(f; g) \ldef \frac{1}{n}\sum_{i=1}^{n} \bigl(f(s_i, a_i) - r_i - \gamma\max_{a'\in \cA} g(s_i', a')\bigr)^2$
\begin{algorithmic}[1]
\For{$k \in [K]$}
    \State $f_k \leftarrow \wh \cT f_{k-1} \quad \text{where} \quad \wh \cT f_{k-1} \ldef\argmin_{f \in \cF} \Lempd(f; f_{k-1})$.
\EndFor
\State \textbf{output:} the stationary greedy policy $\pi_K\ldef\pi_{f_K}$.
\end{algorithmic}
\label{algo:fqi}
\end{algorithm}
\paragraph{Assumptions} Polynomial finite-sample guarantees require a distributional condition on $\mu$, controlling the data coverage, and a representational condition on $\cF$, controlling how well the class matches the MDP. A standard notion of coverage is concentrability \citep{munos2003, munos2008, chen2019, foster2022}. Some condition of this kind is necessary, as without any restriction on the distribution, sample-efficient learning is impossible even with a good function class \citep{chen2019}.
\begin{assumption}[Concentrability]
\label{assu:concentrability}
A distribution $\omega\in\Delta(\cS\times\cA)$ is \emph{admissible} if $\omega(s,a)=\bbP_{P,\pi}(s_h=s,a_h=a)$ for some policy $\pi$, stationary or not, and step $h\ge0$. There exists $C<\infty$ such that every admissible $\omega$ is absolutely continuous with respect to $\mu$ and
\[
\nrm{\frac{d\omega}{d\mu}}_\infty\leq C.
\]
\end{assumption}
Concentrability bounds how far $\mu$ falls short on any relevant state-action pair, but not how much mass it places on irrelevant ones. With offline data, realizability alone incurs a sample complexity exponential in the horizon or the feature dimension \citep{wang2021stat,zanette2021}, and it remains insufficient even with concentrability because of \emph{over-coverage}, where $\mu$ places substantial mass on irrelevant states \citep{xie2021,foster2022}. Offline results polynomial in $H$ such as the guarantees for FQI \citep{chen2019} and MSBO \citep{xie2020}, additionally assume Bellman completeness. This can be traded for a second function class or for stronger coverage \citep{xie2020,xie2021,zhan2022,chen2022}, but the minimal representational condition under concentrability alone is not known. For offline data, we therefore adopt realizability and Bellman completeness with the all-policy coverage of \cref{assu:concentrability}.
\begin{assumption}[Realizability]
\label{assu:realizability}
$\Qstar\in\cF$.
\end{assumption}
\begin{assumption}[Completeness]
\label{assu:completeness}
$\cT f\in\cF$ for all $f\in\cF$.
\end{assumption}
When $\cF$ is finite, completeness implies realizability: for any $f\in\cF$, the iterates $\cT^kf$ lie in $\cF$ and converge to $\Qstar$, and a convergent sequence in a finite set is eventually constant, thus $\Qstar\in\cF$. The converse is not true.

\paragraph{Notation} $O(\cdot)$, $\Omega(\cdot)$ and $\Theta(\cdot)$ hide absolute constants; $\wt O(\cdot)$, $\wt\Omega(\cdot)$ and $\wt\Theta(\cdot)$ additionally hide factors logarithmic in $\abs\cS$, $\abs\cA$, $H$, $C$, and $1/\veps$, and in $1/\delta$ when $\delta$ is not displayed. For a distribution $d\in\Delta(\cS\times\cA)$, a function $g:\cS\times\cA\to\bbR$ and $p\ge1$, let $\nrm{g}_{p,d}^p\ldef\E_{(s,a)\sim d}\bigl[\abs{g(s,a)}^p\bigr]$. An algorithm is \emph{$(\veps,\delta)$-PAC} on a family $\cM$ if for every $M\in\cM$, its output $\wh\pi$ satisfies $\Pr\bigl(\Jstar_M-J_M(\wh\pi)\le\veps\Vmax\bigr)\ge1-\delta$, where the probability is over the data and the algorithm's internal randomness. Finally, we denote the greedy policy of $f$ as $\pi_f$. 

\section{Horizon Gap from Data Access}
\label{sec:minimax}
We show that, under function approximation, there is an $H$ separation between generative and offline data access. The two settings differ in whether the learner can observe several independent transitions from the same state-action pair (\cref{sec:background}). We state the two main results in \cref{sec:minimax_results}. \cref{sec:minimax_warmup,sec:minimax_hiding} give intuition for the separation. \cref{sec:generative_proof,sec:minimax_proof} sketch the proofs. Full proofs are in \cref{app:minimax} of the appendix.

\subsection{Main Results}
\label{sec:minimax_results}
\label{sec:generative_main}
\label{sec:minimax_main}
With generative data access, the linear $H$ dependence in tabular RL carries over to function approximation.

\begin{theorem}[$H$ upper bound with generative access]
\label{thm:generative}
Let $\veps,\delta\in(0,1)$, and let an MDP, a data distribution $\mu$ and a finite class $\cF$ satisfy \cref{assu:concentrability,assu:realizability}. There is a learner with generative data access that, given $\veps$, $\delta$ and a valid bound $C$ in \cref{assu:concentrability}:
\begin{enumerate}
    \item queries the generative model only at state-action pairs drawn from $\mu$, repeatedly at each of them;
    \item returns an $\veps\Vmax$-optimal policy with probability at least $1-\delta$, using
    \[
    \wt O\!\left(\frac{CH\ln(\abs\cF/\delta)}{\veps^2}\,\right)
    \]
    queries in total.
\end{enumerate}
\end{theorem}

The dependence on $H$ is linear up to logarithmic factors, with the exact form stated in \cref{app:generative}. Furthermore, this is tight as \cref{sec:minimax_warmup} gives an instance on which every learner, with generative access or offline data, needs $\Omega(H\ln(1/\delta)/\veps^2)$ samples. As in the offline guarantees, the bound depends on $C$ and $\ln\abs\cF$ instead of on the state and action space. The learner is constructed in \cref{sec:generative_proof}.

We note that \cref{thm:generative} assumes realizability but not completeness. Repeated sampling, which is available in the generative setting, is known to remove the variance bias in Bellman residual estimation \citep{maillard2010}, and \citet[Footnote~1]{chen2019} acknowledge that this access can make realizability sufficient as a representation condition. Our result quantifies this benefit in the horizon dependence. A learner that only has access to offline data has quadratic horizon dependence, even under \cref{assu:completeness}.

\begin{theorem}[$H^2$ minimax lower bound with offline access]
\label{thm:minimax}
There exist absolute constants $c,\veps_0,\delta_0>0$ such that the following holds. For every $\gamma\in[1/2,1)$, $\veps\in(0,\veps_0]$, $\delta\in(0,\delta_0]$ and integer $N\ge H^3\ln(1/\delta)/\veps^2$, there exist a family of MDPs $\cM=\cM_+\cup\cM_-$ with $\abs\cS=N+2$ and $\abs\cA=2$, a class $\cF=\{f_{+1},f_{-1}\}$ of two functions, and a data distribution $\mu$ such that:
\begin{enumerate}
    \item For every $\theta\in\{+1,-1\}$, $M\in\cM_\theta$ and $f\in\cF$,
    \[
    \cT_Mf=\Qstar_M=f_\theta ,
    \]
    hence \cref{assu:realizability,assu:completeness} hold; \cref{assu:concentrability} holds with $C\le6$.
    \item Any $(\veps,\delta)$-PAC learner on $\cM$ whose only access to the MDP is a dataset of $n$ i.i.d.\ samples from $\mu$ (and which may otherwise know $\cM$, $\cF$ and $\mu$, be randomized, and output a non-stationary policy) must have
\[
n\ \ge\ c\cdot\frac{H^2\ln(1/\delta)}{\veps^2}.
\]
\end{enumerate}
\end{theorem}
\cref{thm:minimax} is tight. On its family, where $\abs\cF=2$ and $C\le6$, the MSBO guarantee of \citet[Corollary~7]{xie2020} reduces to $O(H^2\ln(1/\delta)/\veps^2)$,\footnote{See \cref{footnote:1} for comment on $C$; the helper class of MSBO must satisfy $\cT_M\cF\subseteq\cG$ for every instance; since $\cT_Mf=\Qstar_M\in\cF$ for all $f\in\cF$ by item~1, one may take $\cG=\cF$, and $\abs\cG=2$.} thus with $C$ and $\abs\cF$ held constant, the minimax sample complexity under \cref{assu:concentrability,assu:realizability,assu:completeness} is $\Theta\bigl(H^2\ln(1/\delta)/\veps^2\bigr)$. The bound $C\le6$ also holds under the discounted-occupancy and single-policy versions of concentrability \citep{xie2020,rashidinejad2022} (\cref{app:value_loss_cov}). The class $\cF$ is the smallest for which the problem is nontrivial, and a single Bellman update of either candidate returns $\Qstar_M$, thus the only difficulty is in telling $f_{+1}$ from $f_{-1}$ using the data, not representing or propagating Bellman updates. The hard MDP family is constructed in \cref{sec:minimax_proof}.

The condition on $N$ says that the state space is large relative to the dataset, and it is a sufficient condition for our argument. The argument charges every sample at a repeated state the most information it can have, which is up to $H$ times that of a sample at a state seen once (\cref{sec:minimax_proof}). The condition therefore keeps the fraction of repeated samples small, so that their total information stays much below that of the states seen once. Some growth of the state space is needed: when the state space is small, states can appear many times in the dataset, and the learner can learn from repeated samples as in the generative setting. For tabular offline RL, \citet{li2024} prove that $\tilde O(\abs\cS C^\star H/\veps^2)$ samples suffice under single-policy coverage $C^\star$, which is linear in $H$ at the price of a factor $\abs\cS$. This does not contradict \cref{thm:minimax} as on our family, $\abs\cS$ is large enough that their bound exceeds ours. For general $N$, our argument gives $n\ge c\cdot\min\{H^2\ln(1/\delta)/\veps^2,\,N/H\}$, where the second term marks where the argument stops. It is not a proved transition to an easier regime (\cref{app:constants}). Finally, no condition is needed when the state space is a continuum: the lower bound of \cref{thm:minimax} holds for a family of MDPs on $[0,1]$ and two additional states, with the same $\cF$ and $C$ (\cref{app:continuous_s}).

\paragraph{Only the data access differs}
The horizon dependence in both sample complexity results is tight, thus the factor of $H$ between \cref{thm:generative} and \cref{thm:minimax} is information-theoretic. It is also a consequence of the data access alone: on the family of \cref{thm:minimax}, a learner with generative data access attains the linear rate.

\begin{corollary}[Generative data access on the hard family]
\label{cor:generative}
Let $\gamma$ and $\veps$ be as in \cref{thm:minimax}, let $\delta\in(0,\frac12]$, and let $\cM$ be the family of \cref{thm:minimax}, constructed in \cref{sec:minimax_proof}, with any $N\ge1$ in place of the condition on $N$. The learner of \cref{thm:generative} is $(\veps,\delta)$-PAC on $\cM$ with $\wt O(H\ln(1/\delta)/\veps^2)$ queries.
\end{corollary}

\subsection{Warm-up: One Decision State}
\label{sec:minimax_warmup}
\begin{figure}[ht]
\centering
\begin{tikzpicture}[
  st/.style={circle, draw, minimum size=0.75cm, inner sep=1pt},
  lab/.style={font=\scriptsize}]
  \node[st] (g) at (-3,0) {$g$};
  \node[st] (y) at (0,0) {$y$};
  \node[st] (b) at (3,0) {$b$};
  \draw[->] (y) edge[loop above] node[lab]{$1-p$} (y);
  \draw[->] (y) to node[lab,above]{$\tfrac p2+\theta a\alpha$} (g);
  \draw[->] (y) to node[lab,above]{$\tfrac p2-\theta a\alpha$} (b);
  \draw[->] (g) edge[loop above] node[lab]{$1$} (g);
  \draw[->] (b) edge[loop above] node[lab]{$1$} (b);
\end{tikzpicture}
\caption{The MDP $\MinimaxWarmupM$. Labels are transition probabilities; $0<\alpha\le\min\{p/4,\,1/(2\gamma H)\}$.}
\label{fig:minimax_warmup}
\end{figure}
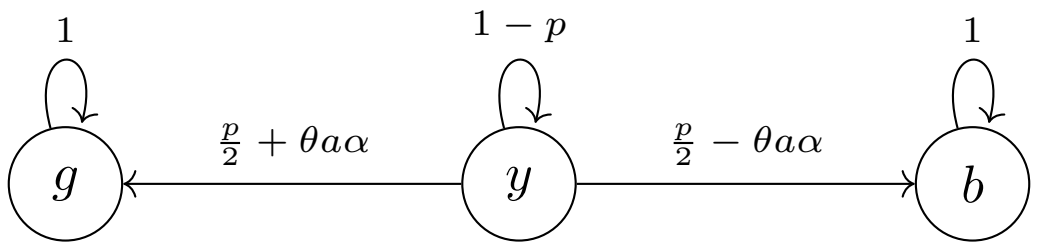

We consider the three-state MDP $\MinimaxWarmupM$ of \cref{fig:minimax_warmup}, with $\cS=\{y,g,b\}$, $\cA=\{+1, -1\}$. The initial state is $y$, and $g,b$ are absorbing. The transitions are governed by a hidden sign $\theta\in\{+1,-1\}$ and an \emph{exit rate} $p\in(0,1)$. The exit rate determines whether the process leaves $y$ and the sign determines which exit it favors; actions affect only the latter. We write $P_{\theta,p}(\cdot\mid s,a)$ for the transition kernel. The \emph{tilt} $\alpha$ is how much the action shifts the exit probabilities, and we take $0<\alpha\le\min\{p/4,\,1/(2\gamma H)\}$. Rewards are action independent,
\begin{equation}
\label{eq:gadget_rewards}
R(y)=\Rmax/2-\gamma\alpha\Vmax,\qquad R(g)=\Rmax,\qquad R(b)=0,
\end{equation}
and the function class is $\cF\ldef\{f_{+1},f_{-1}\}$, with
\begin{equation}
\label{eq:gadget_class}
f_\xi(y,a)=\Vmax/2+\gamma(\xi a-1)\alpha\Vmax,\qquad f_\xi(g,a)=\Vmax,\qquad f_\xi(b,a)=0,\qquad \xi\in\{+1,-1\}.
\end{equation}
For $\MinimaxWarmupM$, the exit rate is known to the learner, and the horizon dependence is linear.

\begin{lemma}[Properties of the warm-up]
\label{lem:minimax_warmup}
For every $\theta\in\{+1,-1\}$, $p\in(0,1)$ and $0<\alpha\le\min\{p/4,\,1/(2\gamma H)\}$:
\begin{enumerate}
    \item[(i)] (\emph{Representation}) $\cT f_{+1}=\cT f_{-1}=f_\theta=\Qstar$, independent of $p$. The optimal action at $y$ is $a=\theta$, with action gap
    \begin{equation}
    \label{eq:warmup_gap}
    \Delta_Q\ldef\Vstar(y)-\Qstar(y,-\theta)=2\gamma\alpha\Vmax .
    \end{equation}
    \item[(ii)] (\emph{Loss}) For a policy $\pi$, stationary or not, let $\pi_t(a\mid y)\ldef\Pr_\pi(a_t=a\mid s_t=y)$ denote the probability that it plays $a$ at time $t$ at $y$. Then, with $\pi_{\mathrm{wrong}}$, the policy that always plays $-\theta$,
    \begin{equation}
    \label{eq:warmup_loss}
    \Jstar-J(\pi)=\Delta_Q\sum_{t\ge0}\bigl[\gamma(1-p)\bigr]^t\pi_t(-\theta\mid y);
    \qquad\text{in particular}\qquad
    \Jstar-J(\pi_{\mathrm{wrong}})=\frac{2\gamma\alpha\Vmax}{1-\gamma(1-p)}.
    \end{equation}
    \item[(iii)] (\emph{Information}) For both $a\in\cA$,
    \begin{equation}
    \label{eq:warmup_kl}
    \mathrm{KL}\bigl(P_{+1,p}(\cdot\mid y,a)\,\big\|\,P_{-1,p}(\cdot\mid y,a)\bigr)\ \le\ \frac{24\alpha^2}{p}.
    \end{equation}
\end{enumerate}
\end{lemma}

\paragraph{The candidate functions do not depend on the exit rate}
In \cref{lem:minimax_warmup}(i), the $-\gamma\alpha\Vmax$ in $R(y)$ hides $p$: it cancels the tilt that the optimal action gains at the two exits so that $\Vstar(y)$ is the average value of them, $\Vmax/2$. Staying at $y$ and exiting are then worth the same, and $p$ drops out. Therefore, neither $\cF$ nor the gap $\Delta_Q$ depends on the exit rate; knowing $\cF$ tells the learner nothing about $p$.

\paragraph{The exit rate sets the cost of a mistake and the information in a sample}
\cref{eq:warmup_loss} holds since a wrong action at time $t$ costs $\Delta_Q$ and is paid only if the process has not left $y$. For the information, flipping the sign leaves the probability of staying at $y$ unchanged and shifts each exit probability by $2\alpha$ around a baseline of $p/2$. As the KL divergence is of the order of the squared shift over the baseline, we have \cref{eq:warmup_kl}. This can be rewritten in terms of the Bellman target at $(y,a)$, $Z_a\ldef R(y)+\gamma\Vstar(s')$ with $s'\sim P_{\theta,p}(\cdot\mid y,a)$, whose variance is $\gamma^2\Vmax^2(p/4-\alpha^2)$:
\begin{equation}
\label{eq:warmup_snr}
\frac{\alpha^2}{p}=\Theta\!\left(\frac{\Delta_Q^2}{\Var(Z_a)}\right).
\end{equation}
Up to constant factors, the exit rate is thus the variance of the target in units of $\Vmax^2$. A smaller exit rate makes a mistake more costly and a sample more informative, both by a factor of order $1/p$ for $p\ge1/H$.

\paragraph{A known rate of $1/H$ gives linear dependence}
Let $p=1/H$, the rate at which the time spent at $y$ matches the effective horizon. Then $1-\gamma(1-p)=\Theta(1/H)$, thus by \cref{eq:warmup_loss} a policy that plays the wrong action with constant probability, $\pi_t(-\theta\mid y)\ge c$ for all $t$, loses $\Theta(\alpha H\Vmax)$. If $\alpha\ll\veps/H$, every policy is trivially $\veps\Vmax$-optimal. If $\alpha\gtrsim\veps/H$, an $\veps\Vmax$-optimal policy must favor $a=\theta$ at $y$, and the action it favors reveals $\theta$ whenever the learner succeeds. A smaller $\alpha$ makes the sign harder to detect, so the hardest instance takes the smallest value that forces identification,
\begin{equation}
\label{eq:alpha_scale}
\alpha=\Theta(\veps/H).
\end{equation}
By \cref{eq:warmup_kl}, a single sample at $(y,a)$ carries $O(\alpha^2/p)=O(\veps^2/H)$ information about $\theta$, measured in KL divergence. Information adds over independent samples, and recovering $\theta$ with probability $1-\delta$ requires a total divergence of $\Omega(\ln(1/\delta))$, thus the learner needs $\Omega(H\ln(1/\delta)/\veps^2)$ samples at $y$. This many also suffice, by comparing how often the process exits to $g$ and to $b$ (\cref{app:known_rate}).

With a known exit rate of $1/H$, the horizon dependence is linear, even in the offline data setting: all samples at $y$ are repeated samples since there is only one decision state. This lower bound also applies readily to the generative setting, thus the linear horizon dependence of \cref{thm:generative} is tight. 

\subsection{Hiding the Rate}
\label{sec:minimax_hiding}
Suppose now that $p$ is hidden, drawn independently of $\theta$ as
\begin{equation}
\label{eq:hidden_rate}
p\sim\mathrm{Unif}\{\tfrac1H,\,\tfrac12\},
\end{equation}
and call the state \emph{slow} when $p=1/H$ and \emph{fast} when $p=1/2$. By \cref{lem:minimax_warmup}(i), $\cF$ and $\Qstar$ remain unchanged.

\paragraph{Averaging over a hidden rate reduces the information in one observation}
For a learner that sees one sample at $(y,a)$, the next state is drawn from the average of the slow and fast instances. As every transition probability in $\MinimaxWarmupM$ is affine in $p$, this average is $\MinimaxWarmupM$ with the mean rate
\begin{equation}
\label{eq:marginal_exit}
\bar p\ldef\tfrac12\bigl(\tfrac1H+\tfrac12\bigr)=\tfrac14+\tfrac1{2H}=\Theta(1).
\end{equation}
\cref{eq:warmup_kl} with $p=\bar p$ bounds the divergence by $O(\alpha^2)$, a factor of $H$ less than in the slow instance. The loss, however, is unchanged: the state is slow with probability $\tfrac12$, thus by \cref{eq:warmup_loss}, misidentifying $\theta$ still costs $\Theta(\alpha H\Vmax)$, and \cref{eq:alpha_scale} is forced. If every sample carried only $O(\alpha^2)$ information, recovering $\theta$ would require
\begin{equation}
\label{eq:heuristic_rate}
n\ \gtrsim\ \frac{\ln(1/\delta)}{\alpha^2}=\Theta\!\Bigl(\frac{H^2\ln(1/\delta)}{\veps^2}\Bigr).
\end{equation}

\paragraph{Repeated samples reveal the exit rate}
This heuristic fails for $\MinimaxWarmupM$, as $p$ is shared by every sample at $y$. A slow state is left with probability $\frac1H$ and a fast one with probability $\frac12$, thus for $H\ge4$, $O(\ln(1/\delta))$ samples at $y$ identify the rate with probability $1-\delta$ (\cref{app:rate_test}), after which each sample at a slow state is again worth $\Theta(H\alpha^2)$. Any learner that can sample $y$ repeatedly, through a generative model or an offline distribution with enough mass on $y$, pays this one-time cost and recovers the linear dependence. Hiding the exit rate therefore costs a factor of $H$ only to a learner that cannot observe repeated samples. 

\subsection{\texorpdfstring{Proof Sketch for \cref{thm:generative}}{Proof Sketch for the Generative Upper Bound}}
\label{sec:generative_proof}
On the warm-up, repeated samples at $y$ reveal the hidden rate and give linear dependence. The generative learner of \cref{thm:generative} achieves this on any MDP, with the variance of the Bellman target in the role of the exit rate. It tests every candidate $f\in\cF$ at pairs drawn from $\mu$, discards the candidates that fail, and returns the greedy policy $\pi_f$ of a candidate that remains. We call $f$ \emph{bad} if $\pi_f$ is not $\veps\Vmax$-optimal. Below, we describe the test at one pair, show that every bad candidate is detectable on average under $\mu$, and then specify how many transitions the learner takes at each drawn pair. The full proof is in \cref{app:generative}.

\paragraph{A test whose cost scales with the variance}
Fix a candidate $f$ and a pair $(s,a)$. Each transition $s'\sim P(\cdot\mid s,a)$ gives a Bellman target $Z_f\ldef R(s,a)+\gamma\max_{a'\in\cA}f(s',a')$, with mean $(\cT f)(s,a)$ and variance $\sigma_f^2(s,a)$. Given $k\ge2$ independent transitions, let $\hat Z$ and $\hat\sigma^2$ be the sample mean and unbiased sample variance of the target. Using the empirical Bernstein bound of \citet{maurer2009}, we reject $f$ at this pair when
\begin{equation}
\label{eq:gen_test}
\bigl|f(s,a)-\hat Z\bigr| > \sqrt{\frac{2\hat\sigma^2\ell}{k}} + \frac{7\Vmax\,\ell}{3(k-1)},
\end{equation}
where $\ell$ sets the confidence level. Since $\Qstar=\cT\Qstar$, the test rejects $\Qstar$ only when the confidence interval fails, which has probability $O(e^{-\ell})$. A candidate with nonzero Bellman error (\emph{residual}) $e_f(s,a)\ldef(f-\cT f)(s,a)$ is rejected with constant probability once
\begin{equation}
\label{eq:gen_q}
k\gtrsim\frac{\ell}{q_f(s,a)},\qquad \text{where} \qquad q_f(s,a)\ldef\frac{e_f(s,a)^2}{\sigma_f^2(s,a)+\Vmax\abs{e_f(s,a)}}\in[0,1],
\end{equation}
with $q_f=0$ when $e_f=0$. Since $1/q_f=\sigma_f^2/e_f^2+\Vmax/\abs{e_f}$, the lower the target variance at $(s,a)$, the fewer transitions the test needs to reject $f$ there. The learner need not know this variance in advance, as $\hat\sigma^2$ estimates it from the same $k$ transitions. This is possible only because the transitions share the same $(s,a)$.

\paragraph{The cost of the test is the inverse of the information}
On the warm-up, the wrong candidate $f=f_{-\theta}$ has residual $e_f(y,a)=\pm\Delta_Q$ and target variance $\sigma_f^2(y,a)=\Theta(p\Vmax^2)$, which gives (\cref{app:information})
\begin{equation}
\label{eq:gen_kl}
q_f(y,a)=\Theta\!\left(\frac{\alpha^2}{p}\right)=\Theta\Bigl(\mathrm{KL}\bigl(P_{+1,p}(\cdot\mid y,a)\,\big\|\,P_{-1,p}(\cdot\mid y,a)\bigr)\Bigr).
\end{equation}
Distinguishing the two signs requires $\Omega(1/\mathrm{KL})$ samples at $(y,a)$ for any procedure, thus the test is optimal there up to the factor $\ell$. It does not need to know $p$ since its threshold uses the sample variance $\hat\sigma^2$, which is a factor of order $H$ smaller at a slow state than at a fast one. Therefore, the test rejects after $\Theta(\ell/(H\alpha^2))$ samples at a slow state and $\Theta(\ell/\alpha^2)$ at a fast one, with no separate step to identify the rate. A general MDP has no exit rate, but the target variance $\sigma_f^2(s,a)$ plays the same role, and $q_f(s,a)$ is the information that one transition at $(s,a)$ carries against $f$.

\paragraph{Total variance makes bad candidates detectable}
We show that every bad candidate carries enough information on average under $\mu$. Let $d^\pi$ denote the normalized discounted occupancy of a policy $\pi$ from the initial distribution. If $f$ is bad, the policy-loss bound of \citet[Theorem~2]{xie2020} implies $\E_d\abs{e_f}>\veps\Vmax/(2H)$ for some $d\in\{d^{\pistar},d^{\pi_f}\}$. Furthermore, a residual-dependent form of the total-variance argument \citep{sobel1982,azar2013} gives, for every $f\in\cF$ and policy $\pi$,
\begin{equation}
\label{eq:gen_var}
\E_{d^\pi}\bigl[\sigma_f^2\bigr] \le \frac{\Vmax^2}{H} + 2\Vmax\,\E_{d^\pi}\abs{e_f},
\end{equation}
thus the average target variance is only of order $\Vmax^2/H$ whenever the average residual is small; the pairs that a policy visits are slow on average. Combining these with Cauchy--Schwarz and concentrability yields, for every bad candidate,
\begin{equation}
\label{eq:gen_detectability}
\E_{(s,a)\sim\mu}\bigl[q_f(s,a)\bigr] > \tau\ldef\frac{\veps^2}{10CH}.
\end{equation}

\paragraph{Allocating transitions without knowing where the information lies} Finally, \cref{eq:gen_detectability} holds only on average, and the learner does not know where the information lies. Suppose that a fraction $\rho$ of the pairs carries all of it, so that $q_f\approx\tau/\rho$ on these pairs. Finding one of them takes about $1/\rho$ draws from $\mu$, and rejecting $f$ there takes about $\ell\rho/\tau$ transitions by \cref{eq:gen_q}. Testing $1/\rho$ pairs with $\ell\rho/\tau$ transitions each therefore suffices, at a total cost of about $\ell/\tau$ transitions whatever $\rho$ is: many pairs with few transitions and few pairs with many are equally expensive. What the learner lacks is the value of $\rho$.

Therefore, the learner uses an allocation that is right for every $\rho$ at once. It draws $n=\Theta(1/\tau)$ pairs from $\mu$ and takes $k_i=\Theta(\ell\,n/i)$ transitions at the $i$-th pair, and applies the test of \cref{eq:gen_test} to every candidate with these transitions. For every $j$, the first $j$ pairs then receive at least $\ell n/j$ transitions each, which is the allocation above for $\rho=1/j$. The total is $\sum_ik_i=O(\ell\,n\ln n)$, only a factor $\ln n$ more than for a single known $\rho$. With $\ell=\Theta(\ln n)$, one such batch of tests rejects each bad candidate and keeps $\Qstar$, each with constant probability, however $q_f$ is distributed over the pairs (\cref{app:gen_algo}). A candidate-wise majority vote over $O(\ln(\abs\cF/\delta))$ independent batches then retains $\Qstar$ and eliminates every bad candidate with probability at least $1-\delta$, so that the greedy policy of any retained candidate is $\veps\Vmax$-optimal. The learner uses $\wt O(CH\ln(\abs\cF/\delta)/\veps^2)$ transitions in total, which is the bound of \cref{thm:generative}.

\subsection{\texorpdfstring{Proof Sketch for \cref{thm:minimax}}{Proof Sketch for the Offline Lower Bound}}
\label{sec:minimax_proof}
By \cref{sec:minimax_hiding}, a hidden rate alone does not hurt an offline learner, a lower bound must also prevent repeated samples. Therefore, we construct a family where every state has its own hidden rate and the data rarely visits one state twice. We then bound the information that a dataset from this family carries about $\theta$.

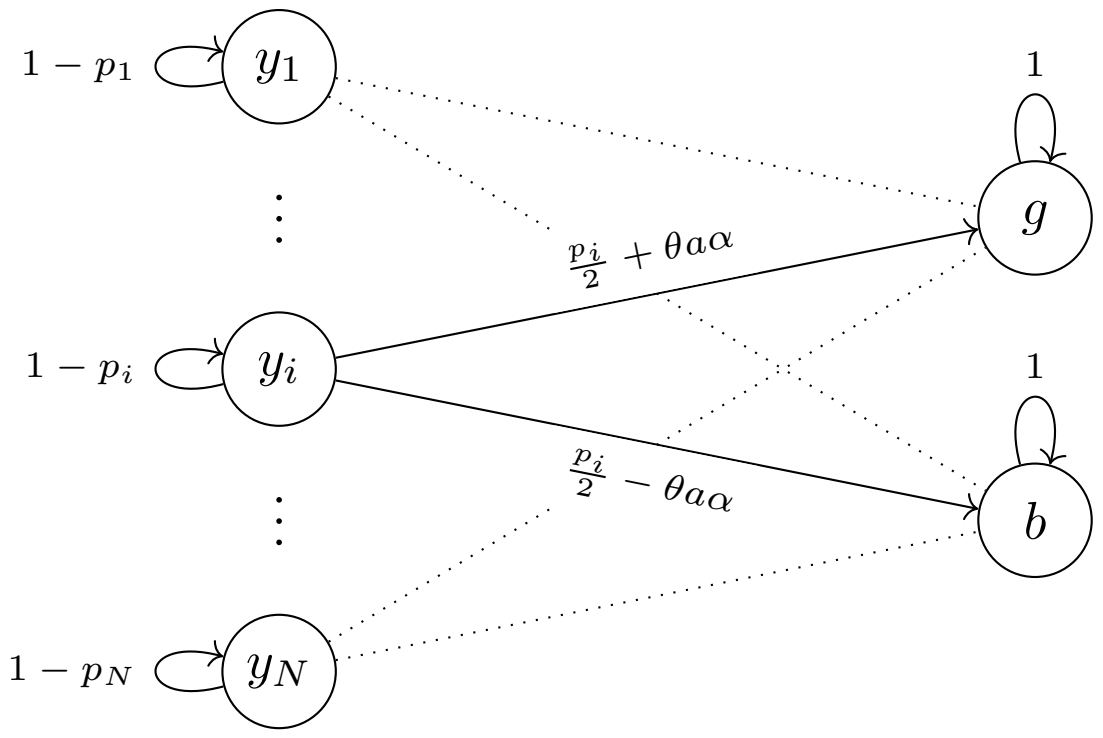
\begin{figure}[ht]
    \centering
    \begin{tikzpicture}[
  st/.style={circle, draw, minimum size=0.75cm, inner sep=1pt},
  lab/.style={font=\scriptsize}]

\node[st] (s1) at (0, 2) {$y_1$};
\node[st] (s2) at (0, 0) {$y_i$};
\node[st] (s3) at (0,-2) {$y_N$};
\node at (0, 1.1) {$\vdots$};
\node at (0,-0.9) {$\vdots$};

\node[st] (g) at (5, 1) {$g$};
\node[st] (b) at (5,-1) {$b$};

\path[->] (s1) edge[loop left, looseness=8] node[lab,left] {$1-p_1$} (s1);
\path[->] (s2) edge[loop left, looseness=8] node[lab,left] {$1-p_i$} (s2);
\path[->] (s3) edge[loop left, looseness=8] node[lab,left] {$1-p_N$} (s3);

\draw[-, dotted] (s1) -- (g);
\draw[-, dotted] (s1) -- (b);
\draw[-, dotted] (s3) -- (g);
\draw[-, dotted] (s3) -- (b);
\draw[->] (s2) -- node[lab, fill=white, sloped, above, pos=0.5] {$\tfrac{p_i}{2}+\theta a\alpha$} (g);
\draw[->] (s2) -- node[lab, fill=white, sloped, below, pos=0.5] {$\tfrac{p_i}{2}-\theta a\alpha$} (b);

\path[->] (g) edge[loop above, looseness=8] node[lab,above] {$1$} (g);
\path[->] (b) edge[loop above, looseness=8] node[lab,above] {$1$} (b);

\end{tikzpicture}
    \caption{The MDP $\MinimaxM$ consists of $N$ copies of the decision state of $\MinimaxWarmupM$ sharing the exits $g$ and $b$. Labels are transition probabilities; $0<\alpha\le1/(4H)$.}
    \label{fig:minimax_lb_construction}
\end{figure}
\paragraph{Independent rates across many states prevent repetitions}
The hard instance $\MinimaxM$, shown in \cref{fig:minimax_lb_construction}, replicates the decision state $N$ times with independent hidden rates and spreads $\mu$ uniformly over the copies. It has $\cA=\{+1,-1\}$ and $\cS=\{y_1,\dots,y_N,g,b\}$; $d_0$ is uniform over the decision states $\{y_i\}_{i\in[N]}$, and $g,b$ are absorbing. An instance is characterized by a shared hidden sign $\theta$ and independent exit rates $\mathbf p=(p_1,\dots,p_N)\in\{\frac1H,\frac12\}^N$; $y_i$ is \emph{slow} if $p_i=\frac1H$ and \emph{fast} if $p_i=\frac12$. Therefore, a sample at any decision state is informative about $\theta$, but only samples at $y_i$ are informative about $p_i$. Rewards are as in \cref{eq:gadget_rewards} with $R(y_i)=R(y)$ for every $i$, and $\cF=\{f_{+1},f_{-1}\}$ is as in \cref{eq:gadget_class} with $f_\xi(y_i,a)=f_\xi(y,a)$ for every $i$. We take $0<\alpha\le1/(4H)$, which satisfies the condition on $\alpha$ of \cref{sec:minimax_warmup} for both rates. The data distribution is
\begin{equation}
\label{eq:lb_mu}
\mu(y_i,a)=\frac{1}{6N},\qquad \mu(g,a)=\mu(b,a)=\frac16 .
\end{equation}
Every decision state inherits the properties of $\MinimaxWarmupM$ with its own rate: $\cT f_{+1}=\cT f_{-1}=f_\theta=\Qstar$ whatever $\mathbf p$ is, and \cref{eq:warmup_kl} holds at every $y_i$ with $p=p_i$. A trajectory visits a single decision state, thus the loss of a policy is the average of \cref{eq:warmup_loss} over the copies, and no policy places more mass on a set of decision states than the initial distribution does, which gives $C\le6$.

When $N$ is sufficiently large relative to the dataset, almost every decision state in an offline dataset appears once. A sample at a state that appears once is distributed as a sample of the mean-rate instance of \cref{eq:marginal_exit}, thus the heuristic of \cref{eq:heuristic_rate} applies. A learner with generative access is unaffected by the replication, since it can still sample each state repeatedly.

\paragraph{The information in the dataset} Let $\cM_\pm$ be the set of instances $\MinimaxM$ with $\theta=\pm1$ and $\mathbf p\in\{\frac1H,\frac12\}^N$, for a fixed $\alpha$ chosen below, and let
\begin{equation}
\label{eq:minimax_priors}
\cM\ldef\cM_+\cup\cM_-,\qquad \Pi_\pm\ldef\mathrm{Unif}(\cM_\pm).
\end{equation}
The prior $\Pi_\pm$ fixes $\theta=\pm1$ and draws the $p_i$ independently as in \cref{eq:hidden_rate}, and $P_\pm^{(n)}$ is the distribution of the dataset $\cD$ under $M\sim\Pi_\pm$. We bound $\mathrm{KL}(P_+^{(n)}\|P_-^{(n)})$ from both sides: a PAC learner forces it to be $\Omega(\ln(1/\delta))$, and the hidden rates keep it $O(n\alpha^2)$ when repeated states are rare.

\paragraph{Bounding from below: a PAC learner is a test}
The decision states that do not appear in $\cD$ keep the prior on their rates: each is slow with probability at least $\frac12$ given the data, thus a learner that favors the wrong sign there pays, in expectation, half the loss of \cref{eq:warmup_loss} at the slow rate. A sample at a decision state either stays there or exits, so each sample contains at most one decision state and at least $N-n$ of them are unseen. The action the learner favors at the unseen states thus acts as a test between $P_+^{(n)}$ and $P_-^{(n)}$, whose error is controlled by the PAC guarantee. This is Le Cam's two-point method \citep{lecam1973,yu1997,tsybakov2009}; the Bretagnolle--Huber inequality \citep{bretagnollehuber1979}, which bounds the sum of the two error probabilities of any test from below by $\frac12e^{-\mathrm{KL}}$, gives the high-probability form (\cref{app:kl_lower}).

\paragraph{Bounding from above: repeated states are rare}
The upper bound has to account for the hidden rates, which make the samples dependent on each other. A sample at a decision state that appears once in $\cD$ sees a transition from the kernel averaged over the prior: the kernel of $\MinimaxWarmupM$ at the mean rate $\bar p$ of \cref{eq:marginal_exit}, and carries $O(\alpha^2)$ information. Samples at a state that appears more than once share its rate and may jointly reveal more; we charge each of them the information $O(H\alpha^2)$ of a slow state. Since $\mu$ is uniform over the $N$ decision states, two given samples land on the same decision state with probability at most $1/N$, so in expectation only $O(n^2/N)$ samples are charged this way. The appendix proves this decoupling bound for any MDP in which every state draws its own hidden parameter (\cref{app:kl_upper}).

Together, the two bounds give the following.

\begin{lemma}[Two-sided KL bound]
\label{lem:minimax_kl}
Let $n<N$ and $\veps\le\frac{\gamma}{4(1+\gamma)}\bigl(1-\frac{n}{N}\bigr)\alpha H$. If there is an $(\veps,\delta)$-PAC learner on $\cM$ from $n$ samples, then
\begin{equation}
\label{eq:kl_sandwich}
\ln\frac{1-n/N}{32\delta}\ \le\ \mathrm{KL}\bigl(P_+^{(n)}\,\big\|\,P_-^{(n)}\bigr)\ \le\ \underbrace{32\,n\alpha^2}_{\text{states seen once}}+\underbrace{\frac{8}{3}\cdot\frac{nH}{N}\cdot n\alpha^2}_{\text{repeated states}}.
\end{equation}
\end{lemma}
Compared with $\MinimaxWarmupM$ at the known slow rate $p=1/H$, where $n$ samples carry $O(nH\alpha^2)$, the information here is $O(n\alpha^2)$ once $N\gtrsim nH$. The two terms of the upper bound are the two values of the per-sample information of \cref{eq:gen_kl}: $\Theta(\alpha^2)$ at the mean rate, which is all a state seen once can offer, and $\Theta(H\alpha^2)$ at the slow rate, which repeated samples can reach. A learner with generative data access makes every one of its samples a repeated one while an offline learner on a large state space may only see each sample once. 

It remains to combine the two sides of \cref{eq:kl_sandwich}. If $N\ge36nH$, they give $n\alpha^2\gtrsim\ln(1/\delta)$, and plugging in $\alpha=\Theta(\veps/H)$ from \cref{eq:alpha_scale}, which satisfies the condition on $\veps$, yields
\[
n\ \gtrsim\ \frac{H^2\ln(1/\delta)}{\veps^2}.
\]
If $N<36nH$, then $n>N/(36H)$, and the condition $N\ge H^3\ln(1/\delta)/\veps^2$ of \cref{thm:minimax} gives the same bound. The constants, and the bound for general $N$, are worked out in \cref{app:constants}. \cref{cor:generative} follows from \cref{thm:generative}, since the family satisfies \cref{assu:concentrability,assu:realizability} with $C\le6$ and $\abs\cF=2$ for every $N$ (\cref{app:constants}).

\section{Horizon Gap from Bellman Target Drift}
\label{sec:lower_bound}

We establish an $\Omega(H^4\ln(1/\delta)/\veps^2)$ lower bound on the sample complexity of FQI with the greedy policy of its last iterate under \cref{assu:concentrability,assu:realizability,assu:completeness}. \cref{sec:fqi_main} states the main results. \cref{sec:decision} shows how an error of $\nu$ per iteration sustains a cycle whose policies lose $\Theta(\nu H^2)$, and \cref{sec:stochastic} gives intuition about the quartic horizon dependency and shows how sampling alone supplies this error and constructs the hard instance. \cref{sec:fqi_proof} sketches the proof, and \cref{sec:fqi_output} explains why a non-stationary policy avoids the drift and has $H^2$ dependence. Full proofs are in \cref{part:fqi} of the appendix.

\subsection{Main Results}
\label{sec:fqi_main}
\begin{theorem}[$H^4$ lower bound for last-iterate FQI]
\label{thm:fqi}
There exist absolute constants $c,\veps_0,\delta_0>0$ and $n_0\in\mathbb N$ such that the following holds. For every $\gamma\in[3/4,1)$, $\veps\in(0,\veps_0]$ and $\delta\in(0,\delta_0]$, there exist an MDP $\fqiM$ with $\abs\cS=6$ and $\abs\cA=3$, a class $\cF_c$ with $\abs{\cF_c}=O(H^2)$, and a data distribution $\mu$ such that:
\begin{enumerate}
    \item \cref{assu:realizability,assu:completeness} hold; \cref{assu:concentrability} holds with $C\le18$.
    \item Let $\pi_K$ be the greedy policy of the $K$-th iterate of FQI (\cref{algo:fqi}) with the class $\cF_c$ on $n\ge n_0$ i.i.d.\ samples from $\mu$. For every initialization $f_0\in\cF_c$ and every $K\ge2H$, if $\pi_K$ is $\veps\Vmax$-optimal with probability at least $1-\delta$, then
    \[
    n\ \ge\ c\cdot\frac{H^4\ln(1/\delta)}{\veps^2}.
    \]
    \item The failure arises from iterates that do not converge. There are two functions $h_0,h_1\in\cF_c$, whose greedy policies are not $\veps\Vmax$-optimal, and an event $\cE_n$ with
    \[
    \Pr(\cE_n)\ \ge\ \exp\bigl(-O(1+\veps^2n/H^4)\bigr)\qquad\text{for every }n\ge n_0,
    \]
    on which, from every initialization $f_0\in\cF_c$, the iterates of FQI reach $\{h_0,h_1\}$ within $2H$ steps and alternate between them thereafter.
\end{enumerate}
\end{theorem}

\cref{thm:fqi} is tight. On its instance, where $C\le18$ and $\abs{\cF_c}=O(H^2)$, the guarantee of \citet[Theorem~2]{chen2019}, which depends on $\abs\cF$ only logarithmically, reduces to $\wt O(H^4\ln(1/\delta)/\veps^2)$. With $C$ held constant and $\abs\cF$ polynomial in $H$, the worst-case sample complexity of last-iterate FQI under \cref{assu:concentrability,assu:realizability,assu:completeness} is therefore $\wt\Theta(H^4\ln(1/\delta)/\veps^2)$. The cycle is driven by sampling noise alone. There is no optimization error, as every iterate is the exact minimizer of the empirical loss. Furthermore, there is no approximation error, as the class contains exact Bellman updates of all members, thus it does not suffer from typical representational failures \citep{tsitsiklis1996}. The statistical error from the deviation of the empirical Bellman update from the true one is enough to attain the worst-case $H^2$ error amplification of AVI. Prior work attains this amplification with errors chosen adversarially at each iteration \citep{bertsekas1996,scherrer2012}.

In addition, the failure is persistent. FQI reuses the same dataset at every iteration (\cref{algo:fqi}), thus the iterates are determined by $\cD$ and $f_0$, and whether $\cE_n$ occurs depends on the dataset alone. On $\cE_n$, the iterates enter the cycle from every initialization after a burn-in of at most $2H$ iterations and alternate between $h_0$ and $h_1$ thereafter, thus running FQI longer does not help. Some burn-in is unavoidable for a statement that holds from every initialization, since from $f_0=\Qstar$ the output is optimal at $K=0$.

\paragraph{The gap comes from the drift, which a reverse-order policy avoids} The factor of $H^2$ between \cref{thm:fqi} and the minimax rate of \cref{thm:minimax} arises when we use the stationary greedy policy of the last FQI iterate, which incurs a large Bellman target drift, $\cT f_{k-1}-\cT f_k$, when the iterates do not converge. A \emph{reverse-order policy} $\bar\pi_K$, which plays the greedy policy of $f_{K-t}$ at time $t<K$ and arbitrary actions afterwards, avoids this drift. This is known. For AVI with sup-norm errors of size $\epsilon$ per iteration, \citet{scherrer2012,lesner2015} show that periodic non-stationary policies of this kind lose $O(\epsilon H)$, whereas the last greedy policy loses $O(\epsilon H^2)$, and that both bounds are tight; \citet{lesner2015} also give a bound for $L_2(\mu)$ errors under concentrability coefficients. For FQI on an offline dataset, \citet[Section~2.1]{jiang2023fqi} observes that the reverse-order policy saves a factor of the horizon over the last greedy policy, and states the corresponding error-propagation bound \citep[Lemma~2]{jiang2023fqi}. Combined with the regression bound of \citet{chen2019}, it gives the quadratic rate for FQI with no change to the iterates. We state this guarantee in our notation and include a proof for completeness (\cref{sec:fqi_output,app:reverse}). 

\begin{proposition}[Reverse-order output; adapted from \citealp{scherrer2012,lesner2015}]
\label{prop:reverse}
Let an MDP, a data distribution $\mu$ and a finite class $\cF$ satisfy \cref{assu:concentrability,assu:realizability,assu:completeness}. For FQI (\cref{algo:fqi}) with any $f_0\in\cF$, the reverse-order policy $\bar\pi_K$ is $\veps\Vmax$-optimal with probability at least $1-\delta$ whenever
\[
K\ = \Omega(H\ln(1/\veps))\qquad\text{and}\qquad n=\Omega(\frac{CH^2\ln(\abs\cF^2/\delta)}{\veps^2}).
\]
\end{proposition}

What was not known is whether the last greedy policy actually loses this factor. \cref{thm:fqi} shows that it does, and on its instance the two outputs can be compared on the same iterates.

\begin{corollary}[Reverse-order policy on the hard instance]
\label{cor:reverse_fqi}
On the instance of \cref{thm:fqi}:
\begin{enumerate}
\item For $K\ge H\ln(4/\veps)$, $\bar\pi_K$ is $\veps\Vmax$-optimal with probability at least $1-\delta$ whenever $n=\Omega\bigl(H^2\ln(H/\delta)/\veps^2\bigr)$.
\item On the event $\cE_n$ of \cref{thm:fqi}, for every $f_0\in\cF_c$ and every choice of actions after time $K-1$, $\Jstar-J(\bar\pi_K)=\Omega(\veps\Vmax/H)$ for every $K\ge2H$, and $\Jstar-J(\bar\pi_K)=\Theta(\veps\Vmax/H)$ for every $K\ge2H+H\ln H$. This is a factor of $H$ less than $\Jstar-J(\pi_K)=\Omega(\veps\Vmax)$.
\end{enumerate}
\end{corollary}

\subsection{Warm-up: A Small Error Supports a Costly Cycle}
\label{sec:decision}

Under \cref{assu:concentrability}, the policy loss of $\pi_f$ is bounded by the Bellman error of $f$ \citep[Eq.~(9)]{xie2020}, where the occupancy-based coefficient of that bound is at most $C$:
\begin{equation}
\label{eq:policy_loss_l2}
J(\pi^\star)-J(\pi_f)\ \le\ 2\sqrt{C}\,H\,\nrm{f-\cT f}_{2,\mu}.
\end{equation}
With $\epsilon_k\ldef f_k-\cT f_{k-1}$ for $k\ge1$, the Bellman error of an FQI iterate decomposes as
\begin{equation}
\label{eq:bellman_error_main}
f_k-\cT f_k=\underbrace{\epsilon_k}_{\text{regression error}}+\underbrace{(\cT f_{k-1}-\cT f_k)}_{\text{Bellman target drift}}.
\end{equation}
\cref{algo:fqi} controls only the regression error. Under \cref{assu:completeness} and finite $\cF$, with probability at least $1-\delta$, simultaneously for all $k\ge1$ \citep[Lemma~16]{chen2019},
\begin{equation}
\label{eq:regression_upper}
\nrm{\epsilon_k}_{2,\mu}^2 \;\le\; \frac{56\,\Vmax^2\ln(\abs\cF^2/\delta)}{3n}.
\end{equation}
If the Bellman error consisted of the regression error alone, \cref{eq:policy_loss_l2,eq:regression_upper} would give an $\veps\Vmax$-optimal policy with $n=O(CH^2\ln(\abs\cF/\delta)/\veps^2)$ samples, matching the horizon dependence of MSBO \citep[Corollary~7]{xie2020} and of \cref{thm:minimax}. The additional $H^2$ in \cref{thm:fqi} can therefore only come from the Bellman target drift. By $\gamma$-contraction of $\cT$, the drift is at most $\gamma\nrm{f_k-f_{k-1}}_\infty$ in sup norm, and it vanishes when the iterates reach a fixed point. This matches the observation that a fixed point of FQI minimizes the minimax Bellman-residual objective \citep[Proposition~1]{chen2019} and inherits its guarantee \citep[footnote~5]{xie2020}.

When the iterates do not converge, sup-norm errors of size $\epsilon$ at every iteration still keep them within $\epsilon H$ of $\Qstar$ in the limit, since $\nrm{f_k-\Qstar}_\infty\le\gamma\nrm{f_{k-1}-\Qstar}_\infty+\epsilon$ \citep{bertsekas1996}, but consecutive iterates can then be $O(2\epsilon H)$ apart. The drift is then $O(\epsilon H)$ and dominates the Bellman error, in which case \cref{eq:policy_loss_l2} only guarantees a policy loss of $O(\epsilon H^2)$. This loss is attained by the classical error amplification of AVI with adversarially chosen per-iteration errors (\citealp[Example~6.4]{bertsekas1996}; \citealp[Example~1]{scherrer2012}). The decision component below attains it for the simplest form of non-convergence, a pair of functions that are each fitted to the Bellman update of the other. \cref{sec:stochastic} then shows that sampling supplies the errors it needs.

\subsubsection{Decision Component}
\begin{figure}[ht]
\centering
\begin{tikzpicture}[
  st/.style={circle, draw, minimum size=0.75cm, inner sep=1pt},
  lab/.style={font=\scriptsize}]
\node[st] (s0) at (0,0) {$s_0$};
\node[st] (s1) at (4,0) {$s_1$};
\node[st] (e) at (2,-2) {$e$};
\draw[->] (s0) to[bend left=18] node[lab,above]{move, $-\zeta/2$} (s1);
\draw[->] (s1) to[bend left=18] node[lab,below=2pt]{move, $-\zeta/2$} (s0);
\path[->] (s0) edge[loop above] node[lab]{stay, $-\gamma B$} (s0);
\path[->] (s1) edge[loop above] node[lab]{stay, $-\gamma B$} (s1);
\draw[->] (s0) to node[lab,below left=-2pt]{exit, $0$} (e);
\draw[->] (s1) to node[lab,below right=-2pt]{exit, $0$} (e);
\path[->] (e) edge[loop right] node[lab]{$0$} (e);
\end{tikzpicture}
\caption{The decision component of $\fqiM$. Every state has three actions. Edge labels are (action, reward); an edge with no action is taken by all three actions. $B$ and $\zeta$ are positive constants. 
The decision component is reachable and has $9$ state-action pairs, each with $\mu$-mass $1/18$.
}
\label{fig:decision}
\end{figure}
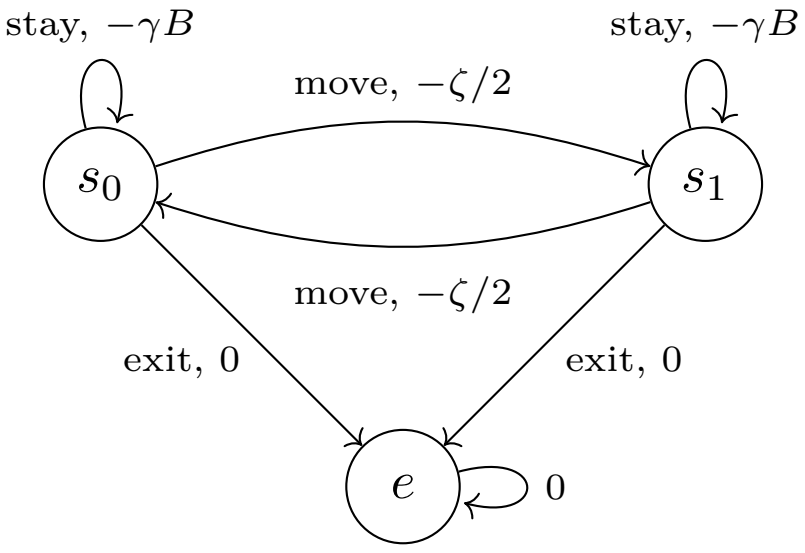
The decision component, shown in \cref{fig:decision}, has \emph{decision states} $s_0,s_1$, an exit state $e$, and $\cA=\{\textit{move},\textit{stay},\textit{exit}\}$. For $p\in\{0,1\}$, from $s_p$, \textit{move} goes to $s_{1-p}$, \textit{stay} remains at $s_p$, and \textit{exit} goes to $e$. The rewards are
\begin{equation}
\label{eq:decision_rewards}
R(s_p,\textit{move})=-\zeta/2,\qquad R(s_p,\textit{stay})=-\gamma B,\qquad R(s_p,\textit{exit})=R(e,\cdot)=0 .
\end{equation}
All transitions are deterministic, and the initial distribution $d_0$ is uniform on $\{s_0,s_1\}$. For $\gamma\ge3/4$ (that is, $H\ge4$) and a scale $\nu>0$, which will be the size of the error at every iteration, the parameters are
\begin{equation}
\label{eq:params}
\zeta\ldef\nu,\qquad D\ldef\frac{H\nu}2,\qquad \eta\ldef\frac{\nu}{4\gamma^2},\qquad B\ldef D-\eta .
\end{equation}
The rewards lie in $[-b,0]$ when $\gamma H\nu\le2b$. Since rewards are nonpositive and \textit{exit} costs nothing, exiting immediately is optimal, thus $\Vstar=0$ on the decision component and $\Jstar=0$.

We call a state-action pair a \emph{cell}, and $f(s,a)$ the entry of $f$ at the cell $(s,a)$. We consider two functions $h_0,h_1$, the \emph{cycle functions}, that are each the Bellman update of the other up to an error of $\nu$ at a single cell:
\begin{equation}
\label{eq:cycle_identity}
h_p=\cT h_{1-p}+\nu\cdot\ind\{(s_{1-p},\textit{move})\},\qquad p\in\{0,1\}.
\end{equation}
The right-hand side is a $\gamma$-contraction of the pair $(h_0,h_1)$, thus \cref{eq:cycle_identity} has a unique solution, and by symmetry the two functions are mirror images of each other, $h_1(s_1,a)=h_0(s_0,a)$ and $h_1(s_0,a)=h_0(s_1,a)$. We call $s_{1-p}$ the \emph{carrier} state of $h_p$, $(s_{1-p},\textit{move})$ its \emph{carrier cell}, and $s_p$ its \emph{trap} state. Two entries of $h_p$ drive the construction, and both exceed the value $0$ of \textit{exit}:
\begin{equation}
\label{eq:cycle_entries}
\underbrace{h_p(s_{1-p},\textit{move})=D}_{\text{carrier: an overestimate of order }\nu H}\qquad\text{and}\qquad\underbrace{h_p(s_p,\textit{stay})=\gamma\eta}_{\text{trap: \textit{stay} beats \textit{exit}}} .
\end{equation}
We write $\pi_p$ for the greedy policy of $h_p$ and let $\cF_r\ldef\{h_0,h_1,\Qstar\}$, which is realizable but not complete. As in \cref{algo:fqi}, $\Lempd(f;h)$ denotes the empirical loss of $f$ against the targets $r+\gamma V_h(s')$ of $h$ on $\cD$.

\begin{lemma}[Properties of the decision component]
\label{lem:decision}
Under \cref{eq:params}, for $p\in\{0,1\}$:
\begin{enumerate}
\item[(i)] (\emph{Cycle}) $V_{h_p}(s_{1-p})=D$ is attained only by \textit{move}, and $V_{h_p}(s_p)=\gamma\eta$ only by \textit{stay}. Hence $\pi_p$ stays at the trap and moves from the carrier into the trap.
\item[(ii)] (\emph{Loss}) $\pi_p$ is in the trap immediately when initialized on $s_p$, and there after one \textit{move} when initialized on $s_{1-p}$, thus
\begin{equation}
\label{eq:cycle_loss}
\Jstar-J(\pi_p)\ >\ c_0\,\nu H^2,\qquad c_0\ldef\tfrac1{10}.
\end{equation}
\end{enumerate}
\end{lemma}

\paragraph{One error produces both factors of $H$} If $h_0$ and $h_1$ are each the empirical risk minimizer against the other, then $f_{k+1}=f_{k-1}$ and the iterates alternate. By \cref{eq:cycle_identity}, the regression error $\epsilon_k$ is $\nu$ at the carrier cell of $f_k$ and zero elsewhere on the decision component. Both factors of $H$ come from this one error.

\emph{The carrier compounds the error.} Let $v\ldef h_p(s_{1-p},\textit{move})$ be the carrier entry. By \cref{eq:cycle_identity} and the symmetry of $h_0,h_1$, it satisfies the fixed-point equation $v=-\zeta/2+\gamma v+\nu$. The solution $v=H(\nu-\zeta/2)=D$ overestimates $\Qstar(s_{1-p},\textit{move})=-\zeta/2$ by $\Theta(\nu H)$. The same overestimate appears in the drift. The Bellman target of $f$ at the carrier cell is $-\zeta/2+\gamma V_f(s_p)$, and the two iterates disagree about this value: $V_{h_{1-p}}(s_p)=D$ through the carrier of $h_{1-p}$; $V_{h_p}(s_p)=\gamma\eta$ through the trap of $h_p$. Hence, $(\cT h_{1-p}-\cT h_p)(s_{1-p},\textit{move})=\Theta(\nu H)$.

\emph{The trap pays for it over $\Theta(H)$ steps.} By \cref{eq:cycle_identity}, the \textit{stay} entry of $h_p$ at its trap is $-\gamma B+\gamma V_{h_{1-p}}(s_p)$, where $V_{h_{1-p}}(s_p)=D$. The penalty $\gamma B=\Theta(\nu H)$ is thus incurred at the trap of $h_p$, while the value that justifies paying it is the overestimate created at the carrier cell of the \emph{other} function. Since $D-B=\eta>0$, \textit{stay} beats \textit{exit} by a margin of $\gamma\eta=\Theta(\nu)$. Therefore, $\pi_p$ remains in the trap, pays $\gamma B$ at every step, and loses $\gamma BH=\Theta(\nu H^2)$ from $s_p$.\footnote{A \textit{move} loop cannot play this role. Under \textit{move}, the state that pays $\zeta/2$ is also the state whose entry carries the error, which caps the loss at $O(\nu H)$ however the error is allocated (\cref{lem:moveloop} in \cref{app:decision}). The \textit{stay} loop separates the state that carries the error from the state that pays for it.}

\paragraph{Completeness breaks the deterministic cycle}
Over the incomplete class $\cF_r$, $h_0, h_1$ already form a cycle. When the current iterate is $h_{1-p}$, the regression target at the carrier cell is $(\cT h_{1-p})(s_{1-p},\textit{move})=D-\nu$ by \cref{eq:cycle_identity}. This is within $\nu$ of $h_p$, but $\Theta(\nu H)$ away from $h_{1-p}$ and $\Qstar$, thus FQI over $\cF_r$ selects $h_p$ whenever the data contain the carrier cell (\cref{app:decision}). Such a cycle is the known failure of fitted value iteration without completeness \citep{tsitsiklis1996,baird1995}, and disappears under completeness. The transitions of the decision component are deterministic, thus  the exact update $\cT h_{1-p}$ has zero empirical loss and FQI selects it over $h_p$ if $\cF$ satisfies \cref{assu:completeness}. For the cycle to persist under a complete class, the targets must be stochastic. We introduce the anchor to provide this randomness.

\subsection{Statistical Forcing under Completeness}
\label{sec:stochastic}
\subsubsection{Stochastic Anchor}
\begin{figure}[ht]
\centering
\begin{tikzpicture}[
  st/.style={circle, draw, minimum size=0.75cm, inner sep=1pt},
  lab/.style={font=\scriptsize}]
\node[st] (x) at (0,-1) {$x$};
\node[st] (+) at (2,0) {$u_+$};
\node[st] (-) at (2,-2) {$u_-$};
\draw[->] (x) to node[lab, above, sloped, align=center]{$0$\\(\textit{w.p.}\ $\frac{1}{2}$)} (+);
\draw[->] (x) to node[lab, above, sloped, align=center]{$0$\\(\textit{w.p.}\ $\frac{1}{2}$)} (-);
\path[->] (+) edge[loop right] node[lab]{$b$} (+);
\path[->] (-) edge[loop right] node[lab]{$-b$} (-);
\end{tikzpicture}
\caption{The stochastic anchor of $\fqiM$. Edge labels are rewards, and $b$ is a positive constant. The anchor is unreachable, and $\mu$ places mass $1/2$ on $x$. }
\label{fig:anchor}
\end{figure}
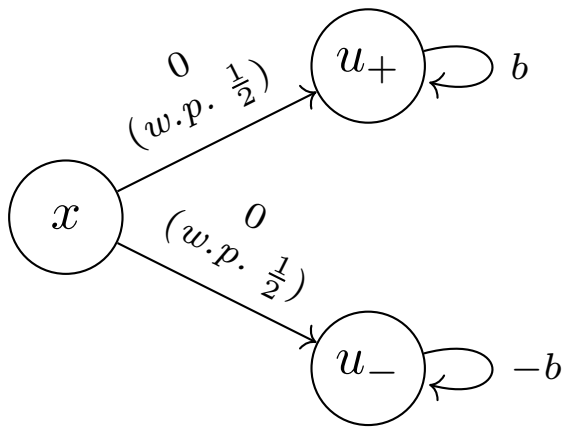

The anchor, shown in \cref{fig:anchor}, consists of the states $\{x,u_+,u_-\}$. $u_\pm$ are absorbing with reward $\pm b$. From $x$, every action gives reward $0$ and moves to $u_+$ or $u_-$ with probability $\tfrac12$ each. Thus $\Vstar(u_\pm)=\pm bH$ and $\Qstar(x,\cdot)=0$: the two outcomes at $x$ cancel in expectation, but not in samples. For $\cD=\{(s_i,a_i,r_i,s'_i)\}_{i=1}^n$ consisting of i.i.d.\ samples from $\mu$, let $\cI_x\ldef\{i:s_i=x\}$ index the anchor samples and $n_x\ldef\abs{\cI_x}$. For $i\in\cI_x$, let $\sigma_i\in\{+1,-1\}$ be the sign with $s'_i=u_{\sigma_i}$. The empirical imbalance of the signs and the error at $x$ are
\begin{equation}
\label{eq:lambda}
Z\ldef\frac1{n_x}\sum_{i\in\cI_x}\sigma_i,\qquad \lambda\ldef\gamma bHZ=\tfrac{\gamma}{2}\Vmax Z;\qquad Z=0\ \text{when}\ n_x=0.
\end{equation}

For every $f$ with $f(u_\pm,\cdot)=\pm bH$, the regression target of a sample $i\in\cI_x$ is $\gamma bH\sigma_i$. The average target at $x$ is therefore $\lambda$ at every iteration since the anchor supplies the same error to every regression step. This error has mean zero and, with $n_x=\Theta(n)$ samples at $x$, fluctuates at the scale $\Vmax/\sqrt n$, the largest order that \cref{eq:regression_upper} allows up to the logarithmic factor. No policy reaches the anchor, so it affects neither the loss of any policy nor the concentrability coefficient; its only role is to supply the error. Turning it into policy loss is the task of the decision component.

\subsubsection{The Hard Instance}
The MDP $\fqiM$ is the disjoint union of the decision component (\cref{fig:decision}) and the stochastic anchor (\cref{fig:anchor}); the two are coupled through the function class. All rewards lie in $[-b,b]$ and all values in $[-bH,bH]$.\footnote{The rewards and values are shifted by a constant without loss of generality, see \cref{app:prelim_shift}} The initial distribution $d_0$ remains uniform on $\{s_0,s_1\}$, and the data distribution $\mu$ is
\begin{equation}
\label{eq:fqi_mu}
\mu(\{x\}\times\cA)=\frac12,\qquad \mu(s,a)=\frac1{18}\quad\text{for }(s,a)\in\cX_d\ldef\{s_0,s_1,e\}\times\cA .
\end{equation}
To couple the two components, we extend $h_0,h_1,\Qstar$ to the anchor as
\begin{equation}
\label{eq:anchor_values}
h_p(x,\cdot)=\nu,\qquad \Qstar(x,\cdot)=0,\qquad h_p(u_\pm,\cdot)=\Qstar(u_\pm,\cdot)=\pm bH,
\end{equation}
so that $\Qstar$ is still optimal on $\fqiM$. For every $f$ with $f(u_\pm,\cdot)=\pm bH$, $\cT f$ has value $0$ at $x$, hence $h_p$ differs from $\cT h_{1-p}$ at only the carrier cell and $x$, by $\nu$ at each. The class $\cF_h$ is the closure of $\cF_r$ under $\cT$,
\begin{equation}
\label{eq:func_cr}
\cF_h\ldef\{\cT^mh_p:\ p\in\{0,1\},\ m\ge0\}.
\end{equation}
The closure is finite. Each application of $\cT$ moves the overestimate of $h_p$ to the other decision state, discounts it by $\gamma$, and subtracts $\zeta/2$, thus it vanishes after at most $H$ updates, and one further update returns $\Qstar$. Within the class, only the two cycle functions take a positive value at $x$. A sufficiently large average target $\lambda$ (\cref{eq:lambda}) therefore favors one of them, together with its values on the decision component.

\paragraph{Ramp functions enable arbitrary initialization}
An anchor error of order $\nu$ sustains the cycle but does not start it: from $f_0=\Qstar$, the regression over $\cF_h$ returns $\Qstar$ unless the anchor error is of order $\nu H^2$ (\cref{app:ramp_class}). The class $\cF_c$ of \cref{thm:fqi} therefore adds a chain of \emph{ramp functions} $g_0,\dots,g_{\kstar}$ from $g_0=\Qstar$ to a cycle function $g_{\kstar}\in\{h_0,h_1\}$, along which FQI climbs with an error of order $\nu$ at every step. Each ramp function is the Bellman update of its predecessor up to an error at its carrier cell and at $x$,
\begin{equation}
\label{eq:ramp_identity}
g_{k+1}=\cT g_k+3\nu\cdot\ind\{(\wt\kappa_{k+1},\textit{move})\}+\nu\cdot\ind\{x\},\qquad 0\le k\le\kstar-2,
\end{equation}
where the carrier state of $g_k$, which we denote as $\wt\kappa_k$, alternates between $s_0$ and $s_1$, starting at $s_0$. This is the cycle identity of \cref{eq:cycle_identity} with $3\nu$ in place of $\nu$. By \cref{eq:ramp_identity}, the carrier entries of the ramp functions follow the recursion
\begin{equation}
\label{eq:ramp_recursion}
\wt w_0\ldef0,\qquad\wt w_{k+1}\ldef\gamma\wt w_k+\tfrac52\nu,
\qquad\text{so that}\qquad
\wt w_k=5D(1-\gamma^k),
\end{equation}
that is, $g_k(\wt\kappa_k,\textit{move})=\wt w_k$ for $1\le k<\kstar$, where $\kstar\ldef\min\{k\ge1:\wt w_k\ge D\}\le H$ is the first step at which the recursion reaches the carrier entry $D$ of the cycle functions. The chain ends at this step with the cycle function $g_{\kstar}$, whose carrier is $\wt\kappa_{\kstar}$ and whose carrier entry is $D$. $3\nu$ is needed for this as with an error of $\nu$, the recursion would give $D(1-\gamma^k)$, which never reaches $D$. The class $\cF_c$ is the closure under $\cT$ of the ramp and cycle functions,
\begin{equation}
\label{eq:func_f}
\cF_c\ldef\{\cT^mg:\ g\in\{g_1,\dots,g_{\kstar},h_0,h_1\},\ m\ge0\},
\end{equation}
and has size $O(H^2)$. It contains $\Qstar$ and is closed under $\cT$, thus \cref{assu:realizability,assu:completeness} hold, and \cref{assu:concentrability} holds with $C\le18$, since no policy reaches the anchor and $\mu(s,a)=\tfrac1{18}$ on the decision component.

\paragraph{A deviation at the anchor selects the cycle function}
Write $\wh\mu_\cD$ for the empirical distribution of $(s,a)$ in $\cD$, $\wh\mu_x\ldef n_x/n$, and $f(x)$ for the common value of $f(x,\cdot)$. Every $f\in\cF_c$ has $f(u_\pm)=\pm bH$, and $f(x)=\nu$ if $f$ is a cycle function or a ramp function $g_{k\ge1}$, and $f(x)=0$ otherwise. Consequently, for every dataset with $n_x\ge1$ and every $f,h\in\cF_c$, the empirical loss splits into an anchor part and a decision part (\cref{app:instance}):
\begin{equation}
\label{eq:combined_loss}
\Lempd(f;h)=\wh\mu_x\bigl(f(x)-\lambda\bigr)^2+\sum_{(s,a)\in\cX_d}\wh\mu_\cD(s,a)\bigl(f(s,a)-(\cT h)(s,a)\bigr)^2+K_\cD,
\end{equation}
where $K_\cD$ does not depend on $f$ or $h$. Candidates can therefore be compared on each part separately.

Consider the regression step from $h_{1-p}$, first among the candidates in $\cF_h$. Among the candidates with value $0$ at $x$, the exact update $\cT h_{1-p}$ is best, since it has zero loss on the decision component. Among $\{h_0,h_1\}$, which have value $\nu$ at $x$, $h_p$ is better when the carrier cell is sampled, as in the comparison over $\cF_r$ in \cref{sec:decision}. It therefore remains to compare $h_p$ and $\cT h_{1-p}$, which differ at the carrier cell and at $x$:
\begin{equation}
\label{eq:loss_comparison}
\Lempd(h_p;h_{1-p})-\Lempd(\cT h_{1-p};h_{1-p})
=\underbrace{\wh\mu_\cD(s_{1-p},\textit{move})\,\nu^2}_{\text{carrier penalty}}
-\underbrace{\wh\mu_x\,\nu\,(2\lambda-\nu)}_{\text{anchor advantage}}.
\end{equation}
The first term is what $h_p$ pays for missing its deterministic target by $\nu$ at the carrier cell. The second is what it gains at the anchor, $\wh\mu_x\bigl[\lambda^2-(\lambda-\nu)^2\bigr]$, for being closer to the empirical target $\lambda$. For $\lambda\ge\nu$, the advantage is at least $\wh\mu_x\nu^2$, and $\mu$ places nine times as much mass on $x$ as on the carrier cell, thus the advantage exceeds the penalty when the empirical masses are close to those of \cref{eq:fqi_mu}. Thus, the step from $h_{1-p}$ favors $h_p$, and by symmetry vice versa; the iterates alternate. For $\lambda<\nu/2$, the anchor favors candidates with value $0$, and when every cell of the decision component is sampled, the regression returns the exact update. 

Over $\cF_c$, a ramp function wins its regression step the same way a cycle function does. Among the candidates with value $\nu$ at $x$, it has the smallest loss on the decision component. Against the candidates with value $0$ at $x$, it pays a larger penalty on the decision component than a cycle function does in \cref{eq:loss_comparison}, and its gain at the anchor exceeds this penalty once $\lambda\ge5\nu$ and the empirical masses of the anchor and of the nine cells are close to their $\mu$-masses (\cref{app:ramp}).

\subsection{\texorpdfstring{Proof Sketch for \cref{thm:fqi}}{Proof Sketch for the Lower Bound}}
\label{sec:fqi_proof}

The failure of last-iterate FQI follows from a single event of the dataset, the cycle event:
\begin{equation}
\label{eq:cycle_event}
\cE_n\ldef\{\lambda\ge5\nu\}\cap\cG,
\end{equation}
where $\cG$ is the event that the empirical masses of the anchor and of the nine cells of the decision component are close to their $\mu$-masses in \cref{eq:fqi_mu}: $\wh\mu_x\ge\tfrac25$, and $\wh\mu_\cD(s,a)$ is within a factor $1\pm\tfrac1{20}$ of $\tfrac1{18}$ for every $(s,a)\in\cX_d$. We show that on $\cE_n$, FQI enters the cycle within $2H$ iterations from every initialization, and then bound the probability of $\cE_n$ from below.

\paragraph{The iterates enter the cycle on $\cE_n$}
On $\cG$ with $\lambda\ge\nu$, and in particular on $\cE_n$, \cref{eq:loss_comparison} is negative for both $p\in\{0,1\}$, and $h_p$ is the unique minimizer of $\Lempd(\cdot\,;h_{1-p})$ over $\cF_h$ (\cref{app:lem_selection}). With the class $\cF_c$, FQI on $\cE_n$ started from any $f_0\in\cF_c$ follows exact updates until it reaches a ramp or cycle function, which takes at most $H+1$ steps. It then climbs to a cycle function within $H-1$ more.

\begin{lemma}[The cycle on $\cE_n$]
\label{lem:fqi_cycle}
Let $\gamma\ge3/4$, $\gamma H\nu\le2b$. On $\cE_n$, for FQI (\cref{algo:fqi}) with class $\cF_c$ on $\cD$:
\begin{enumerate}
\item[(i)] (\emph{Cycle}) For $p\in\{0,1\}$, $h_p$ is the unique minimizer of $\Lempd(\cdot\,;h_{1-p})$ over $\cF_c$. Hence the iterates alternate between $h_0$ and $h_1$ once they reach either.
\item[(ii)] (\emph{Entry}) From every initialization $f_0\in\cF_c$ and for every choice of the empirical minimizers, the iterates reach $\{h_0,h_1\}$ within $2H$ steps. Hence $\pi_K\in\{\pi_{h_0},\pi_{h_1}\}$ for every $K\ge2H$.
\end{enumerate}
\end{lemma}

On $\cE_n$, the conclusion does not depend on tie-breaking. The minimizer is unique at every step from a cycle function and from a ramp function $g_{k\ge1}$. At every other step, every minimizer is the exact update or a ramp or cycle function, thus every choice of the empirical minimizers reaches the cycle within $2H$ steps (\cref{lem:ramp_steps}).

\paragraph{The cycle event requires only a small deviation at the anchor}
The average anchor target is $\lambda=\tfrac\gamma2\Vmax Z$, where $Z$ is the mean of the $n_x$ i.i.d.\ signs at the anchor defined in \cref{eq:lambda}, and $n_x=\Theta(n)$ on $\cG$. The threshold $\lambda\ge5\nu$ requires $Z\ge10\nu/(\gamma\Vmax)$, which is $\Theta(\nu\sqrt n/\Vmax)$ standard deviations of $Z$. Since $\cG$ depends only on the sampled state-action pairs, a lower bound on the tail of $Z$ gives absolute constants $c_4,c_5>0$ and $n_0\in\mathbb N$ such that, for every $\nu\le c_5\Vmax$ and $n\ge n_0$ (\cref{app:lem_tails}),
\begin{equation}
\label{eq:cycle_prob}
\Pr(\cE_n)\ \ge\ \exp\bigl(-c_4(1+\nu^2n/\Vmax^2)\bigr).
\end{equation}

It remains to choose $\nu$. A smaller $\nu$ makes the event more likely, and by \cref{eq:cycle_loss}, the cycle policies fail to be $\veps\Vmax$-optimal as soon as $c_0\nu H^2\ge\veps\Vmax$. We take the smallest such value,
\begin{equation}
\label{eq:nu_scale}
\nu\ldef\frac{\veps\Vmax}{c_0H^2},
\end{equation}
which satisfies $\gamma H\nu\le2b$ and $\nu\le c_5\Vmax$ for $\veps\le\veps_0$. An anchor error of order $\veps\Vmax/H^2$ then suffices for a policy loss of $\veps\Vmax$, and \cref{eq:cycle_prob} becomes
\begin{equation}
\label{eq:cycle_prob_eps}
\Pr(\cE_n)\ \ge\ \exp\bigl(-O(1+\veps^2n/H^4)\bigr).
\end{equation}

This gives the three items of \cref{thm:fqi}. Item~1 was shown in \cref{sec:stochastic}, and item~3 combines \cref{lem:fqi_cycle} with \cref{eq:cycle_prob_eps}. For item~2, fix $f_0\in\cF_c$ and $K\ge2H$. On $\cE_n$, the output $\pi_K$ is not $\veps\Vmax$-optimal. Hence, if $\pi_K$ is $\veps\Vmax$-optimal with probability $\ge1-\delta$, then $\delta\ge\Pr(\cE_n)$, and plugging in \cref{eq:cycle_prob_eps} yields, for $\delta\le\delta_0$,
\[
n\ \gtrsim\ \frac{H^4\ln(1/\delta)}{\veps^2}.
\]

\subsection{A Non-stationary Output Gives Quadratic Horizon Dependence}
\label{sec:fqi_output}
\cref{thm:fqi} concerns the stationary greedy policy $\pi_K$ of the last iterate, whose loss is controlled through the Bellman error of $f_K$, which contains the drift (\cref{eq:bellman_error_main}). The bound for the reverse-order policy $\bar\pi_K$ of \cref{prop:reverse} does not contain it. This policy is greedy for $f_{K-t}$ at time $t$ and for $f_{K-t-1}$ at time $t+1$, thus each $f_k$ is compared with $\cT f_{k-1}$, the update it was fitted to. Under \cref{assu:concentrability} only the regression error enters its performance bound \citep[Lemma~2]{jiang2023fqi}:
\begin{equation}
\label{eq:reverse_bound}
\Jstar-J(\bar\pi_K)\ \le\ 2\sqrt C\,H\max_{1\le k\le K}\nrm{\epsilon_k}_{2,\mu}+2\gamma^K\Vmax .
\end{equation}
Compared with \cref{eq:policy_loss_l2}, the Bellman error of the last iterate is replaced by the largest regression error, and the last term accounts for the arbitrary actions after time $K-1$. The iterates and their drift are unchanged. \cref{prop:reverse} follows by combining \cref{eq:reverse_bound} with the regression bound \cref{eq:regression_upper}; we give the proof in \cref{app:reverse} for completeness.

The instance of \cref{thm:fqi} makes this explicit. On the cycle event, $f_k\in\{h_0,h_1\}$ for all $k\ge2H$, so for $K\ge2H$ the reverse-order policy alternates between $\pi_p$ and $\pi_{1-p}$ up to time $K-2H$, and the trap of each cycle function is the carrier of the other. After at most one step, it therefore plays \textit{move} at every state and pays $\nu/2$ per step instead of $\gamma B$. The drift is still present in the iterates, but the policy never acts on it: after $\pi_p$ it plays $\pi_{1-p}$, the greedy policy of the function to whose update $h_p$ was fitted. Its loss is thus $O(\veps\Vmax/H)+O(\gamma^{K-2H}\veps\Vmax)$, where the second term accounts for the burn-in iterates, which gives \cref{cor:reverse_fqi}. The $H^2$ gap thus arises from extracting a stationary policy from a last iterate that incurs drift.

\section{Discussion}
\label{sec:discussion}
Our results locate two gaps in the horizon dependence of offline RL with function approximation under \cref{assu:concentrability,assu:realizability,assu:completeness} (\cref{tab:summary}). The first is due to the data access: with generative access the dependence is linear (\cref{thm:generative}), whereas every offline learner needs $\Omega(H^2\ln(1/\delta)/\veps^2)$ samples (\cref{thm:minimax}), which MSBO attains. The second is due to the output of FQI: the greedy policy of its last iterate needs $\wt\Theta(H^4\ln(1/\delta)/\veps^2)$ samples (\cref{thm:fqi}), whereas the reverse-order policy built from the same iterates is known to attain the $H^2$ rate (\citealp{jiang2023fqi}; \cref{prop:reverse}). Both lower bounds are worst-case, and each matches an existing upper bound in its dependence on $(H,\veps,\delta)$, up to logarithmic factors for FQI. Furthermore, both hold $C$ constant and $\abs\cF$ constant or polynomial in $H$, thus they say nothing about the dependence on $C$ or $\ln\abs\cF$.

\paragraph{The gap from data access}
The first gap needs offline data and a state space that is large relative to the dataset: generative access restores the linear rate on the same family (\cref{cor:generative}), and so does a small state space, at the price of a factor $\abs\cS$ \citep{li2024}. For a family with $N$ decision states, our argument gives $n\ge c\cdot\min\{H^2\ln(1/\delta)/\veps^2,\,N/H\}$ (\cref{app:constants}). Furthermore, the state space need not be finite: the same bound holds on $[0,1]$, and the hardness comes from a hidden rate that is constant on fine intervals instead of from the absence of exactly repeated states (\cref{app:continuous_s}). The rate for a state space of moderate size is open, as our bound for general $N$ and the tabular bound of \citet{li2024} leave a gap. The two kinds of data access we compare are extremes, one transition per drawn pair or as many as the learner asks for, and the rate for data in between is open.

\paragraph{The gap from the last-iterate policy}
The second gap comes from the drift between the targets of consecutive iterates (\cref{eq:bellman_error_main}), which vanishes at a fixed point, where FQI has the $H^2$ rate (\cref{sec:decision}). A lower bound that holds for every large number of iterations, as in \cref{thm:fqi}, thus needs iterates that do not converge. We do not study how many iterations FQI needs on datasets for which it does converge. The reverse-order policy follows each iterate by the one it was fitted to (\cref{sec:fqi_output}), and MSBO \citep{antos2008,chen2019,xie2020} minimizes an estimate of the Bellman error $\nrm{f-\cT f}_{2,\mu}$, which compares each candidate with its own update; both methods avoid the drift.

The lower bound survives several changes to the instance and to the algorithm. The bound of \cref{thm:fqi} is tight on its own instance, where the failure probability is $\exp(-\Theta(\veps^2n/H^4))$ (\cref{app:selection}). The anchor need not be unreachable: the bound holds with $C\le9$ when every state has positive initial probability and $\mu$ is the state-action distribution of a policy at a single step (\cref{app:admissible}). Three further results are proved from a cycle initialization, and whether they hold from every initialization in the class is open. First, the cycle persists when each regression is solved only up to an additive error of order $\nu^2$ (\cref{app:approx_erm}). Second, averaging the iterates does not remove the gap. The greedy policy of the average removes a factor of $H$ from the loss on $\fqiM$, but on an instance with one additional state it fails as the last iterate does (\cref{app:average}). Third, a fresh batch at every iteration does not remove it either. On $\fqiM$, the cycle event would have to recur in every batch, which is unlikely, but on a modified instance the quartic bound holds in the number of samples per batch, up to a factor $\ln(K/\delta)$ and for batch sizes in a window (\cref{app:fresh}). Whether some stationary output of FQI other than the last iterate and the average attains the $H^2$ rate is open. 
\bibliographystyle{plainnat}
\bibliography{ref}
\clearpage

\appendix
\crefalias{section}{appendix}
\crefalias{subsection}{appendix}
\crefalias{subsubsection}{appendix}

\begin{center}
{\LARGE Appendix}
\end{center}

\renewcommand{\contentsname}{Table of Contents}
\addtocontents{toc}{\protect\setcounter{tocdepth}{2}}

{
  \tableofcontents
}

\section{Related Work}
\label{app:related}
This section complements the discussion of prior work in the introduction and \cref{sec:background}.

\paragraph{Horizon dependence in tabular RL}
How episode complexity scales with the horizon in time-homogeneous episodic tabular RL was posed as an open problem by \citet{jiang2018}. With nonnegative rewards and only a bound of one on the total return per episode, the known lower bounds had no polynomial horizon dependence, while the available general upper bounds did \citep{dann2015,azar2017}. \citet{wang2020} and \citet{zhang2021} resolved this question, establishing nearly horizon-free episode complexity. Under suitable data coverage, \citet{ren2021} obtained analogous episode bounds for offline tabular MDPs, and sample bounds linear in the horizon for linear MDPs with anchor points when counting transitions sampled at the anchors. In the discounted setting, counting individual transitions, the tabular rate with a generative model under our normalization is $\tilde\Theta(\abs\cS\abs\cA H/\veps^2)$ \citep{azar2013,sidford2018,agarwal2020,li2020}. \cref{thm:generative} shows that this linear dependence carries over to function approximation with generative data access.

\paragraph{Lower bounds and variance-aware rates in offline RL}
Lower bounds for offline RL with function approximation have mostly addressed whether a polynomial sample complexity is possible at all. Realizability alone does not suffice: the worst-case sample complexity can be exponential in the horizon or the feature dimension \citep{wang2021stat,zanette2021}, and even with concentrability it can grow polynomially with the size of the state space \citep{foster2022}. For policy evaluation, \citet{jia2024} show that realizability and polynomial all-policy concentrability still do not ensure polynomial sample complexity when the data consist of trajectories. They also identify the role of coverage in an aggregated transition model determined by the function class and the data distribution. Completeness does not suffice either when coverage is weakened: under partial coverage, even when $\mu$ covers an optimal policy, \citet{liu2026} give an information-theoretic lower bound showing that $\Qstar$-realizability and Bellman completeness are not sufficient for sample-efficient learning. Our lower bounds assume all-policy concentrability (\cref{assu:concentrability}), under which realizability and completeness do give polynomial guarantees, and concern the exponent of $H$. In the other direction, a rate linear in $H$ under our normalization is known for tabular offline RL, using repeated observations at covered state-action pairs to estimate conditional variances and construct Bernstein-style pessimistic updates \citep{li2024}. For linear MDPs, \citet{yin2022} obtain variance-aware guarantees by using the linear representation to estimate the conditional variances and to weight the regression. \cref{thm:minimax} shows that completeness does not give a rate linear in $H$ under our assumptions, and \cref{thm:generative} that repeated samples at the drawn pairs do, without completeness.

\paragraph{Fitted Q-iteration}
FQI is a representative offline RL algorithm \citep{ernst2005,riedmiller2005,szepes2009} and has been analyzed extensively within the literature on approximate dynamic programming \citep{munos2003,munos2007,munos2008,antos2008,chen2019}. Given a fixed dataset, it repeatedly regresses onto Bellman targets computed from the previous iterate and returns the greedy policy of the last one. This mechanism underlies much of value-based deep RL. DQN \citep{mnih2015} implements approximate neural fitted-Q updates using stochastic gradients, experience replay, and a target network; \citet{fan2020} analyze an idealized version of this procedure. Offline methods such as CQL \citep{kumar2020}, TD3+BC \citep{fujimoto2021}, and IQL \citep{kostrikov2022} retain bootstrapped regression and add modifications to account for distribution shift. Our second lower bound concerns exact FQI with its standard output: a reverse-order policy built from the same iterates attains the $H^2$ rate (\cref{prop:reverse}). A related algorithm-specific gap is known for synchronous Q-learning: for constant or rescaled-linear step sizes, \citet{li2021} show an extra factor of $H$ over the generative-model minimax rate for estimating $\Qstar$. They attribute that gap to the overestimation caused by maximization over actions, as it disappears when there is a single action; the gap here comes from the Bellman target drift of iterates that do not converge.

\paragraph{Non-convergence of FQI}
Classical examples of non-convergence in fitted or projected value iteration arise from projection error. When $\cF$ is not closed under $\cT$, projecting $\cT f$ back onto $\cF$ can distort the update, and the iteration can diverge even with exact expectations \citep{boyan1995,gordon1995,tsitsiklis1996}. In particular, the two-state example of \citet[Section~4]{tsitsiklis1996} diverges under realizability without completeness. Related instability also occurs with incremental TD updates \citep{baird1995,tsitsiklis1997}. Such instabilities form part of the broader deadly-triad phenomenon \citep{vanhasselt2018}; \citet{wang2021} document error amplification in offline policy evaluation with fixed, pre-trained representations. Completeness removes the projection error in exact population regression: the fitted function equals $\cT f$ $\mu$-almost surely. Under \cref{assu:concentrability}, this gives exact Bellman updates on every admissible distribution.

With finite data, this is no longer guaranteed: the empirical minimizer need not equal $\cT f$, so FQI is in general AVI. The $H^2$ amplification of per-iteration errors in the last greedy policy is classical \citep{bertsekas1996,scherrer2012}, and non-stationary policies can avoid the additional factor of $H$ \citep{scherrer2012,lesner2015} (\cref{sec:fqi_main,sec:decision}). These analyses allow adversarially chosen errors. \cref{thm:fqi} shows that sampling alone can generate errors attaining this amplification under completeness, through the Bellman target drift of the last iterate.

\section{Technical Tools}
\label{app:tools}

\begin{lemma}[Bernstein and empirical Bernstein; \citealp{maurer2009}, Theorems~3--4]
\label{lem:rs_bernstein}
Let $X_1,\dots,X_k$ be i.i.d.\ samples of a random variable $X\in[0,M]$ with mean $\bar X$ and variance at most $v$, and let $\hat X$ and $\hat v$ be the sample mean and the sample variance (with normalization $k-1$). For every $\ell>0$, each of the following holds with probability at least $1-e^{-\ell}$ and $1-2e^{-\ell}$ respectively, and likewise with $\hat X$ and $\bar X$ exchanged:
\[
\hat X-\bar X\le\sqrt{\frac{2v\,\ell}{k}}+\frac{2M\ell}{3k}\quad(k\ge1),
\qquad
\bar X-\hat X\le\sqrt{\frac{2\hat v\,\ell}{k}}+\frac{7M\ell}{3(k-1)}\quad(k\ge2).
\]
\end{lemma}

\begin{lemma}[Hoeffding's inequality]
\label{lem:hoeffding}
If $X_1,\dots,X_n$ are i.i.d.\ with values in $[0,1]$ and  mean $q$, then for every $a>0$,
\[
\Pr\Bigl(\Bigl|\frac1n\sum_{i=1}^nX_i-q\Bigr|>a\Bigr)\ \le\ 2e^{-2na^2},
\]
and each one-sided deviation has probability at most $e^{-2na^2}$.
\end{lemma}

\begin{lemma}[Rademacher tails]
\label{lem:rade}
Let $\sigma_1,\dots,\sigma_m$ be i.i.d.\ Rademacher, $m\ge1$, and $S_m\ldef\sum_{i=1}^m\sigma_i$. Then, with $c_1\ldef\tfrac1{23}$ and $c_2\ldef2$,
\[
\Pr(S_m\ge t\sqrt m)\ \le\ e^{-t^2/2}\quad\text{for all }t\ge0,\qquad\qquad
\Pr(S_m\ge t\sqrt m)\ \ge\ c_1e^{-c_2t^2}\quad\text{for }0\le t\le\tfrac12\sqrt m .
\]
\end{lemma}

\begin{proof}
For the \textit{upper bound}, let $X_i\ldef\tfrac12(1+\sigma_i)\in[0,1]$, with mean $\tfrac12$. Then 
\[
S_m\ge t\sqrt m \iff \tfrac1m\sum_iX_i-\tfrac12\ge t/(2\sqrt m),
\]
and the one-sided bound of \cref{lem:hoeffding} with $a=t/(2\sqrt m)$ gives $e^{-t^2/2}$.

For the \textit{lower bound}, we lower bound each point mass of $S_m$ and sum over a window of about $\sqrt m$ values.

Let $D(a\,\|\,q)$ denote the KL divergence between Bernoulli distributions with means $a\in[0,1]$ and $q\in(0,1)$. If $X\sim\mathrm{Bin}(m,q)$ and $1\le k\le m-1$, then \citep[Proposition~5.4, Eq.~(111)]{zhu2022}
\begin{equation*}
\Pr(X=k)\ \ge\ \frac1{\sqrt{2m}}\,e^{-mD(k/m\,\|\,q)}.
\end{equation*}
Let $\Lambda_m\ldef\{-m,-m+2,\dots,m\}$ denote the set of values that $S_m$ can take and $X\ldef\#\{i:\sigma_i=+1\}\sim\mathrm{Bin}(m,\tfrac12)$. Then $S_m=2X-m$, and for $j\in\Lambda_m$, $S_m=j$ if and only if $X=k$ with $k\ldef\tfrac{m+j}2$. Write $u\ldef j/m\in[-1,1]$, so that $k/m=\tfrac{1+u}2$. For $q=\tfrac12$, the KL divergence becomes
\[
D\bigl(\tfrac{1+u}2\,\big\|\,\tfrac12\bigr)=\tfrac{1+u}2\ln(1+u)+\tfrac{1-u}2\ln(1-u)=\sum_{i\ge1}\frac{u^{2i}}{2i(2i-1)}.
\]
The series shows that this divergence divided by $u^2$ is nondecreasing in $\abs u$, and it equals $\ln2$ at $\abs u=1$, hence $D\bigl(\tfrac{1+u}2\,\big\|\,\tfrac12\bigr)\le u^2\ln2$ for $\abs u\le1$.\footnote{With the convention $0\ln0=0$.} Therefore, for every $j\in\Lambda_m$ with $0\le j<m$, for which $1\le k\le m-1$,
\begin{equation}
\label{eq:rade_point}
\Pr(S_m=j)\ \ge\ \frac1{\sqrt{2m}}\,2^{-j^2/m}.
\end{equation}

Fix $0\le t\le\tfrac12\sqrt m$, so that $t\sqrt m\le m/2$. If $m\le3$, the event $\{S_m\ge t\sqrt m\}$ contains $\{S_m=m\}$, so its probability is at least $2^{-m}\ge\tfrac18\ge c_1$. Let $m\ge4$ and consider the window $W\ldef[t\sqrt m,\,(t+1)\sqrt m)\subseteq[0,m)$. Consecutive elements of $\Lambda_m$ differ by $2$, so $W$ contains at least $\lfloor\sqrt m/2\rfloor\ge\sqrt m/4$ of them, and each such $j$ satisfies $0\le j<m$ and $j^2/m\le(t+1)^2$. By \cref{eq:rade_point},
\[
\Pr(S_m\ge t\sqrt m)\ \ge\ \sum_{j\in\Lambda_m\cap W}\Pr(S_m=j)\ \ge\ \frac{\sqrt m}4\cdot\frac1{\sqrt{2m}}\,2^{-(t+1)^2}=\frac1{4\sqrt2}\,2^{-(t+1)^2}.
\]
Since $(t+1)^2\le2t^2+2$,
\[
\Pr(S_m\ge t\sqrt m)\ \ge\ \frac1{16\sqrt2}\,2^{-2t^2}=\frac1{16\sqrt2}\,e^{-(\ln4)t^2}\ \ge\ \tfrac1{23}\,e^{-2t^2}. \qedhere
\]
\end{proof}
For deviations of at most half a standard deviation, a second-moment argument gives a better constant than \cref{lem:rade}, for the two-sided event and without a range condition on $m$.

\begin{lemma}[Anti-concentration of a sign sum]
\label{lem:pz}
Let $S_m$ be a sum of $m\ge1$ i.i.d.\ Rademacher signs. Then $\Pr\bigl(\abs{S_m}\ge t\sqrt m\bigr)\ge\tfrac3{16}$ for every $t\le\tfrac12$.
\end{lemma}

\begin{proof}
The Paley--Zygmund inequality \citep{paley1932} states that a random variable $X\ge0$ with finite second moment satisfies $\Pr(X>\theta\,\E[X])\ge(1-\theta)^2\,(\E[X])^2/\E[X^2]$ for every $\theta\in[0,1]$. We apply it to $X=S_m^2$ with $\theta=\tfrac14$. Expanding the powers and using that the signs are independent with mean zero, $\E[S_m^2]=m$ and $\E[S_m^4]=m+3m(m-1)\le3m^2$, hence
\[
\Pr\bigl(S_m^2>\tfrac14m\bigr)\ \ge\ \bigl(1-\tfrac14\bigr)^2\frac{(\E[S_m^2])^2}{\E[S_m^4]}\ \ge\ \frac9{16}\cdot\frac13=\frac3{16}.\qedhere
\]
\end{proof}

\part{Proofs from \texorpdfstring{\cref{sec:minimax}}{Section \ref{sec:minimax}}}
\label{app:minimax}

This part proves the results of \cref{sec:minimax}, in the order of that section. \cref{app:generative} proves \cref{thm:generative} on generative data access; \cref{cor:generative}, which concerns the hard family, is proved with \cref{thm:minimax} in \cref{app:constants}. The results on offline data concern three hard instances, $\MinimaxWarmupM$, $\MinimaxM$ and the continuous instance of \cref{cor:minimax_continuous}, which share one mechanism. We therefore define a single object, the \emph{exit-rate MDP}, and prove its properties once (\cref{app:exit_mdp}); the lemmas behind \cref{thm:minimax} and the known-rate case (\cref{app:finite_proofs}) and the continuous state space (\cref{app:continuous_s}) then follow by specialization. Statements and explanations of \cref{sec:minimax} are not repeated here: each result is either proved as stated or obtained from a more general statement.

\section{Generative Data Access}
\label{app:generative}

A generative model returns, at any state-action pair, any number of independent draws $s'\sim P(\cdot\mid s,a)$. Each draw is one \emph{query} and returns one transition. The learner of \cref{thm:generative} draws its pairs from $\mu$, as an offline dataset does, and differs from an offline learner only in that it takes several queries at a drawn pair. We restate the theorem with its logarithmic factors.

\begin{theorem}[\cref{thm:generative} with explicit logarithmic factors]
\label{thm:generative_restated}
Let $\veps,\delta\in(0,1)$, and let an MDP, a finite class $\cF$ and a distribution $\mu$ satisfy \cref{assu:concentrability,assu:realizability}. There is a learner that, given $\veps$, $\delta$ and a valid bound $C$ in \cref{assu:concentrability}, draws state-action pairs from $\mu$, queries a generative model at the drawn pairs only, and returns an $\veps\Vmax$-optimal policy with probability at least $1-\delta$ using
\[
O\!\left(\frac{CH}{\veps^2}\,\ln^2\!\frac{2CH}{\veps^2}\,\ln\frac{2\abs\cF}{\delta}\right)
\]
queries. \cref{assu:completeness} is not required.
\end{theorem}

The proof follows the steps of \cref{sec:generative_proof}. \cref{app:gen_test} analyzes the test of a candidate at one pair and explains why it does not need completeness. \cref{app:gen_loss} shows that every bad candidate carries enough information on average, which is where the factor of $H$ is saved. \cref{app:gen_algo} specifies how many transitions the learner takes at each drawn pair, and \cref{app:gen_proof} proves \cref{thm:generative}.

We use the notation of \cref{sec:generative_proof}, with $z=(s,a)$ for a pair and $V_f(s)\ldef\max_{a'\in\cA}f(s,a')$, so that the Bellman target is $Z_f(z,s')=R(z)+\gamma V_f(s')\in[0,\Vmax]$, with mean $(\cT f)(z)$ and variance $\sigma_f^2(z)$. We recall from there the residual $e_f\ldef f-\cT f$ and the information $q_f$ of \cref{eq:gen_q},
\[
q_f(z)=\frac{e_f(z)^2}{\sigma_f^2(z)+\Vmax\abs{e_f(z)}},\qquad\text{so that}\qquad
\frac1{q_f(z)}=\frac{\sigma_f^2(z)}{e_f(z)^2}+\frac{\Vmax}{\abs{e_f(z)}},
\]
with $q_f(z)=0$ when $e_f(z)=0$, and that $f$ is \emph{bad} if $\pi_f$ is not $\veps\Vmax$-optimal.

\subsection{The Test at One Pair}
\label{app:gen_test}

The learner has to decide from transitions at $z$ whether the residual $e_f(z)$ of a candidate is zero.

\paragraph{With one sample per pair, MSBO uses completeness}
An offline dataset has one sample $s'_i\sim P(\cdot\mid z_i)$ at each drawn pair $z_i\sim\mu$. The estimate of the Bellman error is the average of $(f(z_i)-Z_f(z_i,s'_i))^2$ over the pairs, and its mean is \citep[Eq.~(3)]{chen2019}
\[
\E_{z\sim\mu}\,\E_{s'\sim P(\cdot\mid z)}\bigl[(f(z)-Z_f(z,s'))^2\bigr]=\nrm{f-\cT f}_{2,\mu}^2+\E_{z\sim\mu}\bigl[\sigma_f^2(z)\bigr].
\]
The second term is the variance of the target at each pair, and one sample at a pair gives no estimate of the variance there. MSBO therefore estimates the variance term with the class \citep{chen2019,xie2020}. For every $g\in\cF$, the squared distance from $g$ to the targets of $f$ has mean $\nrm{g-\cT f}_{2,\mu}^2+\E_{z\sim\mu}[\sigma_f^2(z)]$, with the same variance term. Under \cref{assu:completeness}, $\cT f\in\cF$, thus the minimum over $g\in\cF$ is the variance term alone, and subtracting it from the estimate for $f$ leaves the Bellman error. This is how MSBO removes the variance term; we do not claim that completeness is necessary for offline learning, and the minimal representational condition under concentrability is not known (\cref{sec:background}).

\paragraph{With several samples per pair, the variance is estimated directly}
With a generative model, the learner can request as many independent transitions at the same pair as it needs. Their targets are independent draws from the same distribution, thus their sample mean estimates $(\cT f)(z)$ and their sample variance estimates $\sigma_f^2(z)$. MSBO uses completeness only so that the class contains $\cT f$ and can supply these quantities across pairs, thus the test below does not need it. The class only has to contain a candidate with zero residual, which is realizability.

\paragraph{The test}
The test of \cref{eq:gen_test} uses $k\ge2$ transitions at $z$ and rejects $f$ when $\abs{f(z)-\hat Z}>\vartheta$, where $\vartheta$ denotes the right-hand side of \cref{eq:gen_test}. The threshold $\vartheta$ is the width of the empirical Bernstein bound of \cref{lem:rs_bernstein}, which uses the sample variance and thus requires $k\ge2$. This is the one place where repeated samples at a pair are used. By this bound in both directions, $\abs{\hat Z-(\cT f)(z)}\le\vartheta$ except with probability $4e^{-\ell}$. Hence $\Qstar$, for which $f(z)=(\cT f)(z)$, is rejected at $z$ with probability at most $4e^{-\ell}$, for every $z$, $k\ge2$ and $\ell>0$.

\paragraph{The number of transitions scales with the variance}
The quantity $q_f(z)$ comes from asking how many transitions the test needs to reject a candidate with $e_f(z)\ne0$. Since $f(z)-\hat Z=e_f(z)-\bigl(\hat Z-(\cT f)(z)\bigr)$, the test rejects $f$ as soon as
\[
\bigl|\hat Z-(\cT f)(z)\bigr|+\vartheta<\abs{e_f(z)} .
\]
By Bernstein's inequality, the deviation of $\hat Z$ from its mean is of order $\sqrt{\sigma_f^2(z)\,\ell/k}+\Vmax\ell/k$, and the threshold $\vartheta$ is of the same order once $\hat\sigma^2$ is close to $\sigma_f^2(z)$. Each of the two terms is below a small multiple of $\abs{e_f(z)}$ when
\[
k\gtrsim\ell\,\frac{\sigma_f^2(z)}{e_f(z)^2}\qquad\text{and}\qquad k\gtrsim\ell\,\frac{\Vmax}{\abs{e_f(z)}},
\qquad\text{that is,}\qquad
k\gtrsim\ell\Bigl(\frac{\sigma_f^2(z)}{e_f(z)^2}+\frac{\Vmax}{\abs{e_f(z)}}\Bigr)=\frac{\ell}{q_f(z)} .
\]
The first condition is the number of transitions at which the standard deviation of $\hat Z$ falls below the residual, and the second accounts for the range of the targets. Since $\abs{e_f}\le\Vmax$, we have $q_f(z)\in[0,1]$. The following lemma makes \cref{eq:gen_q} precise.

\begin{lemma}[Power of the test]
\label{lem:rs_power}
Let $\ell\ge\ln6$ and $e_f(z)\ne0$. If $k\ge64\,\ell/q_f(z)$, then $f$ is rejected at $z$ with probability at least $\frac12$.
\end{lemma}

\begin{proof}
Write $\sigma^2=\sigma_f^2(z)$, $e=e_f(z)$ and $q=q_f(z)\in(0,1]$; note that $k\ge64\ell\ge2$. Since $e^2=q\,(\sigma^2+\Vmax\abs e)$ by \cref{eq:gen_q} and $\ell/k\le q/64$,
\begin{equation}
\label{eq:rs_scales}
\frac{\sigma^2\ell}{k}\le\frac{q\,\sigma^2}{64}\le\frac{e^2}{64},\qquad
\frac{\Vmax\ell}{k}\le\frac{q\,\Vmax}{64}\le\frac{\abs e}{64}.
\end{equation}
Let $w_i\ldef(Z_f(z,s'_i)-(\cT f)(z))^2\in[0,\Vmax^2]$, with $\E[w_i]=\sigma^2$ and $\Var[w_i]\le\Vmax^2\sigma^2$, and let $\bar w\ldef\frac1k\sum_{i=1}^kw_i$. By the first inequality of \cref{lem:rs_bernstein}, each of
\begin{align*}
\hat Z-(\cT f)(z)&\le\sqrt{\frac{2\sigma^2\ell}{k}}+\frac{2\Vmax\ell}{3k},\qquad
(\cT f)(z)-\hat Z\le\sqrt{\frac{2\sigma^2\ell}{k}}+\frac{2\Vmax\ell}{3k},\\
\bar w-\sigma^2&\le\sqrt{\frac{2\Vmax^2\sigma^2\ell}{k}}+\frac{2\Vmax^2\ell}{3k}
\end{align*}
fails with probability at most $e^{-\ell}$, and $3e^{-\ell}\le\frac12$ as $\ell\ge\ln6$. Thus all three hold with probability at least $\frac12$. On this event, using $\sqrt{xy}\le\frac x2+\frac y2$ with $x=\sigma^2$ and $y=2\Vmax^2\ell/k$,
\[
\bar w\le\frac32\sigma^2+\frac{5\Vmax^2\ell}{3k},
\qquad
\hat\sigma^2=\frac1{k-1}\sum_{i=1}^k\bigl(Z_f(z,s'_i)-\hat Z\bigr)^2\le\frac k{k-1}\,\bar w\le2\bar w\le3\sigma^2+\frac{10\Vmax^2\ell}{3k}.
\]
With $\frac1{k-1}\le\frac2k$ and $\sqrt{x+y}\le\sqrt x+\sqrt y$,
\[
\vartheta=\sqrt{\frac{2\hat\sigma^2\ell}{k}}+\frac{7\Vmax\ell}{3(k-1)}
\le\sqrt{\frac{6\sigma^2\ell}{k}}+\Bigl(\sqrt{\tfrac{20}3}+\tfrac{14}3\Bigr)\frac{\Vmax\ell}{k}.
\]
Hence, by \cref{eq:rs_scales},
\begin{align*}
\bigl|\hat Z-(\cT f)(z)\bigr|+\vartheta
&\le\bigl(\sqrt2+\sqrt6\bigr)\sqrt{\frac{\sigma^2\ell}{k}}+\Bigl(\tfrac{16}3+\sqrt{\tfrac{20}3}\Bigr)\frac{\Vmax\ell}{k}\\
&\le\Bigl(\frac{\sqrt2+\sqrt6}8+\frac{16/3+\sqrt{20/3}}{64}\Bigr)\abs e\le0.61\,\abs e,
\end{align*}
and $\abs{f(z)-\hat Z}\ge\abs e-\abs{\hat Z-(\cT f)(z)}\ge0.39\,\abs e+\vartheta>\vartheta$, so $f$ is rejected.
\end{proof}

\subsection{Bad Candidates Carry Information on Average}
\label{app:gen_loss}

The pairs are drawn from $\mu$, thus the relevant quantity is the mean $\E_{z\sim\mu}[q_f(z)]$, which takes the place of $\nrm{f-\cT f}_{2,\mu}^2$ in the offline analysis. We show that a candidate for which it is small has a near-optimal greedy policy, which is \cref{eq:gen_detectability}.

\paragraph{Where the factor of $H$ is saved}
By \cref{eq:policy_loss_l2}, a bad candidate has $\nrm{f-\cT f}_{2,\mu}$ at least of order $\veps\Vmax/(\sqrt CH)$. We suppress the dependence on $C$ in the remainder of this paragraph. For $\abs{e_f}$ of order $\veps\Vmax/H$, the term $\Vmax/\abs{e_f}$ of $1/q_f$ is of order $H/\veps$. The term $\sigma_f^2/e_f^2$ is of order $H^2/\veps^2$ when the variance is the worst case $\Vmax^2$, and of order $H/\veps^2$ when the variance is of order $\Vmax^2/H$, which is its order on average along a trajectory, as in the tabular analyses \citep{azar2013}. An offline learner, with one sample per pair, cannot tell a pair with a small variance from a pair with a large one, and it pays for the worst-case variance at every pair. This is the mechanism of \cref{sec:minimax_hiding}, where the variance is set by the exit rate.

\paragraph{The loss bound}
For a policy $\pi$, $d^\pi$ is its normalized discounted occupancy from $d_0$, which is a mixture of admissible distributions, thus $d^\pi\le C\mu$ by \cref{assu:concentrability}. We write $\nrm{g}_{1,d}\ldef\E_{z\sim d}\abs{g(z)}$. The telescoping performance difference of \citet[Theorem~2]{xie2020} gives, before the change of measure to $\mu$,
\begin{equation}
\label{eq:rs_loss0}
\Jstar-J(\pi_f)\le H\,\bigl(\nrm{e_f}_{1,d^{\pi_f}}+\nrm{e_f}_{1,d^{\pistar}}\bigr).
\end{equation}
In particular, a bad candidate has $\nrm{e_f}_{1,d}>\veps\Vmax/(2H)$ for some $d\in\{d^{\pistar},d^{\pi_f}\}$, as used in \cref{sec:generative_proof}. \cref{eq:policy_loss_l2} follows from \cref{eq:rs_loss0} by bounding each term by $\sqrt C\nrm{e_f}_{2,\mu}$. We instead bound each term through $\E_\mu[q_f]$ and the mean of $\sigma_f^2$ under the occupancy. We bound this mean first, by the total-variance argument of \citet{sobel1982,azar2013}, applied to an arbitrary candidate, which need not be the value function of a policy, at the price of a residual term. The argument uses the same telescoping over the occupancy as \citet[Lemma~1]{xie2020}: for every bounded $h:\cS\to\mathbb R$ and every policy $\pi$,
\begin{equation}
\label{eq:rs_flow}
\E_{(s,a)\sim d^\pi}\Bigl[h(s)-\gamma\,\E_{s'\sim P(\cdot\mid s,a)}\bigl[h(s')\bigr]\Bigr]=\frac1H\,\E_{s\sim d_0}\bigl[h(s)\bigr].
\end{equation}
We apply it with $h=V_f^2$ and $h=V_f$. The following lemma gives \cref{eq:gen_var}; its correction term is one-sided, with $(x)_-\ldef\max\{-x,0\}$.

\begin{lemma}[Total variance]
\label{lem:rs_var}
For every $f\in\cF$ and every policy $\pi$,
\begin{equation}
\label{eq:rs_var}
\E_{z\sim d^\pi}\bigl[\sigma_f^2(z)\bigr]
\le\frac1H\,\E_{s\sim d_0}\bigl[2\Vmax V_f(s)-V_f(s)^2\bigr]+2\Vmax\,\E_{z\sim d^\pi}\bigl[(e_f(z))_-\bigr]
\le\frac{\Vmax^2}{H}+2\Vmax\nrm{e_f}_{1,d^\pi}.
\end{equation}
\end{lemma}

\begin{proof}
Write $V=V_f$, $e=e_f$ and $z=(s,a)$, and let $b(z)\ldef V(s)-\gamma\,\E_{s'\sim P(\cdot\mid z)}[V(s')]$, where $\gamma\,\E_{s'\sim P(\cdot\mid z)}[V(s')]=(\cT f)(z)-R(z)\in[0,\Vmax]$. Using $\gamma^2\le\gamma$, then adding and subtracting $V(s)^2$,
\begin{align*}
\sigma_f^2(z)
&=\gamma^2\,\E_{s'\sim P(\cdot\mid z)}\bigl[V(s')^2\bigr]-\bigl(\gamma\,\E_{s'\sim P(\cdot\mid z)}[V(s')]\bigr)^2\\
&\le\Bigl(\gamma\,\E_{s'\sim P(\cdot\mid z)}\bigl[V(s')^2\bigr]-V(s)^2\Bigr)
+b(z)\,\Bigl(V(s)+\gamma\,\E_{s'\sim P(\cdot\mid z)}[V(s')]\Bigr).
\end{align*}
The last factor lies in $[0,2\Vmax]$, and
\[
b(z)=\bigl[V(s)-f(z)\bigr]+e(z)+R(z)\ \ge\ e(z)\ \ge\ -(e(z))_-,
\]
as $V(s)=\max_{a'}f(s,a')\ge f(z)$ and $R\ge0$. Hence $b(z)+(e(z))_-\ge0$ and the product is at most $2\Vmax\,(b(z)+(e(z))_-)$, whatever the sign of $b(z)$. This holds for every action $a$ and not only for the greedy one, which is why the bound applies to every policy. Thus
\[
\sigma_f^2(z)\le\Bigl(\gamma\,\E_{s'\sim P(\cdot\mid z)}\bigl[V(s')^2\bigr]-V(s)^2\Bigr)
+2\Vmax\,b(z)+2\Vmax\,(e(z))_- .
\]
Taking the mean under $d^\pi$, \cref{eq:rs_flow} with $h=V^2$ gives $-\frac1H\E_{d_0}[V^2]$ for the first term, and with $h=V$ it gives $\frac1H\E_{d_0}[V]$ for the mean of $b$. This is the first inequality of \cref{eq:rs_var}. The second uses $2\Vmax v-v^2\le\Vmax^2$ for every $v$ and $(e)_-\le\abs e$.
\end{proof}

\begin{lemma}[Bad candidates carry information on average]
\label{lem:rs_partA}
Under \cref{assu:concentrability}, every $f\in\cF$ satisfies, with $t\ldef CH\,\E_{z\sim\mu}[q_f(z)]$,
\begin{equation}
\label{eq:rs_loss}
\frac{\Jstar-J(\pi_f)}{\Vmax}\ \le\ 3t+\sqrt{9t^2+4t}.
\end{equation}
In particular, with $\tau\ldef\veps^2/(10CH)$, every bad $f\in\cF$ has $\E_{z\sim\mu}[q_f(z)]>\tau$, which is \cref{eq:gen_detectability}. Moreover, $q_{\Qstar}\equiv0$.
\end{lemma}

\begin{proof}
Let $\pi\in\{\pi_f,\pistar\}$ and $m\ldef\nrm{e_f}_{1,d^\pi}$. By \cref{eq:gen_q}, $\abs{e_f}=\sqrt{q_f}\cdot\sqrt{\sigma_f^2+\Vmax\abs{e_f}}$ at every pair. By the Cauchy--Schwarz inequality, $\E_{d^\pi}[q_f]\le C\,\E_\mu[q_f]=t/H$ and \cref{eq:rs_var},
\[
m^2\ \le\ \frac tH\Bigl(\E_{z\sim d^\pi}\bigl[\sigma_f^2(z)\bigr]+\Vmax\,m\Bigr)\ \le\ \frac tH\Bigl(\frac{\Vmax^2}H+3\Vmax\,m\Bigr),
\]
and solving the quadratic inequality in $m$ gives $m\le\frac{\Vmax}{2H}\bigl(3t+\sqrt{9t^2+4t}\bigr)$. \cref{eq:rs_loss0} sums this bound over the two policies and multiplies by $H$, which gives \cref{eq:rs_loss}. Its right-hand side is increasing in $t$, and at $t=\veps^2/10$ it equals $\veps\bigl(0.3\,\veps+\sqrt{0.09\,\veps^2+0.4}\bigr)\le\veps$ as $\veps\le1$. Hence $\E_\mu[q_f]\le\tau$ implies that $\pi_f$ is $\veps\Vmax$-optimal. The last claim holds as $\Qstar=\cT\Qstar$.
\end{proof}

\subsection{The Learner}
\label{app:gen_algo}

By \cref{lem:rs_partA}, it suffices that the learner keeps $\Qstar$ and discards every candidate with $\E_\mu[q_f]>\tau$, which includes every bad candidate. The learner does not know how $q_f$ is distributed over the pairs, and a single number of transitions per pair that works for every distribution would cost about $1/\tau^2$ queries. It uses the allocation of \cref{sec:generative_proof}. With
\begin{equation}
\label{eq:rs_params}
n\ldef\Bigl\lceil\frac{16}\tau\Bigr\rceil,\qquad\ell\ldef\ln(64n),\qquad k_i\ldef\Bigl\lceil\frac{64\,\ell\,n}{i}\Bigr\rceil\quad(i=1,\dots,n),
\end{equation}
one \emph{batch} draws independent pairs $z_1,\dots,z_n\sim\mu$, takes $k_i$ transitions at $z_i$, and applies the test of \cref{eq:gen_test} to every candidate with these transitions. A candidate \emph{passes} the batch if it is rejected at none of the $n$ pairs. By \cref{lem:rs_power}, the $i$-th pair has enough transitions to reject $f$ when $q_f(z_i)\ge i/n$; as $n=\Theta(1/\tau)$, this is the level $\tau/\rho$ of \cref{sec:generative_proof} with $\rho=1/i$.

\begin{lemma}[One batch]
\label{lem:rs_batch}
With the parameters of \cref{eq:rs_params}:
\begin{enumerate}
\item[(i)] $\Qstar$ fails to pass a batch with probability at most $\frac1{16}$.
\item[(ii)] Every $f\in\cF$ with $\E_{z\sim\mu}[q_f(z)]>\tau$ passes a batch with probability less than $\frac18$.
\end{enumerate}
\end{lemma}

\begin{proof}
The choice of $\ell$ gives $\ell\ge\ln6$ and $k_i\ge2$.

(i) $\Qstar$ is rejected at each of the $n$ pairs with probability at most $4e^{-\ell}$, so it fails to pass with probability at most $4ne^{-\ell}=\frac1{16}$.

(ii) If $q_f(z_i)\ge i/n$, then $k_i\ge64\,\ell\,n/i\ge64\,\ell/q_f(z_i)$, so by \cref{lem:rs_power} the test rejects $f$ at $z_i$ with probability at least $\frac12$. With $\rho_i\ldef\Pr_{z\sim\mu}(q_f(z)\ge i/n)$, the fraction of pairs with information at least $i/n$, the $i$-th pair therefore leads to a rejection with probability at least $\rho_i/2$. Pairs are drawn and queried independently, so
\[
\Pr(f\text{ passes a batch})\le\prod_{i=1}^n\Bigl(1-\frac{\rho_i}2\Bigr)\le\exp\Bigl(-\frac12\sum_{i=1}^n\rho_i\Bigr).
\]
For every $z$, since $q_f(z)\in[0,1]$, the number of $i\in[n]$ with $i/n\le q_f(z)$ is $\lfloor n\,q_f(z)\rfloor\ge n\,q_f(z)-1$. Taking the mean under $\mu$,
\begin{equation}
\label{eq:rs_tail}
\sum_{i=1}^n\rho_i=\E_{z\sim\mu}\bigl\lfloor n\,q_f(z)\bigr\rfloor\ \ge\ n\,\E_{z\sim\mu}[q_f(z)]-1\ >\ n\tau-1\ \ge\ 15,
\end{equation}
and the probability is less than $e^{-15/2}<\frac18$.
\end{proof}

For confidence $\delta$ over all of $\cF$, the learner runs $B\ldef\lceil2\log_2(\abs\cF/\delta)\rceil$ independent batches and returns the greedy policy of a candidate that passes more than $B/2$ of them, or an arbitrary policy if no candidate does (\cref{algo:generative}). Rejections are recorded separately for each batch and do not carry over to the next.

\begin{algorithm}[ht]
\caption{Repeated sampling at pairs drawn from $\mu$}
\textbf{input:} Sampling access to $\mu$, a generative model, function class $\cF$, accuracy $\veps$, confidence $\delta$, a valid bound $C$ in \cref{assu:concentrability}.\\
\textbf{parameters:} $\tau=\veps^2/(10CH)$; $n$, $\ell$, $k_i$ as in \cref{eq:rs_params}; $B=\lceil2\log_2(\abs\cF/\delta)\rceil$.
\begin{algorithmic}[1]
\For{$b\in[B]$}
    \For{$i=1,\dots,n$}
        \State Draw a pair $z_i$ from $\mu$ and take $k_i$ transitions at $z_i$.
        \State Record a rejection in batch $b$ for every $f\in\cF$ that satisfies \cref{eq:gen_test} at $z_i$.
    \EndFor
\EndFor
\State \textbf{output:} the greedy policy $\pi_f$ of any $f\in\cF$ that has no rejection in more than $B/2$ of the $B$ batches; if there is no such $f$, an arbitrary policy.
\end{algorithmic}
\label{algo:generative}
\end{algorithm}

\subsection{\texorpdfstring{Proof of \cref{thm:generative}}{Proof of the Generative Upper Bound}}
\label{app:gen_proof}

\begin{proof}[Proof of \cref{thm:generative,thm:generative_restated}]
By \cref{lem:rs_batch}, one batch errs on a given candidate with probability at most $\frac18$, where an error is a failure to pass for $\Qstar$ and a pass for a candidate with $\E_\mu[q_f]>\tau$. A wrong decision on a given candidate requires such an error in at least $\lceil B/2\rceil$ of the $B$ independent batches, which has probability at most $2^B\cdot8^{-B/2}=2^{-B/2}$. By a union bound over the candidates, the probability of any wrong decision is at most $\abs\cF2^{-B/2}\le\delta$. Hence, with probability at least $1-\delta$, $\Qstar$ is kept and every kept candidate has $\E_\mu[q_f]\le\tau$, and by \cref{lem:rs_partA} the returned policy is $\veps\Vmax$-optimal.

For the cost, a batch uses
\[
\sum_{i=1}^nk_i\ \le\ n+64\,\ell\,n\sum_{i=1}^n\frac1i\ \le\ n+64\,\ell\,n\,(1+\ln n)=O\Bigl(\frac1\tau\ln^2\frac2\tau\Bigr)
\]
queries, as $n=O(1/\tau)$ and $\ell=\ln(64n)=O(\ln(2/\tau))$. One logarithm is the sum $\sum_i1/i$, the price of not knowing how $q_f$ is distributed over the pairs, and the other is $\ell$, which controls false rejections over the $n$ tests of a batch. Multiplying by $B=O(\ln(2\abs\cF/\delta))$ and substituting $1/\tau=10CH/\veps^2$ gives the bound of \cref{thm:generative_restated}, which is $\wt O(CH\ln(\abs\cF/\delta)/\veps^2)$.
\end{proof}

The tabular analyses use the same two ingredients, an estimate at each pair whose accuracy scales with the variance and a total-variance bound \citep{azar2013}. There the estimated object is the optimal value of the empirical model, which depends on the same samples as the model, and \citet{agarwal2020,li2020} remove this dependence. Here, the candidates are fixed before the data are drawn, so the concentration inequalities apply to each of them directly, at the price of the union bound $\ln\abs\cF$.
\section{Exit-Rate MDPs}
\label{app:exit_mdp}

The exit-rate MDP is the mechanism of \cref{sec:minimax_warmup} with an arbitrary set of decision states, each with its own rate.

\begin{definition}[Exit-rate MDP]
\label{def:exit_mdp}
Let $\cX$ be a set of \emph{decision states}, either finite or the interval $[0,1]$, and let $d_0$ be a probability distribution on $\cX$, uniform in the latter case. Let $p:\cX\to(0,1)$ assign an \emph{exit rate} to every decision state, let $\theta\in\{+1,-1\}$, and let
\begin{equation}
\label{eq:exit_alpha}
0<\alpha\le\min\Bigl\{\tfrac14\inf_{x\in\cX}p(x),\ \tfrac1{2\gamma H}\Bigr\}.
\end{equation}
The exit-rate MDP $\cE(\cX,d_0,p,\theta,\alpha)$ has state space $\cX\cup\{g,b\}$, actions $\cA=\{+1,-1\}$ and initial distribution $d_0$. From $x\in\cX$ under action $a$, the next state is
\[
x\ \text{ with probability }1-p(x),\qquad
g\ \text{ with probability }\tfrac{p(x)}2+\theta a\alpha,\qquad
b\ \text{ with probability }\tfrac{p(x)}2-\theta a\alpha,
\]
and $g$ and $b$ are absorbing. We write $P_{\theta,p(x)}(\cdot\mid x,a)$ for this next-state distribution. Rewards are those of \cref{eq:gadget_rewards} with $R(x)=R(y)$ for every $x\in\cX$, and the class is $\cF=\{f_{+1},f_{-1}\}$ of \cref{eq:gadget_class} with $f_\xi(x,a)=f_\xi(y,a)$ for every $x\in\cX$. The \emph{data distribution} is
\begin{equation}
\label{eq:exit_mu}
\mu_{d_0}\ \ldef\ \tfrac13\,d_0\otimes\mathrm{Unif}(\cA)\ +\ \tfrac16\bigl(\delta_{(g,+1)}+\delta_{(g,-1)}+\delta_{(b,+1)}+\delta_{(b,-1)}\bigr).
\end{equation}
\end{definition}

The two constraints in \cref{eq:exit_alpha} make $\cE$ a well-defined MDP: the first keeps both exit probabilities in $[\frac{p(x)}4,\frac{3p(x)}4]$, and the second keeps every reward in $[0,\Rmax]$. The three MDPs of \cref{sec:minimax} are instances:
\begin{itemize}
\item $\MinimaxWarmupM$ is $\cE(\{y\},\delta_y,p,\theta,\alpha)$; its data distribution is left arbitrary in \cref{sec:minimax_warmup}.
\item $\MinimaxM$ is $\cE(\{y_i\}_{i\in[N]},\mathrm{Unif}\{y_i\}_{i\in[N]},p,\theta,\alpha)$ with $p(y_i)=p_i\in\{\frac1H,\frac12\}$. The constraint $\alpha\le\frac1{4H}$ of \cref{sec:minimax_proof} is \cref{eq:exit_alpha}, and $\mu$ of \cref{eq:lb_mu} is $\mu_{d_0}$.
\item The continuous instance of \cref{cor:minimax_continuous} is $\cE([0,1],\mathrm{Unif}[0,1],p,\theta,\alpha)$ with a piecewise constant $p$.
\end{itemize}

Two structural facts are used repeatedly.
\begin{enumerate}
\item[(S1)] \emph{A trajectory visits one decision state.} From $x\in\cX$ the process stays at $x$ or exits to $g$ or $b$, so no decision state can be entered from another state, and the only decision state a trajectory ever visits is the one it starts in.
\item[(S2)] \emph{Transitions are affine in the rate.} Every transition probability from $x$ is an affine function of $p(x)$.
\end{enumerate}

The lemmas of this section are organized as follows. \cref{lem:exit_bellman,lem:exit_loss,lem:exit_conc} verify the assumptions (realizability, completeness, concentrability) and compute the loss of a policy. \cref{lem:exit_kl,lem:exit_var,lem:rs_info} quantify the information one sample carries about $\theta$ and relate it to the variance of the Bellman target. \cref{lem:sign_test,lem:rate_test} are the two tests a learner can run on repeated samples at one state. \cref{lem:unseen} states that the data says nothing about the rate of a state it has not visited.

\subsection{Values, Loss and Coverage}
\label{app:value_loss_cov}
The first lemma shows that the Bellman operator maps both functions of $\cF$ to the correct one, which gives realizability and completeness, and that the action gap is the same at every decision state, whatever its rate.

\begin{lemma}[Bellman update]
\label{lem:exit_bellman}
In $\cE(\cX,d_0,p,\theta,\alpha)$, $\cT f_\xi=f_\theta$ for both $\xi\in\{+1,-1\}$, hence $\Qstar=f_\theta$. Consequently $\Vstar\equiv\frac{\Vmax}2$ on $\cX$, $\Vstar(g)=\Vmax$, $\Vstar(b)=0$, the optimal action at every $x\in\cX$ is $a=\theta$, and the action gap
\[
\Delta_Q\ \ldef\ \Vstar(x)-\Qstar(x,-\theta)\ =\ 2\gamma\alpha\Vmax
\]
does not depend on $x$ or $p$.
\end{lemma}
\begin{proof}
Fix $\xi$. The operator $\cT$ sees $f_\xi$ only through its greedy values, and by \cref{eq:gadget_class} these do not depend on $\xi$:
\[
\max_af_\xi(x,a)=\frac{\Vmax}2\ \ (x\in\cX),\qquad \max_af_\xi(g,a)=\Vmax,\qquad \max_af_\xi(b,a)=0 .
\]
It therefore suffices to compute $\cT f_\xi$ and check that it equals $f_\theta$. At the exits, which are absorbing, $(\cT f_\xi)(g,a)=\Vmax=f_\theta(g,a)$ and $(\cT f_\xi)(b,a)=0=f_\theta(b,a)$. At $x\in\cX$, the next state is $x$, $g$ or $b$ with greedy values $\frac{\Vmax}2$, $\Vmax$ and $0$, so with the reward of \cref{eq:gadget_rewards} and $\frac{\Rmax}2=\frac{(1-\gamma)\Vmax}2$,
\begin{align*}
(\cT f_\xi)(x,a)
&=\frac{(1-\gamma)\Vmax}2-\gamma\alpha\Vmax+\gamma\Vmax\Bigl[\frac{1-p(x)}2+\frac{p(x)}2+\theta a\alpha\Bigr]\\
&=\frac{\Vmax}2+\gamma(\theta a-1)\alpha\Vmax\ =\ f_\theta(x,a).
\end{align*}
The terms in $p(x)$ cancel, for the reason given in \cref{sec:minimax_warmup}. Thus $\cT f_\xi=f_\theta$ for both $\xi$. In particular $f_\theta$ is a fixed point of $\cT$, and since $\cT$ is a $\gamma$-contraction in $\nrm\cdot_\infty$ the fixed point is unique, so $\Qstar=f_\theta$. By \cref{eq:gadget_class}, $\Qstar(x,\theta)=\frac{\Vmax}2$ and $\Qstar(x,-\theta)=\frac{\Vmax}2-2\gamma\alpha\Vmax$, which gives $\Vstar(x)=\frac{\Vmax}2$, the optimal action $\theta$, and $\Delta_Q=2\gamma\alpha\Vmax$.
\end{proof}

The next lemma adds the cost $\Delta_Q$ of a wrong action along a trajectory.

\begin{lemma}[Policy loss]
\label{lem:exit_loss}
In $\cE(\cX,d_0,p,\theta,\alpha)$, $\Jstar=\frac{\Vmax}2$. For any policy $\pi$, stationary or not, let $\pi_t(a\mid x)\ldef\Pr_\pi(a_t=a\mid s_t=x)$ for $x\in\cX$, as in \cref{sec:minimax_warmup}. Then
\[
\Jstar-J(\pi)=\Delta_Q\int_\cX d_0(dx)\sum_{t\ge0}\bigl[\gamma(1-p(x))\bigr]^t\,\pi_t(-\theta\mid x),
\]
and consequently
\[
0\ \le\ \Jstar-J(\pi)\ \le\ \Delta_Q\int_\cX\frac{d_0(dx)}{1-\gamma(1-p(x))}.
\]
Moreover, $\pi_t(\cdot\mid x)$ does not depend on $p$.
\end{lemma}
\begin{proof}
Since $d_0$ is supported on $\cX$ and $\Vstar\equiv\frac{\Vmax}2$ there by \cref{lem:exit_bellman}, $\Jstar=\frac{\Vmax}2$.

We first show that the action probabilities do not depend on $p$. By (S1), $s_t=x$ holds exactly when $s_0=\dots=s_t=x$, so on this event the state-reward history is deterministically $(x,R(x)),\dots,(x,R(x))$. The probability of staying at $x$ in one step is $1-p(x)$ under either action, so conditioning on $\{s_t=x\}$ does not change the law of the past actions, which are generated by $\pi$ from this fixed history. Hence $\pi_t(\cdot\mid x)$ is determined by $\pi$ alone.

For the identity, by \cref{lem:exit_bellman}, $\Vstar(s)-\Qstar(s,a)$ vanishes at $s\in\{g,b\}$ and equals $\Delta_Q\,\ind\{a=-\theta\}$ at $s\in\cX$. A trajectory that starts at $x$ is still at $x$ at time $t$ with probability $(1-p(x))^t$, hence
\[
\E_\pi\bigl[\Vstar(s_t)-\Qstar(s_t,a_t)\,\big|\,s_0=x\bigr]=\Delta_Q\,(1-p(x))^t\,\pi_t(-\theta\mid x).
\]
The performance difference lemma \citep{kakade2002} gives
\[
\Jstar-J(\pi)=\sum_{t\ge0}\gamma^t\,\E_\pi\bigl[\Vstar(s_t)-\Qstar(s_t,a_t)\bigr],
\]
and substituting the previous display and integrating over $s_0\sim d_0$ gives the identity.

Finally, the lower bound uses $\pi_t(-\theta\mid x)\ge0$. The upper bound uses $\pi_t(-\theta\mid x)\le1$ and $\sum_{t\ge0}[\gamma(1-p(x))]^t=1/(1-\gamma(1-p(x)))$.
\end{proof}

The third lemma shows that the data distribution covers every policy with a constant that does not depend on the size of $\cX$. This holds because, by (S1), no policy can concentrate more mass on a set of decision states than $d_0$ does.

\begin{lemma}[Coverage]
\label{lem:exit_conc}
In $\cE(\cX,d_0,p,\theta,\alpha)$, let $\omega_t$ be the distribution of $(s_t,a_t)$ under a policy $\pi$, stationary or not. Then $\omega_t\le6\mu_{d_0}$ for every $t\ge0$, and the normalized discounted occupancy $d^\pi\ldef(1-\gamma)\sum_{t\ge0}\gamma^t\omega_t$ satisfies $d^\pi\le6\mu_{d_0}$. Thus, with $\mu=\mu_{d_0}$:
\begin{itemize}
\item \cref{assu:concentrability} holds with $C\le6$;
\item the occupancy-based $C_{\mathrm{eff}}=\max_\pi\|d^\pi/\mu\|_{2,\mu}^2$ of \citet{xie2020} is at most $\max_\pi\|d^\pi/\mu\|_\infty\le6$;
\item the single-policy $C^\star=\|d^{\pi^\star}/\mu\|_\infty$ of \citet{rashidinejad2022} is at most $6$.
\end{itemize}
\end{lemma}
\begin{proof}
Let $A\subseteq\cX$ be measurable and $a\in\cA$. By (S1) the process is in $A$ at time $t$ only if it started there, and $\mu_{d_0}(A\times\{a\})=\frac13\cdot\frac12\,d_0(A)$ by \cref{eq:exit_mu}, thus
\[
\omega_t(A\times\{a\})\ \le\ d_0(A)\ =\ 6\,\mu_{d_0}(A\times\{a\}).
\]
At $s\in\{g,b\}$, $\omega_t(s,a)\le1=6\mu_{d_0}(s,a)$. Hence $\omega_t\le6\mu_{d_0}$. The occupancy $d^\pi$ is a convex combination of the $\omega_t$, so $d^\pi\le6\mu_{d_0}$ as well, that is $\|d^\pi/\mu_{d_0}\|_\infty\le6$ for every $\pi$, including $\pi^\star$. Finally, since $d^\pi/\mu$ is a density with respect to $\mu$, $\E_\mu[d^\pi/\mu]=1$ and
\[
\|d^\pi/\mu\|_{2,\mu}^2=\E_\mu\bigl[(d^\pi/\mu)^2\bigr]\le\|d^\pi/\mu\|_\infty\,\E_\mu\bigl[d^\pi/\mu\bigr]=\|d^\pi/\mu\|_\infty,
\]
which gives the bound on $C_{\mathrm{eff}}$.
\end{proof}

\subsection{Information in One Sample}
\label{app:information}
The first claim of the next lemma is \cref{eq:warmup_kl} with a matching lower bound. The second claim is the averaging step of \cref{sec:minimax_hiding}: by (S2), the kernel averaged over a hidden rate is again an exit-rate kernel, at the mean rate.

\begin{lemma}[Information per sample and averaging]
\label{lem:exit_kl}
In $\cE(\cX,d_0,p,\theta,\alpha)$, for every $x\in\cX$ and $a\in\cA$,
\[
\frac{8\alpha^2}{p(x)}\ \le\ \mathrm{KL}\bigl(P_{+1,p(x)}(\cdot\mid x,a)\,\big\|\,P_{-1,p(x)}(\cdot\mid x,a)\bigr)\ \le\ \frac{64\alpha^2}{3p(x)}\ \le\ \frac{24\alpha^2}{p(x)}.
\]
Moreover, for $\alpha\le\frac1{4H}$, if the rate at $x$ is drawn as $p\sim\mathrm{Unif}\{\frac1H,\frac12\}$, then $\E_p[P_{\theta,p}(\cdot\mid x,a)]=P_{\theta,\bar p}(\cdot\mid x,a)$ with $\bar p=\frac14+\frac1{2H}$ as in \cref{eq:marginal_exit}.
\end{lemma}
\begin{proof}
Write $p=p(x)$. The two distributions put the same mass $1-p$ on $x$ and differ by $2\alpha$ in absolute value at each of $g$ and $b$, where $P_{-1,p}$ has masses $\frac p2-\alpha$ and $\frac p2+\alpha$ in some order. By $\mathrm{KL}(P\|Q)\le\chi^2(P\|Q)$ \citep[Lemma~2.7]{tsybakov2009},
\[
\mathrm{KL}\ \le\ (2\alpha)^2\Bigl[\frac1{p/2-\alpha}+\frac1{p/2+\alpha}\Bigr]=\frac{4\alpha^2p}{p^2/4-\alpha^2}\ \le\ \frac{4\alpha^2p}{3p^2/16}=\frac{64\alpha^2}{3p},
\]
where the last inequality uses $\alpha^2\le p^2/16$ from \cref{eq:exit_alpha}. For the lower bound, the divergence is exactly $2\alpha\ln\frac{p/2+\alpha}{p/2-\alpha}$, and $\ln\frac{1+v}{1-v}\ge2v$ with $v=2\alpha/p$ gives $8\alpha^2/p$. For the second claim, $\alpha\le\frac1{4H}$ ensures that \cref{eq:exit_alpha} holds for both rates, and by (S2) each entry of $P_{\theta,p}(\cdot\mid x,a)$ is affine in $p$, so the average over $p$ is the kernel at the average rate $\bar p=\frac12(\frac1H+\frac12)$.
\end{proof}

The bounds of \cref{lem:exit_kl} are of the order of the squared gap divided by the variance of the Bellman target, the signal-to-noise ratio of the regression problem solved at $(x,a)$; this is \cref{eq:warmup_snr}. Both candidates have the greedy values of $\Vstar$ (\cref{lem:exit_bellman}), so the target below is the Bellman target of either candidate.

\begin{lemma}[Bellman-target variance]
\label{lem:exit_var}
In $\cE(\cX,d_0,p,\theta,\alpha)$, fix $x\in\cX$ and $a\in\cA$, and let $Z_a\ldef R(x)+\gamma\Vstar(s')$ with $s'\sim P_{\theta,p(x)}(\cdot\mid x,a)$ be the Bellman target at $(x,a)$. Then
\[
\Var(Z_a)=\gamma^2\Vmax^2\Bigl(\frac{p(x)}4-\alpha^2\Bigr),\qquad\text{and}\qquad \frac{3}{16}\,\gamma^2p(x)\Vmax^2\ \le\ \Var(Z_a)\ \le\ \frac14\,\gamma^2p(x)\Vmax^2 .
\]
Consequently $\Delta_Q^2/\Var(Z_a)\in\bigl[\frac{16\alpha^2}{p(x)},\frac{64\alpha^2}{3p(x)}\bigr]$, thus the divergence of \cref{lem:exit_kl} is $\Theta(\Delta_Q^2/\Var(Z_a))$.
\end{lemma}
\begin{proof}
By \cref{lem:exit_bellman}, the centered value $\Vstar(s')-\frac{\Vmax}2$ takes the values $0$, $+\frac{\Vmax}2$ and $-\frac{\Vmax}2$ with probabilities $1-p(x)$, $\frac{p(x)}2+\theta a\alpha$ and $\frac{p(x)}2-\theta a\alpha$. Its mean is $\theta a\alpha\Vmax$ and its second moment is $\frac{p(x)\Vmax^2}4$, so
\[
\Var(\Vstar(s'))=\frac{p(x)\Vmax^2}4-\alpha^2\Vmax^2,
\]
and $\Var(Z_a)=\gamma^2\Var(\Vstar(s'))$ gives the identity. The upper bound drops $\alpha^2$, and the lower bound uses $\alpha^2\le p(x)^2/16\le p(x)/16$ from \cref{eq:exit_alpha}. The last claim substitutes $\Delta_Q^2=4\gamma^2\alpha^2\Vmax^2$.
\end{proof}

The same ratio governs the test of \cref{sec:generative_proof}: for the wrong candidate, $q_f$ of \cref{eq:gen_q} equals the divergence up to constants. This is \cref{eq:gen_kl}.

\begin{lemma}[Information of a transition on an exit-rate MDP]
\label{lem:rs_info}
In $\cE(\cX,d_0,p,\theta,\alpha)$ with $\gamma\ge\frac12$, let $f=f_{-\theta}$ be the wrong candidate. For every $x\in\cX$ and $a\in\cA$, $\abs{e_f(x,a)}=\Delta_Q=2\gamma\alpha\Vmax$, $\sigma_f^2(x,a)=\gamma^2\Vmax^2\bigl(\frac{p(x)}4-\alpha^2\bigr)$, and
\[
q_f(x,a)=\frac{4\alpha^2}{\frac{p(x)}4-\alpha^2+\frac{2\alpha}\gamma}\ \in\ \Bigl[\frac{16\alpha^2}{5\,p(x)},\ \frac{64\alpha^2}{3\,p(x)}\Bigr].
\]
Consequently, with $\mathrm{KL}_{x,a}\ldef\mathrm{KL}\bigl(P_{+1,p(x)}(\cdot\mid x,a)\,\|\,P_{-1,p(x)}(\cdot\mid x,a)\bigr)$,
\[
\tfrac3{20}\,\mathrm{KL}_{x,a}\ \le\ q_f(x,a)\ \le\ \tfrac83\,\mathrm{KL}_{x,a}.
\]
\end{lemma}

\begin{proof}
Write $p=p(x)$. By \cref{lem:exit_bellman}, $\cT f=f_\theta$, hence $e_f(x,a)=f_{-\theta}(x,a)-f_\theta(x,a)=-2\gamma\theta a\alpha\Vmax$ by \cref{eq:gadget_class}. Both candidates have the greedy values of $\Vstar$, so the target of $f$ is the target $Z_a$ of \cref{lem:exit_var}, which gives the variance. Substituting into \cref{eq:gen_q} and dividing by $\gamma^2\Vmax^2$ gives the identity. For the range, $\alpha^2\le p^2/16\le p/16$ gives a denominator of at least $\frac{3p}{16}$, and $\gamma\ge\frac12$ with $\alpha\le\frac p4$ gives a denominator of at most $\frac p4+4\alpha\le\frac{5p}4$. The last claim follows from $\frac{8\alpha^2}p\le\mathrm{KL}_{x,a}\le\frac{64\alpha^2}{3p}$ (\cref{lem:exit_kl}).
\end{proof}

\subsection{Two Tests on Repeated Samples}
\label{app:rate_test}
The next two lemmas concern $m$ independent samples at one decision state. The first is used in \cref{app:known_rate}, and the second is the rate test of \cref{sec:minimax_hiding}. The first recovers $\theta$ from the sign of (exits to $g$) minus (exits to $b$), and needs $m$ of order $p(x)/\alpha^2$, which matches \cref{lem:exit_kl}. The second tells a slow state from a fast one by the fraction of samples that stay, and needs only $O(\ln(1/\delta))$ samples when $H\ge4$, as the two stay probabilities then differ by a constant.

\begin{lemma}[Sign test]
\label{lem:sign_test}
In $\cE(\cX,d_0,p,\theta,\alpha)$, fix $x\in\cX$ and let $s'_1,\dots,s'_m$ be i.i.d.\ draws from $P_{\theta,p(x)}(\cdot\mid x,+1)$. Set $\xi_j\ldef\ind\{s'_j=g\}-\ind\{s'_j=b\}$, and $\wh\theta\ldef+1$ if $\sum_j\xi_j>0$, else $\wh\theta\ldef-1$. Then
\[
\Pr(\wh\theta\ne\theta)\ \le\ \exp\Bigl(-\frac{3\alpha^2m}{2p(x)}\Bigr).
\]
\end{lemma}
\begin{proof}
Under action $+1$, the variable $\theta\xi_j$ equals $+1$ with probability $\frac{p(x)}2+\alpha$, $-1$ with probability $\frac{p(x)}2-\alpha$, and $0$ otherwise. Hence
\[
\E[\theta\xi_j]=2\alpha,\qquad \Var(\theta\xi_j)\le\E[(\theta\xi_j)^2]=p(x),\qquad \abs{\theta\xi_j-2\alpha}\le2 .
\]
For either value of $\theta$, an error $\wh\theta\ne\theta$ requires $\theta\sum_j\xi_j\le0$, that is $\sum_j(\theta\xi_j-2\alpha)\le-2\alpha m$. Bernstein's inequality gives
\[
\Pr(\wh\theta\ne\theta)\ \le\ \exp\Bigl(-\frac{(2\alpha m)^2}{2\bigl(mp(x)+\frac23\cdot2\alpha m\bigr)}\Bigr)=\exp\Bigl(-\frac{2\alpha^2m}{p(x)+\frac43\alpha}\Bigr)\ \le\ \exp\Bigl(-\frac{3\alpha^2m}{2p(x)}\Bigr),
\]
where the last step uses $\alpha\le p(x)/4$ from \cref{eq:exit_alpha}, so that $p(x)+\frac43\alpha\le\frac43p(x)$.
\end{proof}

\begin{lemma}[Rate classification]
\label{lem:rate_test}
Let $H\ge4$. In the setting of \cref{lem:sign_test} with $p(x)\in\{\frac1H,\frac12\}$, let $\wh r\ldef\frac1m\sum_j\ind\{s'_j=x\}$ and declare $x$ slow if $\wh r\ge\frac58$, and fast otherwise. The declaration is wrong with probability at most $e^{-m/32}$.
\end{lemma}
\begin{proof}
$\wh r$ is the mean of $m$ i.i.d.\ indicators with $\E[\wh r]=1-p(x)$. This mean is $1-\frac1H\ge\frac34$ if $x$ is slow (as $H\ge4$) and $\frac12$ if $x$ is fast. The threshold $\frac58$ is at distance at least $\frac18$ from both, so a wrong declaration requires $\wh r$ to deviate from its mean by at least $\frac18$ in one direction. By Hoeffding's inequality this has probability at most $e^{-2m(1/8)^2}=e^{-m/32}$.
\end{proof}

With $m=\lceil32\ln(1/\delta)\rceil$ this is the one-time cost of identifying the rate in \cref{sec:minimax_hiding}.

\subsection{Unvisited States}

The last lemma formalizes the hiding of the rates. A sample is informative only about the rate of the state it was drawn at, so when rates are drawn independently across groups of states, the data leaves the rate of every unvisited group at its prior.

\begin{lemma}[Unseen decision states keep their prior]
\label{lem:unseen}
In $\cE(\cX,d_0,p,\theta,\alpha)$, partition the decision states into disjoint sets $\cX_1,\dots,\cX_N$, let $p$ take the constant value $p_i$ on $\cX_i$, and let $p_1,\dots,p_N$ be i.i.d.\ from $\Lambda$, independently of $\theta$. Let $\cD$ be $n$ i.i.d.\ samples from $\mu_{d_0}$ and let $U(\cD)$ be the set of $i$ such that no sample has a state in $\cX_i$. Then conditionally on $\cD$ and $\theta$, on $\{i\in U(\cD)\}$ the distribution of $p_i$ is $\Lambda$.
\end{lemma}
\begin{proof}
The likelihood of $\cD$ given $(\theta,p_1,\dots,p_N)$ is
\[
\prod_{j\le n}\mu_{d_0}(s_j,a_j)\,P_{\theta,p(s_j)}(s'_j\mid s_j,a_j).
\]
The $j$-th factor depends on the rates only through the rate of the current state $s_j$, so $p_i$ enters only through samples with $s_j\in\cX_i$. By the definition of $U(\cD)$, on $\{i\in U(\cD)\}$ there is no such sample, and the likelihood is constant in $p_i$. Since $p_i$ is independent of $\theta$ and of the other rates under the prior, Bayes' rule gives that the conditional distribution of $p_i$ given $(\cD,\theta)$ is its prior $\Lambda$.
\end{proof}

\section{Proofs for the Hard Instance}
\label{app:finite_proofs}

The properties of $\MinimaxWarmupM$ and $\MinimaxM$ stated in \cref{lem:minimax_warmup,lem:minimax} follow from the lemmas of \cref{app:exit_mdp} (\cref{app:gadget_proofs_1,app:gadget_proofs_2}). We then prove the two bounds of \cref{lem:minimax_kl} (\cref{app:kl_lower,app:kl_upper}), prove \cref{thm:minimax} together with its form for general $N$ and \cref{cor:generative} (\cref{app:constants}), and treat the known-rate case (\cref{app:known_rate}).
\subsection{\texorpdfstring{Proof of \cref{lem:minimax_warmup} (Warm-up Instance)}{Proof for the Warm-up Instance}}
\label{app:gadget_proofs_1}

\begin{proof}[Proof of \cref{lem:minimax_warmup}]
$\MinimaxWarmupM$ is $\cE(\{y\},\delta_y,p,\theta,\alpha)$, and \cref{eq:exit_alpha} is the hypothesis $\alpha\le\min\{p/4,\,1/(2\gamma H)\}$. Item (i) is \cref{lem:exit_bellman}. Item (ii) is \cref{lem:exit_loss} with $d_0=\delta_y$, where the integral is the single term at $y$; for $\pi_{\mathrm{wrong}}$, $\pi_t(-\theta\mid y)=1$ for every $t$ and the series sums to $1/(1-\gamma(1-p))$. Item (iii) is \cref{lem:exit_kl}.
\end{proof}

The statement of \cref{sec:minimax_warmup} that the bound of item (iii) is $\Theta(\Delta_Q^2/\Var(Z_a))$, with $\Var(Z_a)=\gamma^2\Vmax^2(p/4-\alpha^2)$, is \cref{lem:exit_var}.

\subsection{Properties of the Hard Instance}
\label{app:gadget_proofs_2}

The properties of $\MinimaxM$ summarized in \cref{sec:minimax_proof} are the following.

\begin{lemma}[Properties of the hard instance]
\label{lem:minimax}
For every $\theta\in\{+1,-1\}$, $\mathbf p\in\{\frac1H,\frac12\}^N$ and $0<\alpha\le1/(4H)$:
\begin{enumerate}
    \item[(i)] (\emph{Representation}) $\cT f_{+1}=\cT f_{-1}=f_\theta=\Qstar$, independent of $\mathbf p$. Hence \cref{assu:realizability,assu:completeness} hold.
    \item[(ii)] (\emph{Concentrability}) No policy places more mass on a set of decision states than $d_0$ does. Hence $\omega\le6\mu$ for every admissible $\omega$, and \cref{assu:concentrability} holds with $C\le6$.
    \item[(iii)] (\emph{Loss}) A trajectory visits a single decision state, thus the loss of a policy $\pi$, stationary or not, is the average of \cref{eq:warmup_loss} over the copies:
    \begin{equation}
    \label{eq:instance_loss}
    \Jstar-J(\pi)=\frac{\Delta_Q}{N}\sum_{i=1}^N\sum_{t\ge0}\bigl[\gamma(1-p_i)\bigr]^t\pi_t(-\theta\mid y_i).
    \end{equation}
    \item[(iv)] (\emph{Information}) \cref{eq:warmup_kl} holds at every $y_i$ with $p=p_i$.
\end{enumerate}
\end{lemma}

\begin{proof}
$\MinimaxM$ is $\cE(\{y_i\}_{i\in[N]},\mathrm{Unif}\{y_i\}_{i\in[N]},p,\theta,\alpha)$ with $p(y_i)=p_i$. Its $\mu$ in \cref{eq:lb_mu} is $\mu_{d_0}$, and \cref{eq:exit_alpha} holds for $\alpha\le\frac1{4H}$ since $p_i\ge\frac1H$ for every $i$. Item (i) is \cref{lem:exit_bellman}. Item (ii) is \cref{lem:exit_conc}, which also gives the discounted-occupancy and single-policy versions of concentrability. Item (iii) is \cref{lem:exit_loss} with $d_0$ uniform, where the integral is the average over $i\in[N]$. Item (iv) is \cref{lem:exit_kl} at $x=y_i$.
\end{proof}

\subsection{KL Lower Bound: PAC Learning to Testing}
\label{app:kl_lower}

We prove the lower bound of \cref{lem:minimax_kl}. We first state the two-point argument outlined in \cref{sec:minimax_proof} as a general reduction from PAC learning to testing (\cref{lem:minimax_reduction}), and then verify its conditions on $\MinimaxM$ using \cref{lem:unseen}.

\paragraph{The reduction}
\citet[Lemma~2.1]{foster2022} state the reduction for offline RL with a loss bound in expectation and a distance in total variation. We need three changes. The PAC guarantee is a high-probability statement, so the conclusion is in terms of KL divergence and $\ln(1/\delta)$. The instance is drawn from a prior with hidden rates, so the loss can be related to the test only \emph{in expectation over the prior} given the data; this is condition (i) below. And the learner may be randomized, so we let the test depend on the dataset together with the learner's independent random seed, $\wt\cD\ldef(\cD,\varrho)$; including the seed in the observation does not change the KL divergence. In condition (i), $u(\wt\cD)\in[0,1]$ measures how strongly the output $\wh\pi(\wt\cD)$ favors $\theta=+1$: favoring $+1$ is costly under $\Pi_-$ and favoring $-1$ is costly under $\Pi_+$.

\begin{lemma}[Reduction to testing]
\label{lem:minimax_reduction}
Let $\Pi_\pm$ be priors on $\cM_\pm\subseteq\cM$ and $P_\pm^{(n)}$ the distribution of $\cD$ under $M\sim\Pi_\pm$. Fix an algorithm, possibly randomized, and let $\varrho$ be its internal randomness, drawn independently of $M$ and of $\cD$ from a distribution that does not depend on $M$. Write $\wt\cD\ldef(\cD,\varrho)$, so that the output is a function $\wh\pi=\wh\pi(\wt\cD)$. Assume there are constants $0<\Delta\le B$ and a measurable function $u$ of $\wt\cD$ with values in $[0,1]$ such that
\begin{enumerate}
\item[(i)] $\E_{M\sim\Pi_+}[\Jstar_M-J_M(\wh\pi)\mid\wt\cD]\ge\Delta(1-u(\wt\cD))$ and $\E_{M\sim\Pi_-}[\Jstar_M-J_M(\wh\pi)\mid\wt\cD]\ge\Delta\,u(\wt\cD)$ for every $\wt\cD$;
\item[(ii)] $0\le\Jstar_M-J_M(\wh\pi)\le B$ for every $M\in\cM$ and every $\wt\cD$;
\item[(iii)] $\Pr_M\bigl(\Jstar_M-J_M(\wh\pi)>\Delta/4\bigr)\le\delta$ for every $M\in\cM$, the probability being over $\wt\cD$.
\end{enumerate}
Then $\mathrm{KL}(P_+^{(n)}\|P_-^{(n)})\ge\ln\frac{\Delta}{16B\delta}$.
\end{lemma}
\begin{proof}
Write $X\ldef\Jstar_M-J_M(\wh\pi)$, let $\Pr_\pm$ denote the joint distribution of $(M,\wt\cD)$ under $\Pi_\pm$, and let $\wt P_\pm^{(n)}\ldef P_\pm^{(n)}\otimes\mathrm{Law}(\varrho)$ be the distribution of $\wt\cD$. A deterministic algorithm is the special case of a constant seed. Consider the test that accepts $\theta=-1$ on the event $A\ldef\{u(\wt\cD)\le\frac12\}$ and $\theta=+1$ on $A^c$. We show that both of its error probabilities, $\wt P_+^{(n)}(A)$ and $\wt P_-^{(n)}(A^c)$, are small, and then apply the Bretagnolle--Huber inequality.

First, a large conditional mean forces a large loss with constant probability. For any random variable $X\in[0,B]$ and $t>0$, splitting $\E[X]$ over $\{X\le t\}$ and $\{X>t\}$ gives
\[
\E[X]\le t\Pr(X\le t)+B\Pr(X>t)\le t+B\Pr(X>t),
\qquad\text{hence}\qquad \Pr(X>t)\ge\frac{\E[X]-t}B .
\]
By (ii) this applies to $X$ conditionally on $\wt\cD$. On $A$, (i) gives $\E_+[X\mid\wt\cD]\ge\Delta/2$, so with $t=\Delta/4$,
\[
\Pr\nolimits_+\bigl(X>\tfrac\Delta4\,\big|\,\wt\cD\bigr)\ \ge\ \frac{\Delta/2-\Delta/4}{B}=\frac\Delta{4B}\qquad\text{on }A .
\]
Integrating over $\wt\cD\in A$ gives $\Pr_+(X>\frac\Delta4)\ge\frac\Delta{4B}\wt P_+^{(n)}(A)$. On $A^c$, (i) gives $\E_-[X\mid\wt\cD]\ge\Delta/2$, and the same argument gives $\Pr_-(X>\frac\Delta4)\ge\frac\Delta{4B}\wt P_-^{(n)}(A^c)$.

Second, the PAC guarantee bounds both errors. Since (iii) holds for every $M$, averaging over $M\sim\Pi_\pm$ gives $\Pr_\pm(X>\frac\Delta4)\le\delta$. With the two bounds above,
\[
\wt P_+^{(n)}(A)+\wt P_-^{(n)}(A^c)\ \le\ \frac{8B\delta}\Delta .
\]

Finally, the Bretagnolle--Huber inequality gives
\[
\wt P_+^{(n)}(A)+\wt P_-^{(n)}(A^c)\ \ge\ \frac12\exp\bigl(-\mathrm{KL}(\wt P_+^{(n)}\|\wt P_-^{(n)})\bigr).
\]
The seed has the same distribution under both priors and is independent of the dataset, so by the chain rule for KL divergence $\mathrm{KL}(\wt P_+^{(n)}\|\wt P_-^{(n)})=\mathrm{KL}(P_+^{(n)}\|P_-^{(n)})$. Combining with the bound on the two errors, $\mathrm{KL}(P_+^{(n)}\|P_-^{(n)})\ge\ln\frac{\Delta}{16B\delta}$.
\end{proof}

\paragraph{Verification on $\MinimaxM$}
The reduction needs a lower bound on the loss that depends on the data only through a function $u(\wt\cD)$, whereas the loss of \cref{lem:minimax}(iii) weights the mistake at $y_i$ by a factor that depends on the unknown rate $p_i$. Restricting the loss to the unseen decision states, whose rates keep their prior, removes this dependence.

\begin{proof}[Proof of the lower bound of \cref{lem:minimax_kl}]
Fix an $(\veps,\delta)$-PAC algorithm, possibly randomized, with output $\wh\pi=\wh\pi(\wt\cD)$, where $\wt\cD=(\cD,\varrho)$ as in \cref{lem:minimax_reduction}. We apply \cref{lem:minimax_reduction} with the family $\cM=\cM_+\cup\cM_-$ and the priors $\Pi_\pm$ of \cref{sec:minimax_proof}, and
\begin{equation}
\label{eq:lb_Delta}
\Delta\ldef\frac{\gamma\,\alpha H\Vmax}{1+\gamma}\Bigl(1-\frac{n}{N}\Bigr),\qquad B\ldef\frac{2\gamma}{1+\gamma}\,\alpha H\Vmax ,
\end{equation}
where $\Delta>0$ since $n<N$. Its conclusion is $\mathrm{KL}\ge\ln\frac{\Delta}{16B\delta}=\ln\frac{1-n/N}{32\delta}$, which is the lower bound of \cref{eq:kl_sandwich}. It remains to check (i)--(iii) for $X\ldef\Jstar-J(\wh\pi)$. By \cref{lem:minimax}(iii),
\begin{equation}
\label{eq:lb_loss}
X=\frac{\Delta_Q}{N}\sum_{i\in[N]}\sum_{t\ge0}[\gamma(1-p_i)]^t\,\wh\pi_t(-\theta\mid y_i)\ \ge\ 0,
\end{equation}
where by \cref{lem:exit_loss} the probabilities $\wh\pi_t(\cdot\mid y_i)$ are determined by $\wh\pi$, hence by $\wt\cD$, and do not depend on $\mathbf p$. We also use $1-\frac1H=\gamma$ and $1-\gamma^2=\frac{1+\gamma}H$ throughout.

For condition (i), let $U\ldef U(\cD)\subseteq[N]$ be the set of $i$ such that no sample of $\cD$ has a state in $\{y_i\}$. By (S1), a sample at a decision state either stays there or exits, and a sample at $g$ or $b$ stays there, so each sample contains at most one decision state and $\abs U\ge N-n>0$. By \cref{lem:unseen} with $\cX_i=\{y_i\}$, $\Pr(p_i=\frac1H\mid\cD,\theta)\ge\frac12$ for $i\in U$, with equality unless $H=2$, where the two rates coincide. Since the seed $\varrho$ is independent of $(\theta,\mathbf p,\cD)$, this also holds conditionally on $(\wt\cD,\theta)$. On the event $p_i=\frac1H$ we have $\gamma(1-p_i)=\gamma^2$, so
\[
\E\bigl[[\gamma(1-p_i)]^t\,\big|\,\wt\cD,\theta\bigr]\ \ge\ \tfrac12\gamma^{2t}\qquad\text{for }i\in U .
\]
Every term in \cref{eq:lb_loss} is nonnegative, so restricting the outer sum to $i\in U$ and taking $\E[\,\cdot\mid\wt\cD,\theta]$, with $\wh\pi_t$ fixed given $\wt\cD$,
\begin{equation}
\label{eq:lb_conditional}
\E\bigl[X\,\big|\,\wt\cD,\theta\bigr]\ \ge\ \frac{\Delta_Q}{2N}\sum_{i\in U}\sum_{t\ge0}\gamma^{2t}\,\wh\pi_t(-\theta\mid y_i).
\end{equation}
Define $u$ as the discounted frequency with which $\wh\pi$ plays $+1$ on the unseen states,
\[
u(\wt\cD)\ldef\frac{1-\gamma^2}{\abs U}\sum_{i\in U}\sum_{t\ge0}\gamma^{2t}\,\wh\pi_t(+1\mid y_i)\ \in[0,1],
\]
which is a function of $\wt\cD$ alone. Since $\wh\pi_t(-1\mid y_i)=1-\wh\pi_t(+1\mid y_i)$ and $\sum_t\gamma^{2t}=\frac1{1-\gamma^2}$, the right-hand side of \cref{eq:lb_conditional} equals
\[
\frac{\Delta_Q\abs U}{2N(1-\gamma^2)}\,(1-u(\wt\cD))\ \text{ for }\theta=+1,\qquad
\frac{\Delta_Q\abs U}{2N(1-\gamma^2)}\,u(\wt\cD)\ \text{ for }\theta=-1 .
\]
With $\Delta_Q=2\gamma\alpha\Vmax$, $1-\gamma^2=\frac{1+\gamma}H$ and $\abs U\ge N-n$,
\[
\frac{\Delta_Q\abs U}{2N(1-\gamma^2)}=\frac{\gamma\alpha H\Vmax}{1+\gamma}\cdot\frac{\abs U}N\ \ge\ \Delta,
\]
which is (i).

For condition (ii), in \cref{eq:lb_loss}, $p_i\ge\frac1H$ gives $[\gamma(1-p_i)]^t\le\gamma^{2t}$, and $\sum_t\gamma^{2t}=\frac H{1+\gamma}$. With $\wh\pi_t\le1$ and $\Delta_Q=2\gamma\alpha\Vmax$, this gives $0\le X\le\frac{2\gamma}{1+\gamma}\alpha H\Vmax=B$.

For condition (iii), the condition on $\veps$ in \cref{lem:minimax_kl} is $\veps\Vmax\le\Delta/4$, so $\{X>\Delta/4\}\subseteq\{X>\veps\Vmax\}$, and by the definition of an $(\veps,\delta)$-PAC learner (\cref{sec:background}) the latter event has probability at most $\delta$ for every $(\theta,\mathbf p)$.
\end{proof}

\subsection{KL Upper Bound: Decoupling}
\label{app:kl_upper}

We prove the upper bound of \cref{lem:minimax_kl}, which holds for every $n$ and $N$ and does not involve the learner, by the decoupling outlined in \cref{sec:minimax_proof}. The argument uses nothing about exit-rate MDPs beyond the fact that each state draws its own hidden parameter, so we prove it for a general class of \emph{per-state mixture} MDPs (\cref{lem:decoupling_instance}) and then instantiate it on $\MinimaxM$.

\begin{definition}[Per-state mixture MDP]
\label{def:mixture}
Let $P_{\theta,p}(\cdot\mid s,a)$ be a family of next-state distributions indexed by a sign $\theta\in\{+1,-1\}$ and a parameter $p$, and let $\Lambda$ be a prior on $p$. In a \emph{per-state mixture} MDP, every state $s$ of a countable state space $\cS$ draws its own $p_s\sim\Lambda$ independently and transitions according to $P_{\theta,p_s}$, while rewards depend on neither $\theta$ nor $p_s$. A dataset consists of $n$ samples from one such draw: the pairs $(s_j,a_j)$ are i.i.d.\ from a fixed distribution $\mu$ that does not depend on $\theta$ or on the parameters $(p_s)_{s\in\cS}$, and are drawn independently of these parameters; given these pairs and the parameters, the next states $s'_j\sim P_{\theta,p_{s_j}}(\cdot\mid s_j,a_j)$ are independent. $P^{(n)}_\theta$ denotes the distribution of the dataset.
\end{definition}

Let $\bar P_\theta\ldef\E_{p\sim\Lambda}[P_{\theta,p}]$ be the kernel averaged over the prior, let $\mu(s)\ldef\sum_a\mu(s,a)$, and define two per-sample bounds on the information about $\theta$,
\[
\bar\kappa\ldef\E_{(s,a)\sim\mu}\,\mathrm{KL}\bigl(\bar P_{+1}(\cdot\mid s,a)\,\big\|\,\bar P_{-1}(\cdot\mid s,a)\bigr),\qquad
\kappa_s\ldef\sup_{a,\,p\in\operatorname{supp}\Lambda}\mathrm{KL}\bigl(P_{+1,p}(\cdot\mid s,a)\,\big\|\,P_{-1,p}(\cdot\mid s,a)\bigr).
\]
The first is the information of a sample whose parameter is unknown and integrated out. The second is the largest information of a sample at $s$, under the most informative parameter.

\begin{lemma}[Decoupling of per-state hidden parameters]
\label{lem:decoupling_instance}
For every per-state mixture MDP,
\[
\mathrm{KL}\bigl(P_{+1}^{(n)}\,\big\|\,P_{-1}^{(n)}\bigr)\ \le\ \underbrace{n\,\bar\kappa}_{\text{states seen once}}\ +\ \underbrace{n(n-1)\sum_{s\in\cS}\mu(s)^2\,\kappa_s}_{\text{states seen more than once}}.
\]
\end{lemma}

Every sample is charged $\bar\kappa$, and a sample that shares its state with another is charged $\kappa_s$ in addition. The factor $n(n-1)\sum_s\mu(s)^2$ bounds the expected number of such samples, and is small when $\mu$ is spread over many states.

\begin{proof}
Write $z\ldef(s_j,a_j)_{j\le n}$ and $\mathbf s'\ldef(s'_j)_{j\le n}$. Call a sample $j$ \emph{repeated} if some other sample has the same state, $s_{j'}=s_j$ for some $j'\ne j$; whether $j$ is repeated is determined by $z$. Rewards carry no information about $\theta$ and are omitted.

We first reveal the parameters of repeated states. Let $\mathbf p_{\mathrm{rep}}$ be the parameters of the states of the repeated samples. Giving the learner $\mathbf p_{\mathrm{rep}}$ in addition to the dataset can only increase the divergence (data processing). The pair $(z,\mathbf p_{\mathrm{rep}})$ has the same distribution under both signs, since $z$ is drawn from $\mu$ and the parameters from $\Lambda$ whatever $\theta$ is. By the chain rule for KL divergence, only the next states contribute:
\begin{equation}
\label{eq:tv_chain}
\mathrm{KL}\bigl(P_{+1}^{(n)}\,\big\|\,P_{-1}^{(n)}\bigr)\le\E\Bigl[\mathrm{KL}\bigl(P_{+1}(\mathbf s'\mid z,\mathbf p_{\mathrm{rep}})\,\big\|\,P_{-1}(\mathbf s'\mid z,\mathbf p_{\mathrm{rep}})\bigr)\Bigr].
\end{equation}

Given $z$ and $\mathbf p_{\mathrm{rep}}$, the next states are independent across $j$:
\begin{itemize}
\item a repeated sample has $s'_j\sim P_{\theta,p_{s_j}}(\cdot\mid s_j,a_j)$ with $p_{s_j}$ revealed;
\item a non-repeated sample has $s'_j\sim\bar P_\theta(\cdot\mid s_j,a_j)$, as its parameter is not revealed, is observed by no other sample, and is therefore integrated out against $\Lambda$.
\end{itemize}
KL divergence is additive over independent components, so the divergence inside \cref{eq:tv_chain} is a sum over $j$, in which a non-repeated sample contributes $\mathrm{KL}(\bar P_{+1}(\cdot\mid s_j,a_j)\|\bar P_{-1}(\cdot\mid s_j,a_j))$ and a repeated sample at most $\kappa_{s_j}$.

It remains to take expectations over $z$. For the non-repeated samples, we add the nonnegative averaged-kernel terms of the repeated samples and obtain at most $\sum_{j\le n}\mathrm{KL}(\bar P_{+1}(\cdot\mid s_j,a_j)\|\bar P_{-1}(\cdot\mid s_j,a_j))$, whose expectation is $n\bar\kappa$. For the repeated samples, sample $j$ is repeated only if some $j'\ne j$ has $s_{j'}=s_j$, so
\[
\sum_{j\le n}\ind\{j\text{ repeated}\}\,\kappa_{s_j}\ \le\ \sum_{j\le n}\sum_{j'\ne j}\ind\{s_{j'}=s_j\}\,\kappa_{s_j},
\]
a sum over the $n(n-1)$ ordered pairs $(j,j')$. Since $s_j$ and $s_{j'}$ are independent with distribution $\mu$, each term has expectation $\sum_s\mu(s)\cdot\mu(s)\,\kappa_s=\sum_s\mu(s)^2\kappa_s$, which gives the second term of the bound.
\end{proof}

\begin{proof}[Proof of the upper bound of \cref{lem:minimax_kl}]
$\MinimaxM$ under $\Pi_\pm$ is a per-state mixture MDP with $\Lambda=\mathrm{Unif}\{\frac1H,\frac12\}$ and $P_{\pm1}^{(n)}=P_\pm^{(n)}$, so by \cref{lem:decoupling_instance} it suffices to bound $\bar\kappa$ and $\sum_s\mu(s)^2\kappa_s$. The exits $g,b$ are absorbing under both signs, so samples there carry no information about $\theta$: their divergence is zero, $\kappa_g=\kappa_b=0$, and only the decision states contribute.

For $\bar\kappa$, by the second claim of \cref{lem:exit_kl}, $\bar P_\theta(\cdot\mid y_i,a)$ is the kernel of $\MinimaxWarmupM$ at the mean rate $\bar p\ge\frac14$ of \cref{eq:marginal_exit}, so the first claim gives
\[
\mathrm{KL}\bigl(\bar P_{+1}(\cdot\mid y_i,a)\,\big\|\,\bar P_{-1}(\cdot\mid y_i,a)\bigr)\ \le\ \frac{24\alpha^2}{\bar p}\ \le\ 96\alpha^2 .
\]
The decision states have total $\mu$-mass $\frac13$, hence $\bar\kappa\le32\alpha^2$.

For $\kappa_s$, \cref{lem:exit_kl} with $p\ge\frac1H$ gives $\kappa_{y_i}\le24H\alpha^2$, attained at a slow state, and $\mu(y_i)=\frac1{3N}$, hence
\[
\sum_s\mu(s)^2\kappa_s\ \le\ N\cdot\frac1{9N^2}\cdot24H\alpha^2=\frac{8H\alpha^2}{3N}.
\]

Substituting both bounds into \cref{lem:decoupling_instance} and using $n(n-1)\le n^2$ gives the upper bound of \cref{eq:kl_sandwich}.
\end{proof}

\subsection{\texorpdfstring{Proof of \cref{thm:minimax} and its Form for General $N$}{Proof of the Lower Bound and its Form for General N}}
\label{app:constants}

\cref{thm:minimax} is stated for $N\ge H^3\ln(1/\delta)/\veps^2$. The argument of \cref{sec:minimax_proof} gives a bound for every $N$, which we state first, with explicit constants.

\begin{theorem}[\cref{thm:minimax} for general $N$]
\label{thm:minimax_finite}
Let $c_\Delta\ldef\frac{35}{432}$, $c\ldef c_\Delta^2/165$, $\veps_0\ldef c_\Delta/4$ and $\delta_0\ldef\frac{35}{1152e}$. For every $\gamma\in[1/2,1)$, $\veps\in(0,\veps_0]$, $\delta\in(0,\delta_0]$ and $N\in\mathbb N$, let $\cM=\cM_+\cup\cM_-$ be the family of instances $\MinimaxM$ of \cref{sec:minimax_proof} with $\alpha\ldef\veps/(c_\Delta H)$, with the class $\cF=\{f_{+1},f_{-1}\}$ and the data distribution $\mu$ of \cref{eq:lb_mu}. Then item~1 of \cref{thm:minimax} holds, and any $(\veps,\delta)$-PAC learner on $\cM$ whose only access to the MDP is a dataset of $n$ i.i.d.\ samples from $\mu$ (and which may otherwise know $\cM$, $\cF$ and $\mu$, be randomized, and output a non-stationary policy) must have
\[
n\ \ge\ c\cdot\min\Bigl\{\frac{H^2\ln(1/\delta)}{\veps^2},\ \frac{N}{H}\Bigr\}.
\]
\end{theorem}

\begin{proof}
Since $\alpha\le\frac1{4H}$ for $\veps\le\veps_0$, item~1 of \cref{thm:minimax} is \cref{lem:minimax}(i),(ii). For the bound on $n$, we distinguish two cases.

Suppose first that $N\ge36nH$. Then $1-\frac{n}N\ge\frac{35}{36}$ and $\frac{8nH}{3N}\le\frac2{27}$. The upper bound of \cref{lem:minimax_kl} is then at most $(32+\frac2{27})n\alpha^2\le33n\alpha^2$ and its lower bound is at least $\ln\frac{35}{1152\,\delta}$, so
\begin{equation}
\label{eq:lb_combined}
33\,n\alpha^2\ \ge\ \ln\frac{35}{1152\,\delta}.
\end{equation}
It remains to choose $\alpha$. By \cref{eq:lb_Delta}, using $\frac\gamma{1+\gamma}\ge\frac13$ (as $\gamma\ge\frac12$), we have $\Delta/4\ge c_\Delta\alpha H\Vmax$ with $c_\Delta\ldef\frac{35}{432}$. Thus $\alpha\ldef\veps/(c_\Delta H)$ satisfies $\veps\Vmax\le\Delta/4$, the hypothesis of \cref{lem:minimax_kl}, and \cref{eq:alpha_scale}. Furthermore, it satisfies $\alpha\le\frac1{4H}$ whenever $\veps\le\veps_0=c_\Delta/4$. For $\delta\le\delta_0=\frac{35}{1152e}$, the right-hand side of \cref{eq:lb_combined} is at least $\frac15\ln(1/\delta)$, hence
\[
n\ \ge\ \frac{\ln(1/\delta)}{165\,\alpha^2}=\frac{c_\Delta^2}{165}\cdot\frac{H^2\ln(1/\delta)}{\veps^2}.
\]

If instead $N<36nH$, then $n>N/(36H)$ directly.

In both cases,
\[
n\ge c\cdot\min\bigl\{H^2\ln(1/\delta)/\veps^2,\,N/H\bigr\},
\]
with $c=\min\{c_\Delta^2/165,\,1/36\}=c_\Delta^2/165\approx4.0\cdot10^{-5}$, $\veps_0=c_\Delta/4\approx0.02$ and $\delta_0\approx0.01$. We did not optimize these constants.
\end{proof}

\begin{proof}[Proof of \cref{thm:minimax}]
Take the family, the class and the data distribution of \cref{thm:minimax_finite}. For $N\ge H^3\ln(1/\delta)/\veps^2$ we have $N/H\ge H^2\ln(1/\delta)/\veps^2$, so the minimum in \cref{thm:minimax_finite} is its first term.
\end{proof}

\begin{proof}[Proof of \cref{cor:generative}]
On the family $\cM$ of \cref{thm:minimax_finite}, for every $N\ge1$, $\abs\cF=2$, $\Qstar_M\in\cF$ by \cref{lem:minimax}(i), and \cref{assu:concentrability} holds with $C\le6$ by \cref{lem:minimax}(ii). The class and the distribution $\mu$ are the same for every $M\in\cM$, so \cref{algo:generative} does not depend on $M$, and by \cref{thm:generative} it is $(\veps,\delta)$-PAC on $\cM$. With $C\le6$, $\abs\cF=2$ and $\delta\le\frac12$, its number of queries is $O\bigl(\frac H{\veps^2}\ln^2\frac H{\veps^2}\ln\frac1\delta\bigr)=\wt O(H\ln(1/\delta)/\veps^2)$, for every $N$.
\end{proof}

\cref{thm:minimax_finite} shows that a state space large relative to the dataset, $N\gtrsim nH$, is sufficient for the quadratic dependence. The second term of the minimum, $N/H$, marks where our argument stops, not a proved transition to an easier regime: the decoupling lemma charges every repeated state the worst case, and the sample complexity between the two regimes is not determined.

The comparison with tabular offline RL in \cref{sec:minimax_results} uses the following form of the result of \citet{li2024}. With the clipped single-policy coefficient $C^\star_{\mathrm{clipped}}\ldef\max_{s,a}\min\{d^{\pi^\star}(s,a),1/\abs\cS\}/\mu(s,a)$, where $d^{\pi^\star}$ is the discounted occupancy of $\pi^\star$, they prove that $\tilde O(\abs\cS C^\star_{\mathrm{clipped}}H^3/\epsilon^2)$ samples suffice for an $\epsilon$-optimal policy and that this rate is minimax optimal up to logarithmic factors; rescaling for an $\veps\Vmax$-optimal policy gives $\tilde\Theta(\abs\cS C^\star_{\mathrm{clipped}}H/\veps^2)$, which is linear in $H$. Since $C^\star_{\mathrm{clipped}}\le C^\star\ldef\max_{s,a}d^{\pi^\star}(s,a)/\mu(s,a)$, which is bounded by the $C$ of \cref{assu:concentrability}, the upper bound remains valid with $C^\star$ or $C$ in place of $C^\star_{\mathrm{clipped}}$.

Our instance lies in the regime where the data are thinly spread over many states. This is not a lack of coverage in the sense of \cref{assu:concentrability}, which bounds $\mu$ only relative to what policies can reach. What it violates is a uniform lower bound on $\mu$, a condition we do not assume and which would restrict the state space to $\abs\cS\abs\cA\le C$.

\subsection{Known Exit Rate}
\label{app:known_rate}

With a known exit rate, the horizon dependence of the warm-up MDP is linear (\cref{sec:minimax_warmup}).

\begin{proposition}[Known exit rate]
\label{prop:known_rate}
Let $\gamma$, $\veps$ and $\delta$ be as in \cref{thm:minimax}. On the two instances $\MinimaxWarmupM$, $\theta\in\{+1,-1\}$, with $p=1/H$, $\alpha=\veps/(c_\Delta H)$ for the constant $c_\Delta$ of \cref{thm:minimax_finite}, and $\mu(y,a)\ge1/C$ for both $a\in\cA$, $(\veps,\delta)$-PAC learning from $n$ i.i.d.\ samples of $\mu$ needs $n=\Omega(H\ln(1/\delta)/\veps^2)$, and $n=O(CH\ln(1/\delta)/\veps^2)$ suffices. The lower bound also holds for any learner with generative access that makes at most $n$ queries, chosen adaptively, which is the tightness claim for \cref{thm:generative}.
\end{proposition}

The lower bound is the argument of \cref{app:kl_lower,app:kl_upper,app:constants} with a single state and no prior on the rate, so that the samples are independent and no decoupling is needed. The upper bound is the sign test of \cref{lem:sign_test}.

\begin{proof}[Proof of \cref{prop:known_rate}]
For the lower bound, apply \cref{lem:minimax_reduction} with $\cM_\pm$ the single instance with $\theta=\pm1$, so that the priors are point masses. By \cref{lem:minimax_warmup}(ii) with $p=\frac1H$,
\[
\Jstar-J(\wh\pi)=\Delta_Q\sum_{t\ge0}\gamma^{2t}\,\wh\pi_t(-\theta\mid y).
\]
With $u(\wt\cD)\ldef(1-\gamma^2)\sum_t\gamma^{2t}\wh\pi_t(+1\mid y)\in[0,1]$, the loss equals $\frac{\Delta_Q}{1-\gamma^2}(1-u(\wt\cD))$ under $\theta=+1$ and $\frac{\Delta_Q}{1-\gamma^2}u(\wt\cD)$ under $\theta=-1$, so conditions (i) and (ii) hold with
\[
\Delta=B=\frac{\Delta_Q}{1-\gamma^2}=\frac{2\gamma}{1+\gamma}\,\alpha H\Vmax .
\]
Since $\frac{2\gamma}{1+\gamma}\ge\frac23$, the choice of $\alpha$ gives $\veps\Vmax=c_\Delta\alpha H\Vmax\le\Delta/4$, so condition (iii) holds for every $(\veps,\delta)$-PAC learner by its definition (\cref{sec:background}), and $\mathrm{KL}(P_+^{(n)}\|P_-^{(n)})\ge\ln\frac1{16\delta}$. In the other direction, the samples are independent given $\theta$, so by additivity of KL divergence and \cref{lem:minimax_warmup}(iii) with $p=\frac1H$, the divergence is at most $24nH\alpha^2=O(n\veps^2/H)$. Comparing the two bounds gives $n=\Omega(H\ln(1/\delta)/\veps^2)$ for $\delta\le\delta_0$.

For the upper bound, the learner applies the sign test of \cref{lem:sign_test} to the samples at $(y,+1)$ and outputs $\wh\pi(a\mid y)\ldef\ind\{a=\wh\theta\}$. Two events can make it fail, and each is given probability $\delta/2$. First, there may be too few samples at $(y,+1)$. With $\mu(y,+1)\ge\frac1C$, the number $m$ of such samples in a dataset of size $n$ is binomial with mean at least $\frac nC$, so $m\ge\frac n{2C}$ except with probability $\exp(-\frac n{8C})$ by the multiplicative Chernoff bound. This is at most $\delta/2$ once $n\ge8C\ln(2/\delta)$. Second, the sign test may err. \cref{lem:sign_test} with $p=\frac1H$ gives $\Pr(\wh\theta\ne\theta)\le\exp(-\frac32\alpha^2Hm)\le\delta/2$ once $m\ge\frac23\ln(2/\delta)/(H\alpha^2)=O(H\ln(1/\delta)/\veps^2)$.
On $\{\wh\theta=\theta\}$ the loss is $0$ by \cref{lem:minimax_warmup}(ii). Thus $n=O(CH\ln(1/\delta)/\veps^2)$ samples suffice.

The same lower bound holds when the learner has generative access, that is, when it may draw samples $s'\sim P(\cdot\mid s,a)$ from state-action pairs of its choice, with $n$ the total number of samples. Let $P_\pm$ be the distribution of the learner's samples under $\theta=\pm1$. \cref{lem:minimax_reduction} uses the data only as the input from which $\wh\pi$ is computed: its conditions (i) and (ii) concern the loss of $\wh\pi$, which is given by \cref{lem:minimax_warmup}(ii) as before, and condition (iii) is the PAC guarantee. Hence $\mathrm{KL}(P_+\|P_-)\ge\ln\frac1{16\delta}$ again. In the other direction, the transitions at $g$ and $b$ do not depend on $\theta$, so only the samples at $(y,+1)$ and $(y,-1)$ contribute to the divergence. There are at most $n$ of them, and by the chain rule for KL divergence each contributes at most $24H\alpha^2$ given the past, whatever the adaptive choice of the pairs, so $\mathrm{KL}(P_+\|P_-)\le24nH\alpha^2$ by \cref{lem:minimax_warmup}(iii). Comparing the two bounds gives $n=\Omega(H\ln(1/\delta)/\veps^2)$ samples in total.
\end{proof}

\section{Continuous State Space}
\label{app:continuous_s}

The dependence on $N$ disappears when the state space is a continuum, where some form of function approximation is unavoidable. The continuous instance embeds the finite hidden structure at an arbitrarily fine resolution: the exit rate is constant on each of $N$ intervals of $[0,1]$, and $N$ is a free parameter that we choose, as a function of $(\veps,\delta)$, large enough that the term $N/H$ never binds. The hardness comes from this fine hidden structure, and not from the absence of repeated exact states alone. Two samples that fall in the same interval share its rate and can still reveal it, and the bound holds because such coincidences are rare once $N\gtrsim nH$.

\begin{corollary}[Continuous state space]
\label{cor:minimax_continuous}
For $\gamma$, $\veps$ and $\delta$ as in \cref{thm:minimax}, there exists a family of MDPs whose state space consists of the unit interval $[0,1]$ and two additional states, with $\abs{\cA}=2$ and $\cF=\{f_{+1},f_{-1}\}$ satisfying \cref{assu:realizability,assu:completeness}, and $\mu$ satisfying \cref{assu:concentrability} with $C\le6$, such that $(\veps,\delta)$-PAC learning requires $n=\Omega(H^2\ln(1/\delta)/\veps^2)$ samples.
\end{corollary}

The proof of \cref{thm:minimax} uses $\MinimaxM$ only through the two bounds of \cref{lem:minimax_kl}, so it suffices to build an instance on $[0,1]$ on which both bounds hold. The rate must be a measurable function of the state, so we let it be constant on each of $N$ intervals $I_i$. Here $N$ is no longer the size of the state space but the \emph{resolution} of the construction. The two bounds transfer as follows.
\begin{itemize}
\item For the upper bound, a dataset of the continuous instance is a dataset of $\MinimaxM$ in which each decision state $y_i$ is replaced by a point drawn uniformly from $I_i$, independently of $\theta$, the rates and the other samples. Such a replacement leaves the KL divergence unchanged.
\item The lower bound is proved again, with the interval $I_i$ in place of the state $y_i$.
\end{itemize}

\begin{proof}[Proof of \cref{cor:minimax_continuous}]
Let $N\ldef\lceil H^3\ln(1/\delta)/\veps^2\rceil$, partition $[0,1]$ into intervals $I_i\ldef[\frac{i-1}N,\frac iN)$, $i\in[N]$ ($I_N$ closed), and take $\cE([0,1],\mathrm{Unif}[0,1],p,\theta,\alpha)$ with $p(x)\ldef p_i$ on $I_i$ and the same $\theta$, $\mathbf p$, $\alpha$ and $\cF$ as $\MinimaxM$. By \cref{lem:exit_bellman,lem:exit_conc} the assumptions hold with $C\le6$. Fix an $(\veps,\delta)$-PAC algorithm with output $\wh\pi$ and write $X\ldef\Jstar-J(\wh\pi)$.

We first show that the upper bound of \cref{lem:minimax_kl} holds on this instance. Let $\phi$ be the map that sends $x\in I_i$ to $y_i$ and fixes $g$ and $b$, applied to every current and next state of a dataset. Let $P^{(n)}_{\pm}$ and $Q^{(n)}_{\pm}$ be the distributions of $\cD$ and of $\phi(\cD)$ on this instance under $\Pi_\pm$. Since $\phi$ maps $\mathrm{Unif}[0,1]$ to $\mathrm{Unif}\{y_i\}$ and preserves the rates, $Q^{(n)}_{\pm}$ is the data distribution of $\MinimaxM$. Conversely, given $\phi(\cD)$, the dataset $\cD$ is recovered by drawing, for each sample at $y_i$, an independent uniform point of $I_i$; this conditional distribution does not involve $\theta$. Since $\phi(\cD)$ is a function of $\cD$, the chain rule for KL divergence gives
\[
\mathrm{KL}\bigl(P^{(n)}_{+}\,\big\|\,P^{(n)}_{-}\bigr)=\mathrm{KL}\bigl(Q^{(n)}_{+}\,\big\|\,Q^{(n)}_{-}\bigr)+\E\Bigl[\mathrm{KL}\bigl(P_{+}(\cD\mid \phi(\cD))\,\big\|\,P_{-}(\cD\mid \phi(\cD))\bigr)\Bigr],
\]
and the second term is zero. The first term is the divergence of $\MinimaxM$, so the upper bound holds on this instance.

Next, we show that the lower bound holds. Let $U\ldef U(\cD)$ be the set of $i$ such that no sample has a state in $I_i$; as before $\abs U\ge N-n$. By \cref{lem:unseen} with $\cX_i=I_i$, each unseen interval keeps its prior, $\Pr(p_i=\frac1H\mid\cD,\theta)\ge\frac12$ for $i\in U$, and also conditionally on $(\wt\cD,\theta)$ as in \cref{app:kl_lower}. Using $d_0=\mathrm{Unif}[0,1]$ in \cref{lem:exit_loss} and restricting to the unseen intervals as in \cref{eq:lb_conditional},
\[
\E\bigl[X\,\big|\,\wt\cD,\theta\bigr]\ \ge\ \frac{\Delta_Q}{2}\sum_{i\in U}\int_{I_i}\sum_{t\ge0}\gamma^{2t}\,\wh\pi_t(-\theta\mid x)\,dx .
\]
Define
\[
u(\wt\cD)\ldef\frac{(1-\gamma^2)N}{\abs U}\sum_{i\in U}\int_{I_i}\sum_{t\ge0}\gamma^{2t}\,\wh\pi_t(+1\mid x)\,dx\ \in[0,1],
\]
where the range follows from $\abs{I_i}=\frac1N$ and $\sum_t\gamma^{2t}=\frac1{1-\gamma^2}$. The right-hand side of the previous display is then $\frac{\Delta_Q\abs U}{2N(1-\gamma^2)}$ times $1-u(\wt\cD)$ or $u(\wt\cD)$, as in \cref{app:kl_lower}. Conditions (i)--(iii) of \cref{lem:minimax_reduction} therefore hold with the $\Delta$ and $B$ of \cref{eq:lb_Delta} by the same argument, and the lower bound follows.

Finally, the proof of \cref{thm:minimax_finite} uses the instance only through these two bounds, and gives $n\ge c\cdot\min\{H^2\ln(1/\delta)/\veps^2,\,N/H\}$. By the choice of $N$, $N/H\ge H^2\ln(1/\delta)/\veps^2$, hence $n\ge c\,H^2\ln(1/\delta)/\veps^2$.
\end{proof}

\part{\texorpdfstring{Proofs from \cref{sec:lower_bound}}{Proofs for \ref{sec:lower_bound}}}
\label{part:fqi}

This part is organized as follows. \Cref{app:fqi} proves the properties of the hard instance $\fqiM$ and of its class $\cF_c$ (\cref{lem:decision,lem:anchor,lem:instance}). \Cref{app:ramp} identifies which function each regression step selects. \Cref{app:fqi_proof} proves \cref{lem:fqi_cycle,thm:fqi} and a matching upper bound on the instance. The remaining sections build on these: averaging (\cref{app:average}), fresh batches (\cref{app:fresh}), and the reverse-order policy with \cref{prop:reverse,cor:reverse_fqi} (\cref{app:reverse}). Statements and explanations of \cref{sec:lower_bound} are not repeated here: each result is either proved as stated or obtained from a more general statement.

\section{Hard Instance Construction}
\label{app:fqi}

In this section, we prove the properties of the instance $\fqiM$ stated in \cref{sec:decision,sec:stochastic}. We first justify the reward normalization in \cref{app:prelim_shift}. \cref{app:decision,app:anchor} treat the decision component and the anchor (\cref{lem:decision,lem:anchor}). \cref{app:closure,app:ramp_class} describe the class $\cF_c$ through the Bellman updates of the cycle functions and the ramp functions, and \cref{app:instance} proves \cref{lem:instance}.

\paragraph{Notation} We use the notation of \cref{sec:decision,sec:stochastic,sec:fqi_proof} and write $V_f(s)\ldef\max_af(s,a)$, $f(x)$ for $f(x,\cdot)$ when $f$ is independent of the action at $x$. We call $f(s,a)$ the \emph{entry} of $f$ at the cell $(s,a)$, or, when the state is clear, the entry of the action $a$. We write $p_K\ldef\Pr\bigl(\Jstar-J(\pi_K)>\veps\Vmax\bigr)$ for the probability that the output of FQI after $K$ iterations is not $\veps\Vmax$-optimal. Throughout, $\gamma\ge3/4$ (thus $H\ge4$),  $p\in\{0,1\}$, and the following consequences of \cref{eq:params} are used:
\begin{equation}
\label{eq:ids}
(1-\gamma)D=\tfrac\nu2,\qquad \gamma^2\eta=\tfrac\nu4,\qquad D-B=\eta\le\tfrac49\nu,\qquad D\ge2\nu .
\end{equation}
In particular, the rewards of the decision component lie in $[-b,0]$ when $\gamma H\nu\le2b$, as stated in \cref{sec:decision}: $\tfrac\zeta2=\tfrac\nu2\le\gamma B<\gamma D=\tfrac{\gamma H\nu}2\le b$, where $\gamma B\ge\tfrac\nu2$ follows from $B\ge D-\tfrac49\nu\ge\tfrac{14}9\nu$.

\subsection{Reward Normalization}
\label{app:prelim_shift}

$\fqiM$ uses rewards in $[-b,b]$, which keeps the anchor symmetric around zero. Nothing is lost relative to the $[0,\Rmax]$ normalization of \citet{chen2019,xie2020}: adding $b$ to every reward shifts every value function by the constant $bH$, and every quantity of interest is invariant to such a shift.

\begin{lemma}[Reward shift]
\label{lem:shift}
Let $M$ be an MDP with rewards in $[-b,b]$ and let $\cF$ be a function class. Let $M'$ be $M$ with every reward increased by $b$, so that its rewards lie in $[0,2b]=[0,\Rmax]$, and let $\cF'\ldef\{f+bH:f\in\cF\}$. Then:
\begin{enumerate}
\item[(i)] for every policy $\pi$, $Q^\pi_{M'}=Q^\pi_M+bH$;
\item[(ii)] greedy policies, $\Jstar-J(\pi)$, and the concentrability coefficient of $\mu$ are the same for $M$ and $M'$;
\item[(iii)] $\cF'$ satisfies \cref{assu:realizability,assu:completeness} for $M'$ if and only if $\cF$ does for $M$;
\item[(iv)] FQI with $(\cF',\cD')$, where $\cD'$ is $\cD$ with $R'$, produces $f_k+bH$ and the same policies as with $(\cF,\cD)$.
\end{enumerate}
\end{lemma}

\begin{proof}
(i) $Q^\pi_{M'}=\E^\pi\sum_t\gamma^t(r_t+b)=Q^\pi_M+b\sum_t\gamma^t=Q^\pi_M+bH$.

(ii) Adding a constant changes no argmax and no difference of values. The concentrability coefficient depends only on the transitions, $d_0$ and $\mu$, which are unchanged.

(iii) Since $b+\gamma bH=bH$, $\cT_{M'}(f+bH)=\cT_Mf+bH$. Hence, $\cT_{M'}$ maps $\cF'$ into itself if and only if $\cT_M$ maps $\cF$ into itself, and $Q^\star_{M'}=Q^\star_M+bH\in\cF'$ if and only if $Q^\star_M\in\cF$.

(iv) The regression target of a sample under $M'$ against $g+bH$ is $r+b+\gamma(V_g(s')+bH)=r+\gamma V_g(s')+bH$. Thus $\hL_{\cD'}(f+bH;g+bH)=\Lempd(f;g)\,\forall\,f,g$. Let $f'_k$ denote the iterates of FQI with $(\cF',\cD')$ from $f'_0=f_0+bH$. If $f'_{k-1}=f_{k-1}+bH$, the two regressions at step $k$ have the same loss up to the shift, and $f'_k=f_k+bH$. By induction, this holds for all $k$, and since a constant shift preserves greedy actions, the policies coincide.
\end{proof}

\subsection{Proof of \texorpdfstring{\cref{lem:decision}}{Lemma \ref{lem:decision}} (Decision Component Properties)}
\label{app:decision}

The derivations in this section follow from the formulas below; they give the Bellman update on $\cX_d$ of any $f$ with $f(e,\cdot)=0$, which holds for every function we consider, and come directly from the dynamics of the decision component (\cref{sec:decision}):
\begin{equation}
\label{eq:app_T}
(\cT f)(s_p,\textit{move})=-\tfrac\zeta2+\gamma V_f(s_{1-p}),\quad(\cT f)(s_p,\textit{stay})=-\gamma B+\gamma V_f(s_p),\quad(\cT f)(\cdot,\textit{exit})=(\cT f)(e,\cdot)=0. 
\end{equation}

The cycle functions $h_0,h_1$ are the unique solution of \cref{eq:cycle_identity}; \cref{tab:h_vals} lists their entries, which we verify in the proof of \cref{lem:decision}.

\begin{table}[ht]
    \centering
    \begin{tabular}{c|ccc}
        \diagbox{$s$}{$a$} & \textit{move} & \textit{stay} & \textit{exit} \\
        \hline
        $s_p$     & $-\zeta/2 + \gamma^2\eta$ & $\gamma\eta$ & $0$ \\
        $s_{1-p}$ & $D$ & $-\gamma B + \gamma^2\eta$ & $0$ \\
        $e$       & $0$ & $0$ & $0$
    \end{tabular}
    \caption{$h_p(s,a)$ on the decision component.}
    \label{tab:h_vals}
\end{table}

\begin{lemma}[Values of the cycle functions]
\label{lem:cycle}
$V_{h_p}(s_p)=\gamma\eta$ is attained only by \textit{stay}, and $V_{h_p}(s_{1-p})=D$ is attained only by \textit{move}. Consequently, the Bellman target drift at the carrier cell is
\[
(\cT h_{1-p}-\cT h_p)(s_{1-p},\textit{move})=\Theta(\nu H).
\]
\end{lemma}

\begin{proof}
Compare the rows of \cref{tab:h_vals}, and use \cref{eq:ids}. At the trap of $h_p$, $s_p$:
\[
\underbrace{-\tfrac\zeta2+\gamma^2\eta=-\tfrac\nu4}_{\textit{move}}\ <\ \underbrace{0}_{\textit{exit}}\ <\ \underbrace{\gamma\eta}_{\textit{stay}}.
\]
At the carrier of $h_p$, $s_{1-p}$:
\[
\underbrace{-\gamma B+\gamma^2\eta=-\gamma\bigl(D-(1+\gamma)\eta\bigr)}_{\textit{stay}}\ <\ \underbrace{0}_{\textit{exit}}\ <\ \underbrace{D}_{\textit{move}},
\]
where the first inequality uses $D\ge2\nu>(1+\gamma)\eta$. For the Bellman target drift, \cref{eq:app_T} gives 
\[
(\cT h_{1-p}-\cT h_p)(s_{1-p},\textit{move})=\gamma\bigl(V_{h_{1-p}}(s_p)-V_{h_p}(s_p)\bigr)=\gamma(D-\gamma\eta)=\gamma\bigl(\tfrac{H\nu}{2}-\tfrac{\nu}{4\gamma}\bigr)=\Theta(\nu H).\qedhere
\]
\end{proof}

\begin{proof}[Proof of \cref{lem:decision}]
(i) The greedy values and actions of the functions of \cref{tab:h_vals} are those of \cref{lem:cycle}. It remains to check that these functions satisfy \cref{eq:cycle_identity}; the solution is unique, since the map $(h_0,h_1)\mapsto(\cT h_1+\nu\ind\{(s_1,\textit{move})\},\ \cT h_0+\nu\ind\{(s_0,\textit{move})\})$ is a $\gamma$-contraction in the sup norm. To this end, apply \cref{eq:app_T} with $f=h_{1-p}$, whose values are $V_{h_{1-p}}(s_{1-p})=\gamma\eta$ and $V_{h_{1-p}}(s_p)=D$ by \cref{lem:cycle}, and compare with \cref{tab:h_vals}:
\begin{align*}
(\cT h_{1-p})(s_p,\textit{move})&=-\tfrac\zeta2+\gamma\cdot\gamma\eta&&=h_p(s_p,\textit{move}),\\
(\cT h_{1-p})(s_p,\textit{stay})&=-\gamma B+\gamma D=\gamma\eta&&=h_p(s_p,\textit{stay}),\\
(\cT h_{1-p})(s_{1-p},\textit{stay})&=-\gamma B+\gamma\cdot\gamma\eta&&=h_p(s_{1-p},\textit{stay}),\\
(\cT h_{1-p})(s_{1-p},\textit{move})&=-\tfrac\zeta2+\gamma D=D-\nu+\frac{\nu}{2}-(1-\gamma)D=D-\nu&&=h_p(s_{1-p},\textit{move})-\nu.
\end{align*}
The \textit{exit} and $e$ entries are all $0$.

(ii) $\Jstar=0$. From $s_p$, $\pi_p$ stays forever and pays $\gamma B$ per step; from $s_{1-p}$, it pays $\zeta/2$ to move once and then stays forever. Since $d_0$ is uniform on $\{s_0,s_1\}$,
\[
\Jstar-J(\pi_p)=\tfrac12\Bigl(\gamma B\sum_{t\ge0}\gamma^t\Bigr)+\tfrac12\Bigl(\tfrac\zeta2+\gamma\cdot\gamma B\sum_{t\ge0}\gamma^t\Bigr)=\tfrac12\bigl(\gamma BH+\tfrac\zeta2+\gamma^2BH\bigr).
\]
For the lower bound, \cref{eq:params} and $1/H=1-\gamma$ give
\[
\gamma BH=\gamma H\Bigl(\frac{H\nu}2-\frac{\nu}{4\gamma^2}\Bigr)=\nu H^2\Bigl(\frac\gamma2-\frac{1-\gamma}{4\gamma}\Bigr)\ \ge\ \frac7{24}\nu H^2,
\]
as the bracket is increasing in $\gamma$ and equals $\tfrac7{24}$ at $\gamma=\tfrac34$. Dropping $\zeta/2\ge0$,
\[
\Jstar-J(\pi_p)\ \ge\ \tfrac12(1+\gamma)\gamma BH\ \ge\ \tfrac12\cdot\tfrac74\cdot\tfrac7{24}\,\nu H^2=\tfrac{49}{192}\,\nu H^2\ >\ c_0\nu H^2 =\tfrac{1}{10}\nu H^2.
\]
\end{proof}

The cycle already appears over the incomplete class $\cF_r=\{h_0,h_1,\Qstar\}$ of \cref{sec:decision}, on every dataset that contains the carrier cell.

\begin{lemma}[Selection over $\cF_r$]
\label{lem:decision_sel}
Under \cref{eq:params}, for $p\in\{0,1\}$ and every dataset $\cD$ with $\wh\mu_\cD(s_{1-p},\textit{move})>0$, where $\wh\mu_\cD$ is the empirical distribution of $(s,a)$ in $\cD$, the empirical loss restricted to the decision component satisfies
\[
\Lempd(h_p;h_{1-p})\ <\ \min\bigl\{\Lempd(h_{1-p};h_{1-p}),\ \Lempd(\Qstar;h_{1-p})\bigr\}.
\]
\end{lemma}

\begin{proof}
For $f,h$ write
\begin{equation}
\label{eq:Ld}
L_d(f;h)\ldef\sum_{(s,a)\in\cX_d}\wh\mu_\cD(s,a)\bigl(f(s,a)-(\cT h)(s,a)\bigr)^2
\end{equation}
for the empirical loss on the decision component. The transitions there are deterministic, thus the regression target of a sample there against $h$ is exactly $(\cT h)(s,a)$. Let $m\ldef\wh\mu_\cD(s_{1-p},\textit{move})>0$. By \cref{eq:cycle_identity}, $h_p$ differs from the target $\cT h_{1-p}$ only at the carrier cell by $\nu$, thus $L_d(h_p;h_{1-p})=m\nu^2$. In comparison, the competitors $\Qstar$ and $h_{1-p}$ differ from it by more than $\nu$ (by \cref{tab:h_vals}, \cref{eq:ids} and $H\ge4$),
\begin{align*}
(D-\nu)-h_{1-p}(s_{1-p},\textit{move})&=D-\nu+\tfrac\zeta2-\gamma^2\eta=\nu\bigl(\tfrac H2-\tfrac34\bigr)\ \ge\ \tfrac54\nu,\\
(D-\nu)-\Qstar(s_{1-p},\textit{move})&=D-\nu+\tfrac\zeta2=\nu\bigl(\tfrac H2-\tfrac12\bigr)\ \ge\ \tfrac32\nu .
\end{align*}
Keeping only the carrier cell, $L_d(h_{1-p};h_{1-p})\ge m(\tfrac54\nu)^2>m\nu^2$ and $L_d(\Qstar;h_{1-p})\ge m(\tfrac32\nu)^2>m\nu^2$.
\end{proof}

The proof of \cref{lem:decision}(ii) allows any $c_0<\tfrac{49}{192}$. We fix $c_0=\tfrac1{10}$ as it sets the scale of $\nu=\tfrac{\veps\Vmax}{c_0H^2}$, which is also used by the averaging instance (\cref{app:average}), whose cycle policy enters the trap one step later, losing $\gamma^2BH\ge\tfrac3{20}\nu H^2$ (\cref{lem:trap}). A constant common to both instances must satisfy $c_0\le\tfrac3{20}$.

The following lemma supports the footnote of \cref{sec:decision} and is not used elsewhere. It considers the alternative \textit{move} loop and shows that it can lose only $O(\nu H)$, compared to the $\Theta(\nu H^2)$ of the \textit{stay} loop.

\begin{lemma}[The move loop cannot carry the loss]
\label{lem:moveloop}
Let $j_0,j_1$ satisfy $j_p(e,\cdot)=0$ and $j_p=\cT j_{1-p}+E_p$ on $\cX_d$ with $\nrm{E_p}_\infty\le\nu$ for both $p$, and suppose \textit{move} is a greedy action of $j_p$ at $s_p$ for both $p$. Then $\zeta\le2(2-\gamma)\nu$, and the policy that plays \textit{move} at both $s_0$ and $s_1$ loses $\zeta H/2\le(2-\gamma)\nu H$.
\end{lemma}

\begin{proof}
Let $a_p\ldef j_p(s_p,\textit{move})=V_{j_p}(s_p)$. By \cref{eq:app_T} and $\nrm{E_p}_\infty\le\nu$, $a_p\le-\tfrac\zeta2+\gamma a_{1-p}+\nu$ for both $p$. Summing the two inequalities and rearranging with $1/(1-\gamma)=H$,
\[
a_0+a_1\ \le\ (2\nu-\zeta)H .
\]
Conversely, \textit{move} is greedy at $s_p$ and $(\cT j_{1-p})(s_p,\textit{exit})=0$, so $a_p\ge j_p(s_p,\textit{exit})=E_p(s_p,\textit{exit})\ge-\nu$. Hence $-2\nu\le(2\nu-\zeta)H$, and thus $\zeta\le2(2-\gamma)\nu$. All rewards are non-positive, thus $\Jstar=0$. Since the loop pays $\zeta/2$ at every step, it loses a discounted total of $\tfrac\zeta2\sum_{t\ge0}\gamma^t=\zeta H/2$, which is at most $(2-\gamma)\nu H$.
\end{proof}

\subsection{Properties of the Anchor}
\label{app:anchor}
The properties of the anchor used in \cref{sec:stochastic,sec:fqi_proof} are the following.

\begin{lemma}[Properties of the anchor]
\label{lem:anchor}
With $Z$ as in \cref{eq:lambda}:
\begin{enumerate}
\item[(i)] (\emph{Targets}) For every $f$ with $f(u_\pm,\cdot)=\pm bH$, the regression target of a sample $i\in\cI_x$ against $f$ is $\gamma bH\sigma_i$, with mean $0$ and variance $\gamma^2\Vmax^2/4$. The average target over $\cI_x$ is $\lambda$.
\item[(ii)] (\emph{Loss and coverage}) No admissible distribution places mass on the anchor. It therefore contributes neither to the loss of any policy nor to the concentrability coefficient of $\mu$.
\item[(iii)] (\emph{Deviation}) Conditionally on $n_x\ge1$, the $(\sigma_i)_{i\in\cI_x}$ are i.i.d.\ Rademacher, and there are absolute constants $c_1,c_2,c_3>0$ such that for all $0\le t\le c_3\sqrt{n_x}$,
\begin{equation}
\label{eq:rade}
c_1e^{-c_2t^2}\ \le\ \Pr\Bigl(Z\ge\frac{t}{\sqrt{n_x}}\ \Big|\ n_x\Bigr)\ \le\ e^{-t^2/2}.
\end{equation}
\end{enumerate}
\end{lemma}

\begin{proof}
(i) For $i\in\cI_x$ we have $r_i=0$ and $s'_i=u_{\sigma_i}$, so the regression target against $f$ and its average over $\cI_x$ are
\[
r_i+\gamma V_f(s'_i)=\gamma V_f(u_{\sigma_i})=\gamma bH\sigma_i,\qquad
\frac1{n_x}\sum_{i\in\cI_x}\gamma bH\sigma_i=\gamma bHZ=\lambda .
\]
Since $\E[\sigma_i]=0$ and $\sigma_i^2=1$, the target has mean $0$ and variance $\gamma^2b^2H^2=\gamma^2\Vmax^2/4$.

(ii) Let $d^\pi_t$ be the state-action distribution at time $t$ under a (possibly non-stationary) policy $\pi$ from $d_0$; these are the admissible distributions of \cref{assu:concentrability}. Since $d_0$ is supported on $\{s_0,s_1\}$ and every transition from there stays in $\{s_0,s_1,e\}$, $d^\pi_t(s,a)=0$ for all $t\ge0$ and $(s,a)\notin\cX_d$. Consequently, the anchor does not contribute to the value of any policy:
\[
J(\pi)=\sum_{t\ge0}\gamma^t\sum_{(s,a)\in\cX_d}d^\pi_t(s,a)\,R(s,a).
\]
Likewise, for every admissible $\omega$ the ratio $\omega(s,a)/\mu(s,a)$ vanishes at every anchor pair, so the supremum of $\max_{(s,a)}\omega(s,a)/\mu(s,a)$ over admissible $\omega$ is determined by $\mu$ on $\cX_d$ alone.

(iii) Next states are drawn independently given the state-action pairs, thus conditionally on $n_x=m\ge1$, the signs $(\sigma_i)_{i\in\cI_x}$ are i.i.d.\ Rademacher. Since $Z=S_m/m$, we have $\{Z\ge t/\sqrt m\}=\{S_m\ge t\sqrt m\}$, and \cref{lem:rade} gives \cref{eq:rade} with $c_1=\frac{1}{23}$, $c_2=2$ and $c_3=\tfrac12$.
\end{proof}

\subsection{The Cycle Class \texorpdfstring{$\cF_h$}{F-h}}
\label{app:closure}
Up until now, we have only been considering the functions in $\cF_r=\{h_0, h_1, \Qstar\}$. In this section, we derive the closure $\cF_h\supseteq\cF_r$ of the cycle functions under $\cT$ (\cref{eq:func_cr}).

On the anchor, any $f$ with $f(u_\pm,\cdot)=\pm bH$ satisfies
\begin{equation}
\label{eq:anchor_backup}
(\cT f)(u_\pm,\cdot)=\pm(b+\gamma bH)=\pm bH,\qquad (\cT f)(x,\cdot)=\gamma\bigl(\tfrac12bH-\tfrac12bH\bigr)=0 ,
\end{equation}
thus $\cT$ preserves the values at $u_\pm$ and returns $0$ at $x$. On the decision component, we first understand what repeated exact Bellman updates do to $h_p$. Define the sequence
\begin{equation}
\label{eq:app_wu}
w_0\ldef D,\qquad w_m\ldef\max\bigl\{\gamma w_{m-1}-\tfrac\nu2,\,0\bigr\}\quad(m\ge1).
\end{equation}
The unclipped recursion yields:
\[
w_m=\gamma^m w_0-\frac{\nu}{2}\sum_{i=0}^{m-1}\gamma^i=\gamma^m D -\frac{\nu}{2}\frac{1-\gamma^m}{1-\gamma}=2\gamma^m D-D=H\nu(\gamma^m-\frac{1}{2}).
\]
Since this is strictly decreasing and the clipped sequence stays at $0$ once it reaches it, we rewrite $w_m$ as
\begin{equation}
\label{eq:mstar}
    w_m=H\nu\max\bigl\{\gamma^m-\tfrac12,\,0\bigr\},\qquad\text{and}\qquad w_m>0\iff m<\mstar=\lceil\ln2/\ln(1/\gamma)\rceil .
\end{equation}
Therefore, $w_m=0$ for $m\ge\mstar$, and $\mstar=\Theta(H)$ since $1/\ln(1/\gamma)\approx (1-\gamma)^{-1}=H$; more precisely, $3\le\mstar\le H\ln2+1\le H$, since $\gamma\ge3/4$ and $\ln(1/\gamma)\ge1-\gamma$. Furthermore, extending the terminology of \cref{sec:decision}, let the following be the \emph{carrier} and \emph{trap} of $\cT^mh_p$:
\[
\kappa_m\ldef\begin{cases}s_{1-p},&m\text{ even},\\ s_p,&m\text{ odd},\end{cases}
\qquad\tau_m\ldef\text{the other decision state}.
\]
The roles swap at every step: $\kappa_m=\tau_{m-1}$ and $\tau_m=\kappa_{m-1}$.

\begin{lemma}[Closure structure]
\label{lem:closure}
For $1\le m\le\mstar$, $\cT^mh_p$ vanishes at every \textit{exit} pair and at $e$, and its remaining entries on $\cX_d$ are
\begin{equation}
\label{eq:app_closure}
\begin{aligned}
(\cT^mh_p)(\kappa_m,\textit{move})&=-\tfrac\zeta2+\gamma w_{m-1},& (\cT^mh_p)(\tau_m,\textit{stay})&=-\gamma B+\gamma w_{m-1},\\
(\cT^mh_p)(\kappa_m,\textit{stay})&=-\gamma B+\gamma^2\eta\,\ind\{m\le2\},& (\cT^mh_p)(\tau_m,\textit{move})&=-\tfrac\zeta2+\gamma^2\eta\,\ind\{m\le2\},
\end{aligned}
\end{equation}
with $V_{\cT^mh_p}(\kappa_m)=w_m$ and $V_{\cT^mh_p}(\tau_m)=\gamma\eta\,\ind\{m=1\}$. Consequently, on $\cX_d$:
\begin{enumerate}
\item[(i)]  ${\cT}^{\mstar} h_p\neq\Qstar$; $\cT^mh_p=\Qstar$ for all $m\ge\mstar+1$;
\item[(ii)] the $2\mstar+1$ functions $\Qstar$ and $\cT^mh_p$, for $p\in\{0,1\}$ and $1\le m\le\mstar$, are pairwise distinct.
\end{enumerate}
\end{lemma}

\begin{proof}
We first show by induction that, for $0\le m\le\mstar$,
\begin{equation}
\label{eq:closure_val}
    V_{\cT^mh_p}(\kappa_m)=w_m\qquad\text{and}\qquad V_{\cT^mh_p}(\tau_m)=\gamma\eta\,\ind\{m\le1\},
\end{equation}
and obtain \cref{eq:app_closure} along the way. The base case $m=0$ is \cref{lem:cycle}. Let $1\le m\le\mstar$ and assume \cref{eq:closure_val} at step $m-1$. Since $\kappa_{m-1}=\tau_m$ and $\tau_{m-1}=\kappa_m$, the hypothesis reads
\[
V_{\cT^{m-1}h_p}(\tau_m)=w_{m-1},\qquad V_{\cT^{m-1}h_p}(\kappa_m)=\gamma\eta\,\ind\{m\le2\},
\]
and substituting into \cref{eq:app_T} gives exactly \cref{eq:app_closure}. Taking the maximum over the three actions,
\begin{align*}
V_{\cT^mh_p}(\kappa_m)&=\max\bigl\{\gamma w_{m-1}-\tfrac\nu2,\ -\gamma B+\gamma^2\eta\,\ind\{m\le2\},\ 0\bigr\}=\max\bigl\{\gamma w_{m-1}-\tfrac\nu2,\,0\bigr\}=w_m,\\
V_{\cT^mh_p}(\tau_m)&=\max\bigl\{-\tfrac\nu2+\gamma^2\eta\,\ind\{m\le2\},\ \gamma(w_{m-1}-B),\ 0\bigr\}=\gamma\max\{w_{m-1}-B,\,0\}=\gamma\eta\,\ind\{m=1\}.
\end{align*}
The last equality holds as $m=1$ gives $\gamma(D-B)=\gamma\eta$, while for $m\ge2$, by monotonicity of $w$ and \cref{eq:ids},
\[
w_{m-1}-B\ \le\ w_1-B\ =\ -(1-\gamma)D-\tfrac\nu2+\eta\ =\ \eta-\nu\ <\ 0 .
\]
This is \cref{eq:closure_val} at step $m$. Finally, $\Qstar$ equals $-\tfrac\zeta2$ at every \textit{move} pair, $-\gamma B$ at every \textit{stay} pair and $0$ elsewhere on $\cX_d$, so $\cT^mh_p$ can differ from $\Qstar$ only at the four pairs of \cref{eq:app_closure}.

(i) Take $m=\mstar\ge3$. $\cT^{\mstar}h_p$ differs from $\Qstar$ exactly at $(\kappa_{\mstar},\textit{move})$ and $(\tau_{\mstar},\textit{stay})$, by $\gamma w_{\mstar-1}>0$. Both decision-state values of $\cT^{\mstar}h_p$ are $0$ by \cref{eq:closure_val}, thus \cref{eq:app_T} gives $\cT^{\mstar+1}h_p=\Qstar$; $\Qstar$ is a fixed point of $\cT$.

(ii) We show that $g=\cT^mh_p$, with $1\le m\le\mstar$, uniquely identifies the pair $(p,m)$ and differs from $\Qstar$. By \cref{eq:app_closure}, its two \textit{move} entries are
\[
g(\kappa_m,\textit{move})=-\tfrac\zeta2+\gamma w_{m-1},\qquad g(\tau_m,\textit{move})=-\tfrac\zeta2+\gamma^2\eta\,\ind\{m\le2\},
\]
and the first is strictly larger than the second. For $m\ge3$, $w_{m-1}>0$, which holds as $m-1<\mstar$; for $m\le2$,
\[
w_{m-1}\ \ge\ w_1=H\nu\bigl(\gamma-\tfrac12\bigr)\ \ge\ \nu\ >\ \tfrac\nu3\ \ge\ \tfrac{\nu}{4\gamma}=\gamma\eta .
\]
Therefore, $g\ne\Qstar$ as the two \textit{move} entries of $\Qstar$ are equal, and those of $g$ are not. Furthermore, $g$ identifies its carrier and $m$. The carrier $\kappa_m$ is the decision state with the larger \textit{move} entry, and that entry, $-\tfrac\zeta2+\gamma w_{m-1}$, determines $m$ as $w_0>w_1>\dots>w_{\mstar-1}$. Finally, the carrier and $m$ force $p$. By definition, $\kappa_m=s_{1-p}$ if $m$ is even and $\kappa_m=s_p$ if $m$ is odd. Hence distinct $(p,m)$ give  $2\mstar$ distinct functions, and none equals $\Qstar$.
\end{proof}

\subsection{The Ramp Functions and the Class \texorpdfstring{$\cF_c$}{F-c}}
\label{app:ramp_class}

The class $\cF_h$ does not let FQI enter the cycle from every initialization. Suppose FQI with $\cF_h$ is initialized at $\Qstar$. The regression target on the decision component is $\cT\Qstar=\Qstar$, thus $\Qstar$ fits it exactly. By \cref{tab:h_vals} and the values of $\Qstar$, a cycle function misses it by
\[
\sum_{(s,a)\in\cX_d}(h_p-\Qstar)^2=\bigl(D+\tfrac\nu2\bigr)^2+\gamma^2D^2+\tfrac{\nu^2}8=\Theta(\nu^2H^2).
\]
With mass $\tfrac1{18}$ on each cell, choosing $h_p$ costs $\Theta(\nu^2H^2)$ on the decision component, whereas the anchor term of \cref{eq:combined_loss} favors it over $\Qstar$ by at most $\wh\mu_x\nu(2\lambda-\nu)\le2\nu\lambda$. Hence, the regression leaves $\Qstar$ only if
\[
\lambda=\Omega(\nu H^2)=\Omega(\veps\Vmax),
\]
a factor $H^2$ above the anchor error of order $\nu$ that sustains the cycle. An anchor error of order $\veps\Vmax$ has probability $\exp(-\Omega(\veps^2n))$, with no horizon dependence, thus $\cF_h$ initialized at $\Qstar$ does not give an $H^4$ lower bound. With the MDP and the class held fixed, the only way to make $\lambda\approx\nu$ suffice on $\cF_h$ is to shrink the mass that $\mu$ places on the decision component by a factor $H^2$, which raises the concentrability coefficient to $C=\Omega(H^2)$. The class $\cF_c$ avoids both through the chain of ramp functions of \cref{sec:stochastic}, along which every step needs an anchor error of order $\nu$ only.

Recall the sequence $\wt w_k$ and the length $\kstar$ of the chain from \cref{eq:ramp_recursion}. We call the $\wt w_k$ \emph{levels}; $\wt w_k$ is the carrier entry of $g_k$ only for $1\le k\le\kstar-1$ (\cref{eq:app_ramp_g}); $g_0=\Qstar$ and the cycle function $g_{\kstar}$ are defined separately below. The levels satisfy
\begin{equation}
\label{eq:app_ramp_w_2}
    \wt w_k=\tfrac52H\nu(1-\gamma^k),\qquad \wt w_k-\wt w_{k-1}=\tfrac52\nu\gamma^{k-1},
\end{equation}
and $\wt w_k\ge D$ if and only if $\gamma^k\le\tfrac45$, thus
\[
\kstar=\min\{k\ge1:\wt w_k\ge D\}=\lceil\ln(5/4)/\ln(1/\gamma)\rceil\ \le\ H\ln(5/4)+1\ \le\ H.
\]
Let $\rho\ldef\tfrac52\nu\gamma^{\kstar-1}$ be the last, and smallest, increment. Since $\wt w_{\kstar-1}<D\le\wt w_{\kstar}$, consecutive levels are more than $2\nu$ apart, and $D$ sits in the last gap:
\begin{equation}
\label{eq:app_ramp_spacing}
2\nu<\rho\le\tfrac52\nu,\qquad \wt w_{j'}-\wt w_j\ \ge\ (j'-j)\rho\quad(0\le j<j'\le\kstar),\qquad \wt w_{\kstar-1}\ <\ D\ \le\ \wt w_{\kstar}\ <\ D+\rho.
\end{equation}
In analogy with the states $\kappa_m,\tau_m$ of $\cT^mh_p$, for $k\ge0$, let
\[
\wt\kappa_k\ldef\begin{cases}s_0,&k\text{ even},\\ s_1,&k\text{ odd},\end{cases}
\qquad\wt\tau_k\ldef\text{the other decision state}
\]
thus they swap each step $\wt\kappa_{k+1}=\wt\tau_k$. For $1\le k\le\kstar-1$, define $g_k$ by $g_k(x)=\nu$, $g_k(u_\pm)=\pm bH$, and on $\cX_d$:
\begin{equation}
\label{eq:app_ramp_g}
g_k(\wt\kappa_k,\textit{move})=\wt w_k,\qquad g_k(\wt\tau_k,\textit{stay})=-\gamma B+\gamma\wt w_{k-1},\qquad g_k=\Qstar\ \text{elsewhere on }\cX_d .
\end{equation}
Thus $\wt\kappa_k$ is the carrier of $g_k$. 
However, the state $\wt\tau_k$ is not a trap, since the \textit{stay} entry there is negative and the greedy action is \textit{exit}. Set $g_0\ldef\Qstar$ and let $g_{\kstar}$ be the cycle function with carrier $\wt\kappa_{\kstar}$. Let 
\begin{equation}
\label{eq:nu_funcs}
    \cN\ldef\{g_1,\dots,g_{\kstar-1},h_0,h_1\}
\end{equation}
be the functions with value $\nu$ at $x$. The class $\cF_c$ is the closure of $\cN$ under $\cT$,
\begin{equation}
\label{eq:app_Fi}
\cF_c=\{\cT^mg:\ g\in\cN,\ m\ge0\}\ \supseteq\ \cF_h .
\end{equation}
This is the class of \cref{eq:func_f}, since $g_{\kstar}\in\{h_0,h_1\}$. We call the members $\cT^mg$ with $m\ge1$ the \emph{Bellman iterates}; by \cref{eq:anchor_backup} they vanish at $x$, so they are the members of $\cF_c\setminus\cN$.

\begin{lemma}[Structure of $\cF_c$]
\label{lem:ramp_structure}
The class $\cF_c$ has the following structure:
\begin{enumerate}
\item[(i)] (\emph{Iterates}) For $1\le k\le\kstar-1$, $V_{g_k}(\wt\kappa_k)=\wt w_k$ and $V_{g_k}(\wt\tau_k)=0$. Hence, on $\cX_d$ and for $0\le k\le\kstar-1$,
\begin{equation}
\label{eq:app_ramp_target}
\cT g_k=\Qstar+\gamma\wt w_k\bigl(\ind\{(\wt\kappa_{k+1},\textit{move})\}+\ind\{(\wt\kappa_k,\textit{stay})\}\bigr),
\end{equation}
and consequently \cref{eq:ramp_identity} holds for $0\le k\le\kstar-2$.
\item[(ii)] (\emph{Bellman iterates}) $\cT^{\mstar+1}g=\Qstar$ for every $g\in\cN$, with $\mstar$ as in \cref{eq:mstar}. Consequently, $\cT^{\mstar}f=\Qstar$ for every $f\in\cF_c\setminus\cN$.
\item[(iii)] (\emph{Class}) $\abs{\cF_c}\le(\kstar+1)(\mstar+2)=O(H^2)$; $\cF_c$ satisfies \cref{assu:realizability,assu:completeness}; and every $f\in\cF_c$ has $f(u_\pm,\cdot)=\pm bH$ and $f(x,\cdot)=\nu\,\ind\{f\in\cN\}$.
\end{enumerate}
\end{lemma}

\begin{proof}
(i) Let $1\le k\le\kstar-1$. Taking the maximum over the three actions in \cref{eq:app_ramp_g},
\begin{align*}
V_{g_k}(\wt\kappa_k)&=\max\bigl\{\underbrace{\wt w_k}_{\textit{move}},\ \underbrace{-\gamma B}_{\textit{stay}},\ \underbrace{0}_{\textit{exit}}\bigr\}=\wt w_k,\\
V_{g_k}(\wt\tau_k)&=\max\bigl\{\underbrace{-\tfrac\nu2}_{\textit{move}},\ \underbrace{-\gamma B+\gamma\wt w_{k-1}}_{\textit{stay}},\ \underbrace{0}_{\textit{exit}}\bigr\}=0 .
\end{align*}
Substituting the two values into \cref{eq:app_T} gives \cref{eq:app_ramp_target}. For $k=0$, both values and $\wt w_0$ are $0$, and \cref{eq:app_ramp_target} reads $\cT\Qstar=\Qstar$. For $g_{k+1}$, let $0\le k\le\kstar-2$ and compare against the expressions in \cref{eq:app_ramp_g}. The two differ at exactly two places:
\begin{align*}
(\wt\kappa_{k+1},\textit{move}):&\quad \wt w_{k+1}-\bigl(-\tfrac\nu2+\gamma\wt w_k\bigr)=\tfrac52\nu+\tfrac\nu2=3\nu &&\text{by \cref{eq:ramp_recursion}},\\
x:&\quad \nu-0=\nu .
\end{align*}
At $(\wt\kappa_k,\textit{stay})$ both equal $-\gamma B+\gamma\wt w_k$, and everywhere else on $\cX_d$ both equal $\Qstar$.

(ii) For $g\in\{h_0,h_1\}$ this is \cref{lem:closure}. Let $g=g_k$ and let $h$ be the cycle function with the same carrier $\wt\kappa_k$. By (i) and \cref{lem:cycle}, the decision-state values of $g_k$ lie between those of $\Qstar$ and of $h\in\{h_0, h_1\}$:
\[
V_{\Qstar}=0\ \le\ V_{g_k}\ \le\ V_h\qquad\text{at }\wt\kappa_k\ (0\le\wt w_k<D)\ \text{ and at }\wt\tau_k\ (0\le0<\gamma\eta).
\]
By \cref{eq:app_T}, $\cT f$ on $\cX_d$ depends on $f$ only through $V_f(s_0),V_f(s_1)$ and is nondecreasing in both, so this ordering is preserved by every application of $\cT$:
\[
\Qstar=\cT^j\Qstar\ \le\ \cT^jg_k\ \le\ \cT^jh\qquad\text{on }\cX_d,\ \text{for all }j\ge1 .
\]
At $j=\mstar+1$ the right-hand side is $\Qstar$ by \cref{lem:closure}, hence $\cT^{\mstar+1}g_k=\Qstar$ on $\cX_d$, and similarly on the anchor by \cref{eq:anchor_backup}. $\cT^{\mstar}f=\Qstar$ follows since every $f\in\cF_c\setminus\cN$ is $\cT^jg$ for some $g\in\cN$ and $j\ge1$.

(iii) Each of the $\kstar+1$ members of $\cN$ contributes itself and, by (ii), at most $\mstar+1$ distinct iterates. Realizability holds as $\Qstar\in\cF_c$, and completeness by construction. The anchor values are those of the definitions for $\cN$ and those of \cref{eq:anchor_backup} for the iterates.
\end{proof}

\subsection{Properties of the Hard Instance}
\label{app:instance}

The properties of $(\fqiM,\mu,\cF_c)$ stated in \cref{sec:stochastic} are the following.

\begin{lemma}[Properties of the hard instance]
\label{lem:instance}
Under \cref{eq:params,eq:anchor_values,eq:fqi_mu,eq:func_f}, $\gamma\ge3/4$ and $\gamma H\nu\le2b$:
\begin{enumerate}
\item[(i)] (\emph{Representation}) $\cF_c$ contains $\Qstar$ and is closed under $\cT$, hence \cref{assu:realizability,assu:completeness} hold, and $\abs{\cF_c}=O(H^2)$. Every $f\in\cF_c$ has $f(u_\pm,\cdot)=\pm bH$, and $f(x,\cdot)=0$ unless $f$ is a cycle function or a ramp function $g_k$ with $k\ge1$, for which $f(x,\cdot)=\nu$.
\item[(ii)] (\emph{Concentrability}) $\mu$ satisfies \cref{assu:concentrability} with $C\le18$.
\item[(iii)] (\emph{Loss decomposition}) For every dataset with $n_x\ge1$ and every $f,h\in\cF_c$, the decomposition \cref{eq:combined_loss} holds with $K_\cD=\wh\mu_x\gamma^2b^2H^2(1-Z^2)$, which is independent of $f$ and $h$.
\end{enumerate}
\end{lemma}

\begin{proof}
(i) We also record the size of the smaller class $\cF_h$. By \cref{eq:anchor_backup}, starting from \cref{eq:anchor_values} and inducting on $m$, every $\cT^mh_p$ has value $\pm bH$ at $u_\pm$, and value $0$ at $x$ for $m\ge1$; this includes $\Qstar$. With \cref{lem:closure}(i), $\cT^mh_p=\Qstar$ on $\fqiM$ for $m\ge\mstar+1$. For the cardinality of $\cF_h$, $h_0$ and $h_1$ are its only members with value $\nu$ at $x$, and they differ from each other since $V_{h_0}(s_0)\neq V_{h_1}(s_0)$; the remaining members are the $2\mstar+1$ distinct functions of \cref{lem:closure}(ii). Hence $\abs{\cF_h}=2\mstar+3$, which is $\Theta(H)$. The claims about $\cF_c$ are \cref{lem:ramp_structure}(iii): $\abs{\cF_c}=O(H^2)$, every $f\in\cF_c$ has $f(u_\pm,\cdot)=\pm bH$, and $f(x,\cdot)=\nu$ exactly for $f\in\cN$, that is, for the cycle functions and the ramp functions $g_k$ with $1\le k\le\kstar-1$; $g_{\kstar}$ is a cycle function. Both classes contain $\Qstar=\cT^{\mstar+1}h_0$ and are closed under $\cT$ by construction, and the condition $\gamma H\nu\le2b$ places the rewards in $[-b,b]$ (\cref{sec:decision}), which gives \cref{assu:realizability,assu:completeness}.

(ii) By \cref{lem:anchor}(ii), every admissible distribution is supported on $\cX_d$, where $\mu=\tfrac1{18}$, so $C\le18$.

(iii) Split the empirical loss by the state of the sample. For anchor samples, by (i) and \cref{lem:anchor}(i) the target against any $h\in\cF_c$ is $y_i=\gamma bH\sigma_i$, with mean $\lambda$ over $\cI_x$, and the bias--variance identity gives
\[
\frac1n\sum_{i\in\cI_x}(f(x)-y_i)^2=\wh\mu_x(f(x)-\lambda)^2+\frac1n\sum_{i\in\cI_x}(y_i-\lambda)^2,\qquad\frac1{n_x}\sum_{i\in\cI_x}(y_i-\lambda)^2=\gamma^2b^2H^2(1-Z^2),
\]
using $y_i^2=\gamma^2b^2H^2$ and $\lambda=\gamma bHZ$. This is the first term of \cref{eq:combined_loss} and the constant $K_\cD$. There are no samples at $u_\pm$, where $\mu$ has no mass. For decision samples, the transitions are deterministic, thus $y_i=(\cT h)(s_i,a_i)$, which gives the sum $L_d(f;h)$ of \cref{eq:Ld}.
\end{proof}

The proof of (iii) uses only that every candidate equals $\pm bH$ at $u_\pm$ and that the transitions outside the anchor are deterministic. The decomposition \cref{eq:combined_loss} therefore holds verbatim in the setting of \cref{lem:selection}(ii), with $\cX$ in place of $\cX_d$.

\section{Regression Steps on the Hard Instance}
\label{app:ramp}

This section identifies, for a fixed dataset, which function each regression step of FQI selects. \cref{app:lem_selection} treats the two cases that do not involve the ramp functions: the cycle over $\cF_h$, and exact updates when the anchor error is small. \cref{app:ramp_loss,app:ramp_steps} treat the regression steps over $\cF_c$ on the cycle event.

We use three events on the empirical masses. With $\mu_\pm\ldef(1\pm\tfrac1{20})/18$, the event $\cG$ of \cref{sec:fqi_proof} reads
\begin{equation}
\label{eq:app_ramp_events}
\cG=\bigl\{\wh\mu_x\ge\tfrac25\bigr\}\cap\bigl\{\mu_-\le\wh\mu_\cD(s,a)\le\mu_+\ \text{for all }(s,a)\in\cX_d\bigr\},
\end{equation}
so that $\cE_n=\{\lambda\ge5\nu\}\cap\cG$. The weaker event
\[
\cG_h\ldef\bigl\{\wh\mu_x\ge\tfrac25\bigr\}\cap\bigl\{\tfrac1{36}\le\wh\mu_\cD(s_p,\textit{move})\le\tfrac1{12},\ p\in\{0,1\}\bigr\}\ \supseteq\ \cG
\]
controls only the anchor and the two carrier cells; the inclusion holds as $[\mu_-,\mu_+]\subseteq[\tfrac1{36},\tfrac1{12}]$. Finally, for a set $\cX$ of state-action pairs, $\cG'(\cX)\ldef\{n_x\ge1\}\cap\{\wh\mu_\cD(s,a)>0\ \forall(s,a)\in\cX\}$ is the event that the anchor and every cell of $\cX$ are sampled, and $\cG'\ldef\cG'(\cX_d)$.

\subsection{The Cycle over \texorpdfstring{$\cF_h$}{F-h} and Exact Updates}
\label{app:lem_selection}

The following lemma is deterministic: for a fixed dataset, it identifies which function a regression step selects, as a function of the anchor error $\lambda$.

\begin{lemma}[Selection]
\label{lem:selection}
\begin{enumerate}
\item[(i)] (\emph{Cycle}) Under the hypotheses of \cref{lem:instance}, on $\{\lambda\ge\nu\}\cap\cG_h$, for both $p\in\{0,1\}$, $h_p$ is the unique minimizer of $\Lempd(\cdot\,;h_{1-p})$ over $\cF_h$.
\item[(ii)] (\emph{Descent}) Let $M$ be any MDP that contains the anchor $\{x,u_+,u_-\}$ with the dynamics of \cref{sec:stochastic} and whose remaining state-action pairs $\cX$ have deterministic transitions, and let $\cF'$ be a finite class closed under $\cT$ with $f(u_\pm,\cdot)=\pm bH$ and $f(x,\cdot)\in\{0,\nu\}$ for every $f\in\cF'$. On $\{\lambda<\nu/2\}\cap\cG'(\cX)$, for every $f\in\cF'$, $\cT f$ is the unique minimizer of $\Lempd(\cdot\,;f)$ over $\cF'$. By \cref{lem:instance}(i), this applies to $(\fqiM,\cF_c,\cX_d)$ and to $(\fqiM,\cF_h,\cX_d)$, on $\{\lambda<\nu/2\}\cap\cG'$.
\end{enumerate}
\end{lemma}

Case (i) is the comparison of \cref{eq:loss_comparison}, with the empirical masses controlled on $\cG_h$; its proof is reused over $\cF_c$ (\cref{lem:ramp_steps}) and on the instance of \cref{app:average}. Case (ii) uses nothing specific to $\fqiM$: the candidates with value $\nu$ at $x$ lose at the anchor to every candidate with value $0$ at $x$, and among those $\cT f$ alone has zero loss on $\cX$, uniquely so when every cell of $\cX$ is sampled. The general form is used for the matching upper bound on the instance (\cref{app:selection}) and for the averaging instance (\cref{app:average}). Since every iteration regresses on the same $\cD$, whichever case applies does so at every iteration.

By \cref{eq:combined_loss}, $K_\cD$ in the empirical loss cancels in every comparison between two candidates, and the anchor term is affected only by the value of its candidates at $x$, which is $\nu$ or $0$. The advantage at the anchor of a candidate with value $\nu$ over one with $0$ is
\begin{equation}
\label{eq:anchor_adv}
\wh\mu_x\lambda^2-\wh\mu_x(\nu-\lambda)^2\ =\ \wh\mu_x\,\nu\,(2\lambda-\nu),
\end{equation}
which is $\ge\wh\mu_x\nu^2$ when $\lambda\ge\nu$ and is negative when $\lambda<\nu/2$ and $n_x\ge1$. These are the two regimes of the lemma.

\begin{proof}[Proof of \cref{lem:selection}]
(i) Fix $p$ and a dataset in $\{\lambda\ge\nu\}\cap\cG_h$, and let $g\in\cF_h\setminus\{h_p\}$. By \cref{eq:cycle_identity}, on $\cG_h$,
\[
L_d(h_p;h_{1-p})=\wh\mu_\cD(s_{1-p},\textit{move})\,\nu^2\ \le\ \tfrac1{12}\nu^2.
\]
If $g=h_{1-p}$, both functions have value $\nu$ at $x$, the anchor terms cancel, and $L_d(h_p;h_{1-p})<L_d(h_{1-p};h_{1-p})$ by \cref{lem:decision_sel}. Otherwise, $g(x)=0$ by \cref{lem:instance}(i), and by \cref{eq:anchor_adv}, $\wh\mu_x\ge\tfrac25$ and $L_d(g;h_{1-p})\ge0$,
\[
\Lempd(g;h_{1-p})-\Lempd(h_p;h_{1-p})\ \ge\ \wh\mu_x\nu(2\lambda-\nu)-L_d(h_p;h_{1-p})\ \ge\ \tfrac25\nu^2-\tfrac1{12}\nu^2\ >\ 0 .
\]
Thus $h_p$ is the unique minimizer of $\Lempd(\cdot\,;h_{1-p})$ over $\cF_h$.

(ii) Fix a dataset in $\{\lambda<\nu/2\}\cap\cG'(\cX)$ and $f\in\cF'$. For $g\in\cF'$, let
\[
L_\cX(g;f)\ldef\sum_{(s,a)\in\cX}\wh\mu_\cD(s,a)\bigl(g(s,a)-(\cT f)(s,a)\bigr)^2
\]
be the sum over $\cX$ in \cref{eq:combined_loss}. The candidate $\cT f\in\cF'$ has $L_\cX(\cT f;f)=0$ and $(\cT f)(x)=0$ by \cref{eq:anchor_backup}. Let $g\in\cF'\setminus\{\cT f\}$. If $g(x)=\nu$, then $g$ loses to $\cT f$ at the anchor by $\wh\mu_x\nu(2\lambda-\nu)<0$ by \cref{eq:anchor_adv}, while $L_\cX(g;f)\ge0$. If $g(x)=0$, then $g$ has the same anchor term as $\cT f$ and agrees with it at $u_\pm$, so it differs from $\cT f$ at some cell of $\cX$; that cell is sampled on $\cG'(\cX)$, so $L_\cX(g;f)>0$. In both cases $\Lempd(g;f)>\Lempd(\cT f;f)$.
\end{proof}

\subsection{Reducing a Regression Step to Distances}
\label{app:ramp_loss}

By \cref{lem:instance}(iii), the loss decomposition \cref{eq:combined_loss} and the anchor advantage \cref{eq:anchor_adv} hold on $\cF_c$. On $\cF_h$ it sufficed to control the two carrier cells: the winner $h_p$ misses its target at one cell, and every competitor but $h_{1-p}$ is beaten at the anchor. Here $\kstar+1$ candidates share the anchor value and must be separated on the decision component, where they miss the target at different cells.

Write $\nrm{g}^2_{\cX_d}\ldef\sum_{(s,a)\in\cX_d}g(s,a)^2$. On $\cG$, the decision loss $L_d(g;f)$ of \cref{eq:Ld} lies between $\mu_-\nrm{g-\cT f}^2_{\cX_d}$ and $\mu_+\nrm{g-\cT f}^2_{\cX_d}$. Fix a dataset in $\cE_n$, a current iterate $f\in\cF_c$ and a candidate $q\in\cN$. Two inequalities make $q$ the unique minimizer of $\Lempd(\cdot\,;f)$ over $\cF_c$:
\begin{itemize}
\item Against the rest of $\cN$, the anchor terms are equal, thus $q$ beats $g\in\cN$ when
\begin{equation}
\label{eq:app_ramp_criterion}
\mu_-\nrm{g-\cT f}^2_{\cX_d}>\mu_+\nrm{q-\cT f}^2_{\cX_d},\qquad \text{thus}\qquad \nrm{q-\cT f}^2_{\cX_d}\ < \ \tfrac{19}{21}\,\nrm{g-\cT f}^2_{\cX_d}.
\end{equation}
\item Against the Bellman iterates, by \cref{eq:anchor_adv} with $\lambda\ge5\nu$ and $\wh\mu_x\ge\tfrac25$, $q$ has an anchor advantage of at least $\tfrac25\cdot9\nu^2=\tfrac{18}5\nu^2$ over candidates with value $0$ at $x$. It beats all of them when
\begin{equation}
\label{eq:app_ramp_anchor}
\mu_+\nrm{q-\cT f}^2_{\cX_d}<\tfrac{18}5\nu^2,\qquad \text{thus}\qquad \nrm{q-\cT f}^2_{\cX_d}\ <\ \tfrac{432}{7}\,\nu^2 .
\end{equation}
\end{itemize}
Both tests involve only squared distances to the target. Such distances are unchanged when $\Qstar$ is subtracted from both, which removes the reward offsets $-\tfrac\nu2$ and $-\gamma B$, thus \cref{tab:ramp_vals} lists $g-\Qstar$. This difference vanishes on $\cX_d$ except at the \textit{move} and \textit{stay} cells of $s_0,s_1$, for every member of $\cN$ and every target that arises. In each row, $c$ and $c'$ are the two decision states, with $c$ as specified after the table.
\begin{table}[ht]
\centering
\begin{tabular}{l|c|c|c}
 & $(c,\textit{move})$ & $(c',\textit{stay})$ & $(c,\textit{stay}),\ (c',\textit{move})$ \\[2pt]
\hline
$\text{ramp function }g_j$& $\widetilde w_j+\tfrac\nu2$& $\widetilde w_j-\tfrac52\nu$& $0$ \\[4pt]
$\text{cycle function }h_p$& $D+\tfrac\nu2$& $D-\tfrac\nu2$& $\tfrac\nu4$ \\[4pt]
$\text{target }\mathcal T g_k$& $\widetilde w_{k+1}-\tfrac52\nu$& $\widetilde w_{k+1}-\tfrac52\nu$& $0$ \\[4pt]
$\text{target }\mathcal T h_{1-p}$& $D-\tfrac\nu2$& $D-\tfrac\nu2$& $\tfrac\nu4$
\end{tabular}
\caption{The difference $g-\Qstar$ for $g\in\cN$ and of their Bellman updates, at the \textit{move} and \textit{stay} cells of $\{c,c'\}$.}
\label{tab:ramp_vals}
\end{table}

For a member of $\cN$, $c$ is its carrier. For a target, $c$ is the carrier of its intended successor ($g_{k+1}$ for $\cT g_k$, and $h_p$ for $\cT h_{1-p}$), thus a target and its successor always occupy the same cells. The first two rows are \cref{eq:app_ramp_g} and \cref{tab:h_vals}, using $\gamma\wt w_{j-1}=\wt w_j-\tfrac52\nu$, $\gamma D=D-\tfrac\nu2$ and $\gamma^2\eta=\tfrac\nu4$; the last two are \cref{eq:app_ramp_target} and \cref{eq:cycle_identity}. Write $(g^{(1)},g^{(2)},g^{(3)})$ for the three entries of the row of $g$. For a candidate $g$ and a target $t$,
\begin{equation}
\label{eq:app_dist}
\nrm{g-t}^2_{\cX_d}=
\begin{cases}
(g^{(1)}-t^{(1)})^2+(g^{(2)}-t^{(2)})^2+2(g^{(3)}-t^{(3)})^2,&\text{if $g$ and $t$ have the same $c$,}\\[2pt]
(g^{(1)}-t^{(3)})^2+(g^{(2)}-t^{(3)})^2+(g^{(3)}-t^{(1)})^2+(g^{(3)}-t^{(2)})^2,&\text{if they have different $c$.}
\end{cases}
\end{equation}

\begin{lemma}[Candidates with the wrong carrier are far]
\label{lem:ramp_distances}
Let $1\le k\le\kstar-1$, and let $g\in\cN$ have carrier other than $\wt\kappa_{k+1}$. Then $\nrm{g-\cT g_k}^2_{\cX_d}>16\nu^2$.
\end{lemma}

\begin{proof}
By \cref{tab:ramp_vals}, the row of the target is $(\gamma\wt w_k,\ \gamma\wt w_k,\ 0)$, since $\wt w_{k+1}-\tfrac52\nu=\gamma\wt w_k$. We use two bounds:
\[
\gamma\wt w_k\ \ge\ \gamma\wt w_1=\tfrac52\gamma\nu\ \ge\ \tfrac{15}8\nu,\qquad D\ >\ \wt w_{\kstar-1}\ \ge\ \wt w_1=\tfrac52\nu,
\]
the second holds since $\kstar\ge2$. Since $g$ and the target have different $c$, the second case of \cref{eq:app_dist} applies. If $g=g_j$ is a ramp function, its row is $(\wt w_j+\tfrac\nu2,\ \wt w_j-\tfrac52\nu,\ 0)$ with $\wt w_j\ge\tfrac52\nu$, so
\[
\nrm{g_j-\cT g_k}^2_{\cX_d}=\bigl(\wt w_j+\tfrac\nu2\bigr)^2+\bigl(\wt w_j-\tfrac52\nu\bigr)^2+2\bigl(\gamma\wt w_k\bigr)^2\ \ge\ (3\nu)^2+0+2\bigl(\tfrac{15}8\nu\bigr)^2\ >\ 16\nu^2 .
\]
If $g$ is a cycle function, its row is $(D+\tfrac\nu2,\ D-\tfrac\nu2,\ \tfrac\nu4)$, so
\[
\nrm{g-\cT g_k}^2_{\cX_d}=\bigl(D+\tfrac\nu2\bigr)^2+\bigl(D-\tfrac\nu2\bigr)^2+2\bigl(\gamma\wt w_k-\tfrac\nu4\bigr)^2\ >\ (3\nu)^2+(2\nu)^2+2\bigl(\tfrac{13}8\nu\bigr)^2\ >\ 16\nu^2 .\qedhere
\]
\end{proof}

\subsection{Regression Steps over \texorpdfstring{$\cF_c$}{F-c}}
\label{app:ramp_steps}

\begin{lemma}[Regression steps on $\cF_c$]
\label{lem:ramp_steps}
On $\cE_n$:
\begin{enumerate}
\item[(i)] (\emph{Cycle function}) For $p\in\{0,1\}$, $h_p$ is the unique minimizer of $\Lempd(\cdot\,;h_{1-p})$ over $\cF_c$.
\item[(ii)] (\emph{Ramp function}) For $1\le k\le\kstar-1$, $g_{k+1}$ is the unique minimizer of $\Lempd(\cdot\,;g_k)$ over $\cF_c$.
\item[(iii)] (\emph{Bellman iterate}) For $f\in\cF_c\setminus\cN$, every $\argmin\Lempd(\cdot\,;f)$ over $\cF_c$ lies in $\cN\cup\{\cT f\}$, and in $\cN$ if $f=\Qstar$.
\end{enumerate}
\end{lemma}

\begin{proof}
(i) On $\cE_n$ we have $\lambda\ge\nu$, and $\cG\subseteq\cG_h$. The proof of \cref{lem:selection}(i) therefore applies to every competitor it covers: $h_p$ beats $h_{1-p}$ by \cref{lem:decision_sel}, and it beats every Bellman iterate of $\cF_c$, since they vanish at $x$ (\cref{lem:ramp_structure}(iii)). The only new competitors are the ramp functions, which share the anchor value of $h_p$. We know $\nrm{h_p-\cT h_{1-p}}^2_{\cX_d}=\nu^2$ by \cref{eq:cycle_identity}. For ramp functions, by \cref{tab:ramp_vals}, the target has row $(D-\tfrac\nu2,\ D-\tfrac\nu2,\ \tfrac\nu4)$ and $g_j$ has row $(\wt w_j+\tfrac\nu2,\ \wt w_j-\tfrac52\nu,\ 0)$, with $\tfrac52\nu\le\wt w_j<D$. If $g_j$ has the same $c$ as the target, the second entries differ by $D-\wt w_j+2\nu>2\nu$. If it has a different $c$, its first entry differs from the entry of the target at the same cell by $\wt w_j+\tfrac\nu4>2\nu$. In both cases \cref{eq:app_dist} gives a squared distance above $4\nu^2>\nu^2$.

(ii) By \cref{eq:app_ramp_anchor}, the successor is the unique minimizer if its squared distance to the target is below $\tfrac{432}7\nu^2$, which beats the Bellman iterates at the anchor, and every other member of $\cN$ is more than $\tfrac{21}{19}$ times as far, which beats those with the same anchor value (\cref{eq:app_ramp_criterion}). The target $\cT g_k$ has $c=\wt\kappa_{k+1}$ and row $(\wt w_{k+1}-\tfrac52\nu,\ \wt w_{k+1}-\tfrac52\nu,\ 0)$ in \cref{tab:ramp_vals}.

The successor has the same $c$. If $k\le\kstar-2$, it is $g_{k+1}$, whose row differs from the target's by $(3\nu,0,0)$, so its squared distance is $9\nu^2$. If $k=\kstar-1$, it is the cycle function $g_{\kstar}$, whose row differs by $(D-\wt w_{\kstar}+3\nu,\ D-\wt w_{\kstar}+2\nu,\ \tfrac\nu4)$; as $-\tfrac52\nu<D-\wt w_{\kstar}\le0$ by \cref{eq:app_ramp_spacing},
\begin{equation}
\label{eq:app_ramp_landing}
\nrm{g_{\kstar}-\cT g_{\kstar-1}}^2_{\cX_d}\ \le\ (3\nu)^2+(2\nu)^2+2\bigl(\tfrac\nu4\bigr)^2=\tfrac{105}8\nu^2 .
\end{equation}
Both are below $\tfrac{432}7\nu^2$. It remains to show that \cref{eq:app_ramp_criterion} is also satisfied.
\begin{itemize}
\item A ramp function $g_j$ with the same $c$ has $\abs{j-(k+1)}\ge2$, so its second entry differs from the target's by $\abs{\wt w_j-\wt w_{k+1}}\ge2\rho>4\nu$ (\cref{eq:app_ramp_spacing}), thus having a squared distance $>16\nu^2$.
\item The cycle function with the same $c$ competes only if $k\le\kstar-2$. Then $\wt w_{k+1}<D$, so its first two entries differ from the target's by more than $3\nu$ and $2\nu$, having a squared distance $>13\nu^2$.
\item A member with a different $c$ is at squared distance above $16\nu^2$ by \cref{lem:ramp_distances}.
\end{itemize}
Thus every competitor is more than $\tfrac{21}{19}$ times as far from the target as the successor: beyond $13\nu^2>\tfrac{21}{19}\cdot9\nu^2$ when $k\le\kstar-2$, and beyond $16\nu^2>\tfrac{21}{19}\cdot\tfrac{105}8\nu^2$ when $k=\kstar-1$, where the cycle function with the same $c$ is the successor. 

(iii) Among the candidates that vanish at $x$, $\cT f$ is strictly the best. Such candidates all have the same anchor term, $\cT f$ has 0 loss on $\cX_d$, and any other differs from it at some decision component state-action pair, which has mass at least $\mu_->0$ on $\cG$. Hence, every minimizer is either $\cT f$ or a member of $\cN$. 

For $f=\Qstar$, a member of $\cN$ always wins. The target is $\cT\Qstar=\Qstar$, so by \cref{eq:app_ramp_anchor} it suffices to show $\nrm{g_1-\Qstar}^2_{\cX_d}<\tfrac{432}7\nu^2$. By \cref{tab:ramp_vals}, if $\kstar\ge2$, $g_1$ is a ramp function with row $(3\nu,0,0)$, at squared distance $9\nu^2$; if $\kstar=1$, $g_1$ is a cycle function with row $(D+\tfrac\nu2,\ D-\tfrac\nu2,\ \tfrac\nu4)$ and $D\le\wt w_1=\tfrac52\nu$, at squared distance at most $9\nu^2+4\nu^2+\tfrac{\nu^2}8=\tfrac{105}8\nu^2$. In both cases, $g_1$ beats $\Qstar$, thus every minimizer lies in $\cN$.
\end{proof}

\section{Proof of \texorpdfstring{\cref{thm:fqi}}{Theorem \ref{thm:fqi}}}
\label{app:fqi_proof}

This section proves \cref{lem:fqi_cycle,thm:fqi}. \cref{app:lem_tails} bounds the probability of an anchor error of a given size, \cref{app:ramp_proof} gives the two proofs, and \cref{app:selection} gives a matching upper bound on the instance. \cref{app:approx_erm,app:admissible} extend the lower bound to approximate minimization from a cycle initialization and to admissible data.

\subsection{Tails of the Anchor Error}
\label{app:lem_tails}

The following lemma is probabilistic: it bounds how often $n$ samples produce an anchor error of each size.

\begin{lemma}[Tails of the anchor error]
\label{lem:tails}
Let $\gamma\ge3/4$ and $\beta\ge1$. There are absolute constants $c>0$ and $n_0\in\mathbb N$ such that for $\nu\le c\Vmax/\beta$,
\begin{align*}
\Pr&\bigl(\lambda\ge\beta\nu\ \big|\ (s_i,a_i)_{i\le n}\bigr)\ \ge\ \exp\bigl(-O(1+\beta^2\nu^2n/\Vmax^2)\bigr)\ \text{ on }\{n_x\ge1\},\\
\Pr&\bigl(\lambda\ge\nu/2\bigr)\ \le\ \exp\bigl(-\Omega(\nu^2n/\Vmax^2)\bigr),
\end{align*}
and, for $n\ge n_0$, $\Pr(\cG^c)\le\tfrac12$ and $\Pr(\cG'^{\,c})\le e^{-\Omega(n)}$. In particular, with $\beta=5$ and $n\ge n_0$, $\Pr(\cE_n)\ge\exp\bigl(-O(1+\nu^2n/\Vmax^2)\bigr)$, which is \cref{eq:cycle_prob}.
\end{lemma}

As in \cref{sec:fqi_proof}, the thresholds $\lambda\ge\beta\nu$ and $\lambda\ge\nu/2$ are $\Theta(\beta\nu\sqrt n/\Vmax)$ and $\Theta(\nu\sqrt n/\Vmax)$ standard deviations of $Z$, and \cref{eq:rade} with these values of $t$, within its range for $\nu\le c\Vmax/\beta$, gives the two bounds. The lower bound is a reverse Chernoff bound for the binomial \citep[cf.][]{klein2015}, which we prove in the form we need as \cref{lem:rade}; integrated over $\cG$, it gives the bound on $\cE_n$, and its constant is the $O(1)$ in the exponent. The upper bound and the bounds on $\cG,\cG'$ are Hoeffding's inequality. The threshold $\beta$ is left free as the cycle event needs an anchor error of $5\nu$, while the averaging instance (\cref{app:average}) needs $\nu$.

We prove the lemma with $c=\tfrac3{16}$, $n_0=2.4\times10^5$, and the explicit bounds
\begin{align}
\label{eq:tails_explicit_low}
    \Pr\bigl(\lambda\ge\beta\nu\mid(s_i,a_i)_{i\le n}\bigr)\ &\ge\ c_1e^{-15\beta^2\nu^2n/\Vmax^2},\quad
\Pr(\cE_n)\ \ge\ \tfrac{c_1}2e^{-375\nu^2n/\Vmax^2},\\
\Pr(\lambda\ge\nu/2)\ &\le\ e^{-\nu^2n/(8\Vmax^2)},
\label{eq:tails_explicit_high}
\end{align}
where $c_1=\tfrac1{23}$ is the constant in \cref{lem:rade}. The first bound holds on $\{n_x\ge1\}$, the second for $\nu\le\tfrac3{80}\Vmax$ and $n\ge n_0$, and the last for every $n\ge1$.

\begin{proof}[Proof of \cref{lem:tails}]
$\wh\mu_x$ and $\wh\mu_\cD(s,a)$, $(s,a)\in\cX_d$, are averages of $n$ i.i.d.\ indicators with means $\tfrac12$ and $\tfrac1{18}$ by \cref{eq:fqi_mu}. The thresholds of $\cG$ deviate from these means by $\tfrac1{10}$ and $\tfrac1{360}$. By \cref{lem:hoeffding} and a union bound over the anchor and the nine cells of $\cX_d$,
\[
\Pr(\cG^c)\ \le\ e^{-n/50}+18e^{-n/64800}\ \le\ \tfrac12\qquad\text{for }n\ge n_0=2.4\times10^5 .
\]
For $\cG'$, the anchor is unsampled with probability $2^{-n}$ and each element of $\cX_d$ with probability $(\tfrac{17}{18})^n\le e^{-n/18}$, thus $\Pr(\cG'^{\,c})\le10e^{-n/18}$.

Condition on $(s_i,a_i)_{i\le n}$ with $n_x\ge1$, since $\lambda\propto Z$ by \cref{eq:lambda}, 
\[
\{\lambda\ge\beta\nu\}=\Bigl\{Z\ge\frac{t}{\sqrt{n_x}}\Bigr\}\qquad\text{with}\qquad t\ldef\frac{2\beta\nu\sqrt{n_x}}{\gamma\Vmax}.
\]
The lower bound of \cref{eq:rade} requires $t\le\tfrac12\sqrt{n_x}$,  which holds for $\nu\le\tfrac3{16}\Vmax/\beta$ as $\gamma\ge\tfrac34$. It gives
\[
\Pr\bigl(\lambda\ge\beta\nu\mid(s_i,a_i)_{i\le n}\bigr)\ \ge\ c_1e^{-2t^2}=c_1\exp\Bigl(-\frac{8\beta^2\nu^2n_x}{\gamma^2\Vmax^2}\Bigr)\ \ge\ c_1e^{-15\beta^2\nu^2n/\Vmax^2},
\]
using $n_x\le n$ and $8/\gamma^2\le\tfrac{128}9<15$.
For $\cE_n=\{\lambda\ge5\nu\}\cap\cG$, take $\beta=5$, $\nu\le\tfrac3{80}\Vmax$ and $n\ge n_0$. The event $\cG$ is determined by $(s_i,a_i)_{i\le n}$ and implies $n_x\ge1$, so the conditional bound applies on $\cG$, then
\[
\Pr(\cE_n)=\E\bigl[\mathbf 1_{\cG}\,\Pr(\lambda\ge5\nu\mid(s_i,a_i)_{i\le n})\bigr]\ \ge\ c_1e^{-375\nu^2n/\Vmax^2}\,\Pr(\cG)\ \ge\ \tfrac{c_1}{2}\,e^{-375\nu^2n/\Vmax^2}.
\]

Finally, $\{\lambda\ge\nu/2\}=\{Z\ge z\}$ with $z\ldef\nu/(\gamma\Vmax)\in(0,\tfrac14]$. The upper bound of \cref{eq:rade} with $t=z\sqrt{n_x}$ gives $\Pr(Z\ge z\mid n_x)\le e^{-n_xz^2/2}$, also when $n_x=0$, where $Z=0$. Since $n_x\sim\mathrm{Bin}(n,\tfrac12)$, taking expectations,
\[
\Pr(\lambda\ge\nu/2)\ \le\ \E\bigl[e^{-n_xz^2/2}\bigr]=\Bigl(\frac{1+e^{-z^2/2}}{2}\Bigr)^n\ \le\ e^{-nz^2/8}\ \le\ e^{-\nu^2n/(8\Vmax^2)} .
\]
The equality is the moment generating function of the binomial; the next step uses $\tfrac12(1+e^{-u})\le1-\tfrac u4\le e^{-u/4}$ for $u\in[0,1]$ with $u=z^2/2$; and the last uses $z\ge\nu/\Vmax$.
\end{proof}

\subsection{\texorpdfstring{Proofs of \cref{lem:fqi_cycle,thm:fqi}}{Proofs of the Cycle Lemma and the Lower Bound}}
\label{app:ramp_proof}

The constants of \cref{thm:fqi} are $\veps_0=\tfrac1{20}$, $\delta_0=c_1^2/4$, $n_0=2.4\times10^5$ and $c=\tfrac1{75000}$, where $c_1=\tfrac1{23}$ is the constant of \cref{lem:rade}. With $\nu=\veps\Vmax/(c_0H^2)=10\veps\Vmax/H^2$ as in \cref{eq:nu_scale}, we have $\nu^2/\Vmax^2=100\veps^2/H^4$, and \cref{eq:tails_explicit_low,eq:tails_explicit_high} become
\begin{equation}
\label{eq:tails_eps}
\Pr(\cE_n)\ \ge\ \tfrac{c_1}2e^{-37500\,\veps^2n/H^4}\quad(n\ge n_0),\qquad \Pr(\lambda\ge\nu/2)\ \le\ e^{-25\veps^2n/(2H^4)} .
\end{equation}
For $\veps\le\veps_0$, the reward-range condition $\gamma H\nu\le2b$ of \cref{lem:instance} reads $10\gamma\veps\le1$, and the condition $\nu\le\tfrac3{80}\Vmax$ reads $10\veps/H^2\le\tfrac3{80}$; both hold.

\begin{proof}[Proof of \cref{lem:fqi_cycle}]
Every iteration regresses on the same dataset, so on $\cE_n$ \cref{lem:ramp_steps} applies at every iteration.

(i) This is \cref{lem:ramp_steps}(i). Hence, from a cycle function, the iterates alternate between $h_0$ and $h_1$.

(ii) We bound the number of steps for every choice of the empirical minimizers. From a ramp function $g_k$ with $k\ge1$, the minimizers are unique and the iterates climb $g_k\to g_{k+1}\to\dots\to g_{\kstar}\in\{h_0,h_1\}$ (\cref{lem:ramp_steps}(ii)), reaching the cycle in at most $\kstar-1$ steps. From a Bellman iterate $f\in\cF_c\setminus\cN$, each step is either an exact Bellman update or enters $\cN$ (\cref{lem:ramp_steps}(iii)); after at most $\mstar$ exact updates the iterate is $\Qstar$ (\cref{lem:ramp_structure}(ii)), and the step from $\Qstar$ enters $\cN$. The longest route is therefore $\mstar+1$ steps to enter $\cN$ and $\kstar-1$ more to reach the cycle, in total $\mstar+\kstar\le2H$. Hence, for every $f_0\in\cF_c$ and every $K\ge2H$, $f_K\in\{h_0,h_1\}$ by (i).
\end{proof}

The bound \cref{eq:cycle_prob} of \cref{sec:fqi_proof} is the second bound of \cref{eq:tails_explicit_low}: for $\nu\le\tfrac3{80}\Vmax$ and $n\ge n_0=2.4\times10^5$, $\Pr(\cE_n)\ge\tfrac{c_1}2e^{-375\nu^2n/\Vmax^2}$, and $\ln(2/c_1)=\ln46<375$. It thus holds with $c_4=375$ and $c_5=\tfrac3{80}$.

\begin{proof}[Proof of \cref{thm:fqi}]
Let $\veps\le\veps_0$ and $\nu$ as in \cref{eq:nu_scale}. Item~1 is \cref{lem:instance}(i),(ii). For item~3, $h_0,h_1\in\cF_c$, and $\Jstar-J(\pi_{h_p})>c_0\nu H^2=\veps\Vmax$ by \cref{eq:cycle_loss}. On $\cE_n$, the iterates reach $\{h_0,h_1\}$ within $2H$ steps from every $f_0\in\cF_c$ and alternate thereafter by \cref{lem:fqi_cycle}, and for $n\ge n_0$ the probability of $\cE_n$ is bounded in \cref{eq:tails_eps}, which is of the form $\exp\bigl(-O(1+\veps^2n/H^4)\bigr)$.

For item~2, fix $f_0\in\cF_c$ and $K\ge2H$. On $\cE_n$, $\pi_K$ is not $\veps\Vmax$-optimal, hence $p_K\ge\Pr(\cE_n)$. Write $c'\ldef c_1/2$, so that $\delta_0=c'^{\,2}$. If $p_K\le\delta\le\delta_0$, then $c'e^{-37500\veps^2n/H^4}\le\delta$, and since $c'/\delta\ge\delta^{-1/2}$,
\[
n\ \ge\ \frac{H^4}{37500\,\veps^2}\ln\frac{c'}{\delta}\ \ge\ \frac{H^4\ln(1/\delta)}{75000\,\veps^2}.\qedhere
\]
\end{proof}

\subsection{Matching Upper Bound on the Instance}
\label{app:selection}

The failure probability of FQI on $\fqiM$ has an upper bound of the same exponential order as the lower bound of \cref{thm:fqi}, so the bound is tight on its instance.

\begin{proposition}[Matching upper bound on the constructed instance]
\label{prop:fqi_tight}
In the setting of \cref{thm:fqi}, for every $f_0\in\cF_c$, every $K\ge H+1$ and $n=\Omega(H^4/\veps^2)$, $p_K\le\exp\bigl(-\Omega(\veps^2n/H^4)\bigr)$. Consequently, for every $K\ge2H$, $\ln(1/p_K)=\Theta(\veps^2n/H^4)$ in this regime, and among sample sizes $n\ge n_0$, with $\delta\le\delta_0$, $p_K\le\delta$ holds for every $n\ge\bar c\,H^4\ln(1/\delta)/\veps^2$ and fails for every $n<c\,H^4\ln(1/\delta)/\veps^2$, for absolute constants $c,\bar c>0$.
\end{proposition}

The proposition does not characterize every failing dataset. FQI cycles on $\cE_n$ and follows exact updates on $\{\lambda<\nu/2\}\cap\cG'$, and we do not describe the iterates for intermediate anchor errors, $\lambda\in[\nu/2,5\nu)$, or for atypical empirical masses. The upper bound on $p_K$ is therefore the probability that the second event fails, and not $\Pr(\cE_n^c)$. The restriction to $n\ge n_0$ matters as well: the success of FQI on $\fqiM$ need not be monotone in $n$, and we make no claim for smaller samples.

\begin{proof}[Proof of \cref{prop:fqi_tight}]
Write $a\ldef25\veps^2n/(2H^4)$. We first bound $p_K$ from above. Let $K\ge H+1\ge\mstar+1$ and fix a dataset in $\{\lambda<\nu/2\}\cap\cG'$. By \cref{lem:selection}(ii), the regression step from any $f\in\cF_c$ returns $\cT f$, and since every iteration uses the same dataset, $f_k=\cT^kf_0$ for all $k$. By \cref{lem:ramp_structure}(ii), $f_K=\Qstar$ and $\pi_K=\pistar$. Hence $\pi_K$ can fail only on $\{\lambda\ge\nu/2\}\cup\cG'^{\,c}$. By \cref{eq:tails_eps}, the bound $\Pr(\cG'^{\,c})\le10e^{-n/18}$ from the proof of \cref{lem:tails}, and $a\le n/18$, for every $n\ge1$,
\begin{equation}
\label{eq:tight_upper}
p_K\ \le\ \Pr\bigl(\lambda\ge\nu/2\bigr)+\Pr(\cG'^{\,c})\ \le\ e^{-a}+10e^{-n/18}\ \le\ 11e^{-a}.
\end{equation}
The sample complexity follows by inverting this bound: $p_K\le\delta$ as soon as $a\ge\ln(11/\delta)$, that is,
\[
n\ \ge\ \frac2{25}\ln\Bigl(\frac{11}\delta\Bigr)\frac{H^4}{\veps^2}.
\]
For $\delta\le\delta_0$, $\ln(11/\delta)\le2\ln(1/\delta)$, so this holds for $n\ge\tfrac4{25}H^4\ln(1/\delta)/\veps^2$. Conversely, for $K\ge2H$, $n\ge n_0$ and $\delta\le\delta_0$, $p_K\le\delta$ requires $n\ge c\,H^4\ln(1/\delta)/\veps^2$ by \cref{thm:fqi}. It remains to show that $\ln(1/p_K)=\Theta(\veps^2n/H^4)$ for $K\ge2H$. Let $n\ge3H^4/\veps^2$, which exceeds $n_0$. Then $a\ge\tfrac{75}2\ge2\ln11$, so $11\le e^{a/2}$ and \cref{eq:tight_upper} gives $p_K\le e^{-a/2}$. In the other direction, by \cref{eq:tails_eps}, $p_K\ge\Pr(\cE_n)\ge\tfrac{c_1}2e^{-37500\veps^2n/H^4}$, and $\ln(2/c_1)=\ln46<4\le4\veps^2n/H^4$. Together, with constants that are not optimized,
\[
\tfrac{25}{4}\,\veps^2n/H^4\ \le\ \ln(1/p_K)\ \le\ 37504\,\veps^2n/H^4\qquad\text{for }n\ge3H^4/\veps^2 .\qedhere
\]
\end{proof}

\subsection{Approximate Minimization from a Cycle Initialization}
\label{app:approx_erm}

From a cycle initialization, the comparisons in the proof of \cref{lem:selection}(i) hold with a margin of order $\nu^2$. The cycle therefore persists when each regression is solved only approximately.

\begin{proposition}[Approximate minimization]
\label{prop:approx_erm}
Under the hypotheses of \cref{lem:instance}, consider FQI with the class $\cF_h$ and $f_0\in\{h_0,h_1\}$, in which every iterate is only required to satisfy
\[
\Lempd(f_k;f_{k-1})\ \le\ \min_{f\in\cF_h}\Lempd(f;f_{k-1})+\frac{\nu^2}{128}.
\]
On $\{\lambda\ge\nu\}\cap\cG_h$, the iterates alternate between $h_0$ and $h_1$.
\end{proposition}

\begin{proof}
Fix $p$ and a dataset in $\{\lambda\ge\nu\}\cap\cG_h$, and let $g\in\cF_h\setminus\{h_p\}$. We show that $\Lempd(g;h_{1-p})-\Lempd(h_p;h_{1-p})\ge\nu^2/64$, so that $h_p$ is the only member of $\cF_h$ within $\nu^2/128$ of the minimum of $\Lempd(\cdot\,;h_{1-p})$. If $g=h_{1-p}$, both functions have value $\nu$ at $x$ and the anchor terms cancel. With $m\ldef\wh\mu_\cD(s_{1-p},\textit{move})\ge\tfrac1{36}$, the proof of \cref{lem:decision_sel} gives $L_d(h_p;h_{1-p})=m\nu^2$ and $L_d(h_{1-p};h_{1-p})\ge m(\tfrac54\nu)^2$, hence a difference of at least $\tfrac9{16}m\nu^2\ge\nu^2/64$. Otherwise $g(x)=0$, and the proof of \cref{lem:selection}(i) gives a difference of at least $\tfrac25\nu^2-\tfrac1{12}\nu^2=\tfrac{19}{60}\nu^2$. Thus the step from $h_{1-p}$ returns $h_p$ for both $p$, and since every iteration regresses on the same $\cD$, the iterates alternate.
\end{proof}

With $\nu$ as in \cref{eq:nu_scale} and $n\ge n_0$, the event $\{\lambda\ge\nu\}\cap\cG_h$ has probability at least $\tfrac{c_1}2e^{-1500\veps^2n/H^4}$, by \cref{eq:tails_explicit_low} with $\beta=1$ and $\Pr(\cG_h)\ge\Pr(\cG)\ge\tfrac12$, and on it $\pi_K$ is not $\veps\Vmax$-optimal for any $K\ge1$ by \cref{eq:cycle_loss}. The lower bound of \cref{thm:fqi} thus holds for such solvers with the class $\cF_h$ and a cycle initialization. For arbitrary initialization, the steps before the ramp select the exact update among candidates with the same anchor value, and we have not proved a uniform margin for them.

\subsection{Admissible Data and Reachable States}
\label{app:admissible}

The anchor of $\fqiM$ is reached by no policy. The following corollary shows that this is not needed: the lower bound holds when every state has positive initial probability and the data distribution is admissible.

\begin{corollary}[Admissible data]
\label{cor:fqi_admissible}
There exist absolute constants $c,\veps_0',\delta_0>0$ and $n_0'\in\mathbb N$ such that the following holds. For every $\gamma\in[3/4,1)$, $\veps\in(0,\veps_0']$ and $\delta\in(0,\delta_0]$, let $\fqiM'$ be $\fqiM$ with the initial distribution
\[
d_0'(x)=\tfrac12,\qquad d_0'(u_+)=d_0'(u_-)=\tfrac18,\qquad d_0'(s_0)=d_0'(s_1)=d_0'(e)=\tfrac1{12},
\]
let $\cF_c$ be built at the scale $\nu'\ldef6\veps\Vmax/(c_0H^2)$, and let $\mu'(s,a)\ldef d_0'(s)/3$. Then:
\begin{enumerate}
\item Every state has positive initial probability, and $\mu'$ is admissible: it is the distribution of $(s_0,a_0)$ under the uniformly random policy.
\item \cref{assu:realizability,assu:completeness} hold, and \cref{assu:concentrability} holds with $C\le9$.
\item Items 2 and 3 of \cref{thm:fqi} hold for FQI with the class $\cF_c$ on $n\ge n_0'$ i.i.d.\ samples from $\mu'$.
\end{enumerate}
\end{corollary}

\begin{proof}
The transitions, the rewards and the class are those of $\fqiM$, at the scale $\nu'$. Hence $\Qstar$, the Bellman updates of the members of $\cF_c$, and with them \cref{lem:decision}(i), \cref{lem:closure,lem:ramp_structure} and the representation part of \cref{lem:instance}, do not change. We go through what does. We take $\veps_0'\ldef\tfrac1{100}$, for which the reward-range condition $\gamma H\nu'\le2b$ reads $60\gamma\veps\le1$ and the condition $\nu'\le\tfrac3{80}\Vmax$ reads $60\veps/H^2\le\tfrac3{80}$; both hold.

For the concentrability coefficient, fix a policy, stationary or not, and a time $t$. The states $s_0$ and $s_1$ are entered only from each other, so each has probability at most $d_0'(s_0)+d_0'(s_1)=\tfrac16$. The state $e$ has probability at most $\tfrac3{12}=\tfrac14$. The state $x$ is never entered, so it has probability at most $\tfrac12$, and each of $u_\pm$ has probability at most $\tfrac18+\tfrac12\cdot\tfrac12=\tfrac38$. Dividing by the masses $\tfrac1{36}$, $\tfrac1{36}$, $\tfrac16$ and $\tfrac1{24}$ that $\mu'$ places on a state-action pair of each of these states gives ratios of at most $6$, $9$, $3$ and $9$, hence $C\le9$.

For the policy loss, all actions have the same reward and the same transitions at $x$, at $u_\pm$ and at $e$, so every policy is optimal from these states. Only the starts at $s_0$ and $s_1$ contribute, each with probability $\tfrac1{12}$ in place of $\tfrac12$, thus the loss of every policy is $\tfrac16$ of its loss on $\fqiM$. By \cref{eq:cycle_loss}, the cycle policies lose more than $\tfrac{c_0}6\nu'H^2=\veps\Vmax$.

For the empirical loss, the samples at $u_\pm$ have zero residual for every $f,h\in\cF_c$, since the target against $h$ is $\pm b\pm\gamma bH=\pm bH=f(u_\pm,\cdot)$. The anchor state keeps total mass $\tfrac12$, so $\lambda$ and its distribution are unchanged, and \cref{eq:combined_loss} holds as before. The only change is that the cells of $\cX_d$ have mass $\tfrac1{36}$ in place of $\tfrac1{18}$. Let $\mu'_\pm\ldef(1\pm\tfrac1{20})/36$,
\[
\cG_{\mu'}\ldef\bigl\{\wh\mu_x\ge\tfrac25\bigr\}\cap\bigl\{\mu'_-\le\wh\mu_\cD(s,a)\le\mu'_+\ \text{for all }(s,a)\in\cX_d\bigr\},\qquad \cE'_n\ldef\{\lambda\ge5\nu'\}\cap\cG_{\mu'} .
\]
We check that \cref{lem:ramp_steps} holds on $\cE'_n$. The proof of \cref{lem:selection}(i) uses only $\wh\mu_x\ge\tfrac25$ and a carrier mass in $(0,\tfrac1{12}]$, which hold on $\cG_{\mu'}$. The comparisons within $\cN$ in \cref{eq:app_ramp_criterion} depend on the masses only through the ratio $\mu'_-/\mu'_+=\tfrac{19}{21}$, which is unchanged. The comparison with the Bellman iterates in \cref{eq:app_ramp_anchor} becomes $\nrm{q-\cT f}^2_{\cX_d}<\tfrac{864}7\nu'^2$, which is weaker than before. Finally, every cell of $\cX_d$ is sampled on $\cG_{\mu'}$. Hence \cref{lem:ramp_steps}, and with it \cref{lem:fqi_cycle}, hold on $\cE'_n$ with the same proofs.

For the probability of $\cE'_n$, \cref{lem:hoeffding} with deviations $\tfrac1{10}$ and $\tfrac1{720}$ and a union bound over the anchor and the nine cells give
\[
\Pr(\cG_{\mu'}^{\,c})\ \le\ e^{-n/50}+18e^{-n/259200}\ \le\ \tfrac12\qquad\text{for }n\ge n_0'\ldef10^6 .
\]
The conditional bound of \cref{eq:tails_explicit_low} with $\beta=5$ depends only on the samples at $x$ and applies as stated. Integrating over $\cG_{\mu'}$ as in the proof of \cref{lem:tails}, with $\nu'^2/\Vmax^2=3600\,\veps^2/H^4$,
\[
\Pr(\cE'_n)\ \ge\ \tfrac{c_1}2\,e^{-375\nu'^2n/\Vmax^2}=\tfrac{c_1}2\,e^{-1.35\times10^6\,\veps^2n/H^4}\qquad\text{for }n\ge n_0' .
\]
Items 2 and 3 of \cref{thm:fqi} now follow as in its proof, with $\delta_0=(c_1/2)^2$ and $c=1/(2.7\times10^6)$.
\end{proof}

The distribution $\mu'$ is admissible, but it is not the discounted occupancy of a policy. The state $x$ is visited only at time zero, so every normalized discounted occupancy gives it mass $(1-\gamma)d_0'(x)=\tfrac1{2H}$, while $\mu'$ gives it mass $\tfrac12$.

\section{Averaging the Iterates}
\label{app:average}
Following standard convention, \cref{algo:fqi} outputs the greedy policy of the last iterate. A natural alternative is the greedy policy of the average of the iterates, $\bar f_K\ldef\frac1K\sum_{k=1}^Kf_k$. This is Polyak--Ruppert averaging, which attains the minimax rate for Q-learning \citep{li2023}, and is the idea behind Averaged-DQN, which averages previous networks to stabilize the target \citep{anschel2017}. These works use averaging to reduce statistical or approximation-error variance. On a cycle, whether the average improves on the raw iterates depends on the instance. On $\fqiM$, the averaged output removes a factor of $H$ from the loss of the cycle, and thus $H^2$ from the sample complexity (\cref{lem:average_M}). However, after adding one state to $\fqiM$ and building the instance at a constant multiple of the target accuracy, the averaged output is not $\veps\Vmax$-optimal on the cycle either, and the quartic horizon dependence is maintained.

\begin{proposition}[Averaging]
\label{prop:average}
There exist absolute constants $\veps_0',\delta_0>0$ and $n_0\in\mathbb N$ such that the following holds. For every $\gamma\in[3/4,1)$, $\veps\in(0,\veps_0']$ and $\delta\in(0,\delta_0]$, there exist an MDP $\fqiM^{w}$ with one additional state $w$ compared to $\fqiM$, a data distribution $\mu_w$, and a class $\cF_w$ with $\abs{\cF_w}=O(H)$, satisfying \cref{assu:realizability,assu:completeness,assu:concentrability} with $C\le24$, such that the following holds for FQI with $\cF_w$ on $n\ge n_0$ i.i.d.\ samples from $\mu_w$, initialized at $f_0\in\{h_0,h_1\}$:
\begin{enumerate}
    \item There is an event $\cE^w_n$ with $\Pr(\cE^w_n)\ \ge\ \exp\bigl(-O(1+\veps^2n/H^4)\bigr)$, on which $f_k$ alternates between $h_0$ and $h_1$ for all $k\ge1$ and neither output is $\veps\Vmax$-optimal: $\Jstar-J(\pi_K)>\veps\Vmax$ for every $K\ge1$, and $\Jstar-J(\pi_{\bar f_K})>\veps\Vmax$ for every $K\ge10$.
    \item Hence, for every $K\ge10$, $\Pr\bigl(\Jstar-J(\pi_{\bar f_K})>\veps\Vmax\bigr)\le\delta$ only if $n=\Omega\bigl(H^4\ln(1/\delta)/\veps^2\bigr)$, and the same holds for $\pi_K$ for every $K\ge1$.
\end{enumerate}
\end{proposition}

On $\fqiM$, the cycle alternates between $h_0, h_1$. When we average the cycle functions and take the greedy policy of their average, we remove a factor of $H$ from the loss. 

\begin{lemma}[Averaging on $\fqiM$]
\label{lem:average_M}
Let FQI with the class $\cF_c$ be initialized at a cycle function. On $\cE_n$, for every $K\ge2$, the average $\bar f_K\ldef\frac1K\sum_{k=1}^Kf_k$ is uniquely greedy for \textit{move} at both $s_0$ and $s_1$, and $\Jstar-J(\pi_{\bar f_K})=\nu H/2$.
\end{lemma}

\begin{proof}
On $\cE_n$ the iterates alternate (\cref{lem:fqi_cycle}(i)), so $\bar f_K=\alpha h_0+(1-\alpha)h_1$ with $\alpha\in\{\lfloor K/2\rfloor/K,\lceil K/2\rceil/K\}\subseteq[\tfrac13,\tfrac23]$ for $K\ge2$. The state $s_0$ is the trap of $h_0$ and the carrier of $h_1$, thus by \cref{tab:h_vals,eq:ids},
\[
\bar f_K(s_0,\textit{move})=(1-\alpha)D-\tfrac\alpha4\nu,\qquad
\bar f_K(s_0,\textit{stay})=\alpha\gamma\eta+(1-\alpha)\bigl(-\gamma B+\gamma^2\eta\bigr).
\]
Using $\alpha\le\tfrac23$, $D\ge2\nu$, $\gamma\eta\le\tfrac\nu3$ and $-\gamma B+\gamma^2\eta<0$,
\[
\bar f_K(s_0,\textit{move})\ \ge\ \tfrac13D-\tfrac16\nu\ \ge\ \tfrac12\nu\ >\ \max\bigl\{\tfrac29\nu,\,0\bigr\}\ \ge\ \max\bigl\{\bar f_K(s_0,\textit{stay}),\ \bar f_K(s_0,\textit{exit})\bigr\}.
\]
The state $s_1$ is symmetric, using $\alpha\ge\tfrac13$. A policy that plays \textit{move} at both decision states pays $\zeta/2$ at every step and loses $\zeta H/2=\nu H/2$.
\end{proof}

Averaging helps on $\fqiM$ because the only action it can promote, \textit{move}, is nearly optimal, which is specific to the instance. To show that averaging does not improve the horizon dependence of FQI in general, a single instance on which it fails suffices. We construct such an instance by adding a state $w$ at which the average promotes a costly action instead. At $w$, one action has the same entry under $h_0$ and $h_1$, and this entry lies just below the largest entry of each. Averaging roughly halves the entries on which the two functions disagree and leaves the common one untouched, thus the common action wins under the average although it wins under neither function alone. FQI is initialized at a cycle function. We construct the instance in \cref{app:instance_average} and prove the proposition in \cref{app:proof_average}.

\subsection{The Instance \texorpdfstring{$\fqiM^w$}{M-fqi}}
\label{app:instance_average}
Let $\fqiM^w$ be $\fqiM$ with an additional state $w$, which is now the unique initial state. At $w$, the three actions are $\textit{link}_0$ and $\textit{link}_1$, which lead to $s_0$ and $s_1$ with reward $0$, and \textit{trap}, a self-loop with reward $-\chi$, for a cost $\chi>0$ chosen below. All rewards reachable from $w$ are nonpositive, so the optimal policy takes either link and exits, resulting in $\Jstar=0$, $\Qstar(w,\textit{link}_q)=0$ and $\Qstar(w,\textit{trap})=-\chi$.

We extend the cycle functions to $w$ so that $h_p=\cT h_{1-p}$ holds there, which determines their entries. A link to $s_q$ is worth $\gamma V_{h_{1-p}}(s_q)$, and $h_{1-p}$ has value $D$ at its carrier $s_p$ and $\gamma\eta$ at its trap $s_{1-p}$. The self-loop is worth $-\chi+\gamma V_{h_{1-p}}(w)$, and $V_{h_{1-p}}(w)=\gamma D$, the larger link entry. Hence
\begin{equation}
\label{eq:app_trap_h}
h_p(w,\textit{link}_p)=\gamma D,\qquad h_p(w,\textit{link}_{1-p})=\gamma^2\eta,\qquad h_p(w,\textit{trap})=\gamma^2D-\chi .
\end{equation}
The two functions thus disagree on the links, each valuing its own at $\gamma D$ and the other at $\gamma^2\eta=\tfrac\nu4$, but agree on \textit{trap}. The cost $\chi$ is the only free parameter. The \textit{trap} entry must stay below $\gamma D$, so that each $h_p$ still prefers its own link, and above the average of the two link entries, which is about $\tfrac12\gamma D$, so that the average of $h_0$ and $h_1$ prefers \textit{trap}. To satisfy these, we take
\begin{equation}
\label{eq:app_trap_params}
\chi\ldef\frac{\gamma D}{16},
\end{equation}
for which the \textit{trap} entry is $\bigl(\gamma-\tfrac1{16}\bigr)\gamma D\ge\tfrac{11}{16}\gamma D$. Since $\chi=\Theta(\nu H)$, the self-loop loses $\chi H=\Theta(\nu H^2)$, and since $\chi\le\gamma D\le b$, rewards remain in $[-b,b]$.

Finally, let $\cF_w\ldef\{\cT^mh_p:p\in\{0,1\},\,m\ge0\}$, and let $\mu_w$ put mass $\tfrac12$ on $x$ and $\tfrac1{24}$ on each state-action pair of $\cX_d^w\ldef\{s_0,s_1,e,w\}\times\cA$.
 
\begin{lemma}[The instance $\fqiM^w$]
\label{lem:trap}
Under \cref{eq:params,eq:app_trap_h,eq:app_trap_params}, $\gamma\ge3/4$ and $\gamma H\nu\le2b$:
\begin{enumerate}
\item[(i)] (\emph{Cycle}) $V_{h_p}(w)=\gamma D$ is attained only by $\textit{link}_p$; $(\cT h_{1-p})(w,\cdot)=h_p(w,\cdot)$. Hence \cref{eq:cycle_identity} holds on $\cX_d^w$.
\item[(ii)] (\emph{Class}) $\cT^mh_p=\Qstar$ for $m\ge\mstar+17$, thus $\abs{\cF_w}=O(H)$; $\cF_w$ satisfies \cref{assu:realizability,assu:completeness}, and $\mu_w$ satisfies \cref{assu:concentrability} with $C\le24$.
\item[(iii)] (\emph{Selection}) \Cref{lem:selection} holds on $\fqiM^w$ with $\cF_w$, $\cX_d^w$ in place of $\cF_h$, $\cX_d$, and with $\cG_h$ replaced by $\cG_w\ldef\{\wh\mu_x\ge\tfrac25\}\cap\{\tfrac1{48}\le\wh\mu_\cD(s_p,\textit{move})\le\tfrac1{12},\ p\in\{0,1\}\}$.
\item[(iv)] (\emph{Loss}) $\Jstar-J(\pi_p)=\gamma^2BH\ge\tfrac7{32}\nu H^2>\tfrac3{20}\nu H^2$.
\end{enumerate}
\end{lemma}

\begin{proof}
(i) By \cref{eq:app_trap_h}, the entries of $h_p$ at $w$ give
\[
V_{h_p}(w)=\max\{\gamma D,\gamma^2\eta,\gamma^2D-\chi\}=\gamma D,
\]
since $\gamma D\ge\tfrac32\nu$ and $\gamma^2\eta=\nu/4$. Therefore, $h_p$ has unique greedy action $\textit{link}_p$; likewise $V_{h_{1-p}}(w)=\gamma D$. With the values of \cref{lem:cycle} at the decision states,
\begin{align*}
(\cT h_{1-p})(w,\textit{link}_p)&=\gamma V_{h_{1-p}}(s_p)=\gamma D&&=h_p(w,\textit{link}_p),\\
(\cT h_{1-p})(w,\textit{link}_{1-p})&=\gamma V_{h_{1-p}}(s_{1-p})=\gamma^2\eta&&=h_p(w,\textit{link}_{1-p}),\\
(\cT h_{1-p})(w,\textit{trap})&=-\chi+\gamma V_{h_{1-p}}(w)=\gamma^2D-\chi&&=h_p(w,\textit{trap}).
\end{align*}

(ii) No transition enters $w$, thus on all other states, the iterates are those of \cref{lem:closure,lem:instance}, which has $\cT^mh_p=\Qstar$ for $m\ge\mstar+1$, and both decision-state values vanish for $m\ge\mstar$. At $w$, the two link entries are $\gamma$ times the decision-state values of $\cT^{m-1}h_p$ and hence are $0$, as under $\Qstar$, for $m\ge\mstar+1$. The only entry left is that of \textit{trap},
\[
t_m\ldef(\cT^mh_p)(w,\textit{trap})=-\chi+\gamma V_{\cT^{m-1}h_p}(w).
\]
Every entry at $w$ is at most $\gamma D$, thus 
\[
t_m\le\gamma^2D-\chi=(16\gamma-1)\chi\le15\chi.
\]
For $m\ge\mstar+2$, when the links have vanished,
\[
t_m=-\chi+\gamma\max\{t_{m-1},0\}.
\]
Therefore, the entry at \textit{trap} decreases by at least $\chi$ per update while positive, and becomes nonpositive by $m=\mstar+16$, equating to $-\chi=\Qstar(w,\textit{trap})$ thereafter. Hence, $\cT^mh_p=\Qstar$ for $m\ge\mstar+17$, and $\abs{\cF_w}\le2(\mstar+17)+1=O(H)$. Realizability and completeness follow as in \cref{lem:instance}, and $C\le24$ since every admissible distribution is supported on $\cX_d^w$, where $\mu_w=\tfrac1{24}$.

(iii) As noted after the proof of \cref{lem:instance}, the decomposition \cref{eq:combined_loss} holds with the sum over the twelve deterministic cells of $\cX_d^w$; write $L_d$ for that sum. For the cycle case, by (i) $h_p$ still differs from $\cT h_{1-p}$ only at the carrier cell, thus on $\cG_w$ 
\[
L_d(h_p;h_{1-p})=\wh\mu_\cD(s_{1-p},\textit{move})\,\nu^2\le\tfrac1{12}\nu^2,
\]
while the cells at $w$ only add nonnegative terms to the losses of the competitors; the proof of \cref{lem:selection}(i) applies verbatim. The descent case is \cref{lem:selection}(ii) with $\cX=\cX_d^w$, $\cF'=\cF_w$, whose hypotheses hold by (ii).

(iv) From $w$, $\pi_p$ takes $\textit{link}_p$ at reward $0$ to $s_p$, the trap state of $h_p$, and stays there forever at reward $-\gamma B$ per step. Hence $\Jstar-J(\pi_p)=\gamma\cdot\gamma BH$, and $\gamma BH\ge\tfrac7{24}\nu H^2$ was shown in the proof of \cref{lem:decision}(ii).
\end{proof}

\subsection{Proof of the Proposition}
\label{app:proof_average}

\begin{proof}[Proof of \cref{prop:average}]
We build the instance at the scale
\begin{equation}
\label{eq:app_avg_scale}
\nu\ldef\frac{50\,\veps\Vmax}{H^2},\qquad \cE^w_n\ldef\{\lambda\ge\nu\}\cap\cG_w ,
\end{equation}
for $\veps\le\veps_0'\ldef\tfrac1{50}$. This is five times the scale $\nu=10\veps\Vmax/H^2$ of \cref{thm:fqi}, at which the averaged policy would lose $\chi H=\tfrac{5\gamma}{16}\veps\Vmax$, which is of order $\veps\Vmax$ but below it; the factor $5$ brings it above. For $\veps\le\tfrac1{50}$, the reward-range condition $\gamma H\nu\le2b$ reads $50\gamma\veps\le1$ and the condition $\nu\le\tfrac3{16}\Vmax$ of \cref{lem:tails} reads $50\veps/H^2\le\tfrac3{16}$; both hold. The properties of $\fqiM^w$, $\mu_w$ and $\cF_w$ are then \cref{lem:trap}(ii).

For \cref{prop:average}(1), fix a dataset in $\cE^w_n$. By \cref{lem:trap}(iii), the iterates alternate between $h_0$ and $h_1$, and the last iterate fails for every $K\ge1$. By \cref{lem:trap}(iv),
\[
\Jstar-J(\pi_K)\ \ge\ \tfrac7{32}\nu H^2=\tfrac{175}{16}\,\veps\Vmax\ >\ \veps\Vmax .
\]
For the average, $\bar f_K=\alpha h_0+(1-\alpha)h_1$ with $\alpha\in\{\lfloor K/2\rfloor/K,\lceil K/2\rceil/K\}$, and for $K\ge10$ both $\alpha$ and $1-\alpha$ are at most $0.55$. By \cref{eq:app_trap_h}, the two functions have the same \textit{trap} entry at $w$, while each link entry is $\gamma D$ under one of them and $\tfrac\nu4$ under the other. Hence
\[
\bar f_K(w,\textit{trap})=\gamma^2D-\chi=\bigl(\gamma-\tfrac1{16}\bigr)\gamma D,\qquad
\bar f_K(w,\textit{link}_0),\ \bar f_K(w,\textit{link}_1)\ \le\ 0.55\,\gamma D+0.55\cdot\tfrac\nu4 ,
\]
and, using $\gamma\ge\tfrac34$ and $\gamma D\ge\tfrac32\nu$,
\[
\bigl(\gamma-\tfrac1{16}\bigr)\gamma D-0.55\,\gamma D\ \ge\ 0.1375\,\gamma D\ >\ 0.2\,\nu\ >\ 0.55\cdot\tfrac\nu4 .
\]
Therefore, \textit{trap} is uniquely greedy at $w$, the greedy policy of $\bar f_K$ self-loops at $w$ forever, and for every $K\ge10$,
\[
\Jstar-J(\pi_{\bar f_K})=\chi H=\frac{\gamma DH}{16}=\frac{\gamma}{32}\,\nu H^2=\frac{25\gamma}{16}\,\veps\Vmax\ >\ \veps\Vmax .
\]
We now bound $\Pr(\cE^w_n)$. The anchor and its mass are unchanged, thus the conditional lower bound of \cref{eq:tails_explicit_low} holds as stated, and only the coverage event has new constants. By \cref{lem:hoeffding} with deviations $\tfrac1{10}$ and $\tfrac1{48}$ around the means $\tfrac12$ and $\tfrac1{24}$,
\[
\Pr(\cG_w^c)\ \le\ e^{-n/50}+4e^{-n/1152}\ \le\ \tfrac12\qquad\text{for }n\ge n_0\ldef2700 .
\]
Integrating over $\cG_w$ as in the proof of \cref{lem:tails}, with $\nu^2/\Vmax^2=2500\,\veps^2/H^4$,
\[
\Pr(\cE^w_n)\ \ge\ \tfrac{c_1}2\,e^{-15\nu^2n/\Vmax^2}=\tfrac{c_1}2\,e^{-37500\,\veps^2n/H^4}\qquad\text{for }n\ge n_0 .
\]
For \cref{prop:average}(2), we have shown that on $\cE^w_n$ neither $\pi_K$ (for $K\ge1$) nor $\pi_{\bar f_K}$ (for $K\ge10$) is $\veps\Vmax$-optimal,  each fails with probability at least $\Pr(\cE^w_n)$. If this probability is at most $\delta\le\delta_0\ldef(c_1/2)^2$, then $\tfrac{c_1}2e^{-37500\veps^2n/H^4}\le\delta$, and since $\tfrac{c_1}{2\delta}\ge\delta^{-1/2}$,
\[
n\ \ge\ \frac{H^4}{37500\,\veps^2}\ln\frac{c_1}{2\delta}\ \ge\ \frac{H^4\ln(1/\delta)}{75000\,\veps^2}.\qedhere
\]
\end{proof}

\section{Fresh Batches}
\label{app:fresh}

The lower bound of \cref{thm:fqi} relies on using the same batch across iterations (\cref{algo:fqi}). In particular, since the event $\cE_n$ is a property of the dataset, if it holds at the first iteration, it holds thereafter. Fresh-batch FQI draws independent batches $\cD_1,\dots,\cD_K$ of $n$ i.i.d.\ samples from $\mu$ each, sets $f_k\in\argmin_{f\in\cF_c}\hL_{\cD_k}(f;f_{k-1})$, and outputs $\pi_{f_K}$. With fresh batches, the argument of \cref{thm:fqi} requires the sufficient
event $\cE_n$ to hold for each batch separately, and the probability that it holds for all $K$ independent batches is $\Pr(\cE_n)^K$. Requiring
$\Pr(\cE_n)^K\le\delta$ gives at best 
\[
n=\Omega\bigl(H^4\ln(1/\delta)/(K\veps^2)\bigr),
\]
which vanishes as $K$ grows. The event $\cE_n$ alone therefore does not yield a lower bound that is uniform in $K$. This is a statement about the event and not about $p_K$: a later batch can return the iterates to a cycle function after they have left it.

On $\fqiM$, the cycle needs a rare event, which is unlikely to repeat across batches. We modify the construction to make the event more common. With a single anchor state, a batch sustains the cycle only if the error at that state is positive and of order $\nu$. We replace the anchor by $L$ independent copies, and let a cycle function place its anchor value at any copy with either sign, so that a batch sustains the cycle if the error at some copy is large in absolute value. With $L=\Theta(\ln(K/\delta))$, this holds in every one of the $K$ batches with probability $1-\delta$.

Splitting the anchor has a cost. Each copy receives $\tfrac1{2L}$ of the data, which has two effects. With $\sim n/(2L)$ samples, its error is noisier as it fluctuates at the scale $\Vmax\sqrt{L/n}$. On the other hand, its weight in the empirical loss is only $\sim\tfrac1{2L}$, thus to outweigh the carrier penalty of order $\nu^2$, its error must be of order $L\nu$. A given copy is therefore usable with constant probability as long as its fluctuations reach this level, $\Vmax\sqrt{L/n}\gtrsim L\nu$. The cycle can thus be broken only once the batches are large enough to prevent this, when
\[
n\ \gtrsim\ \frac{\Vmax^2}{L\nu^2}\ \asymp\ \frac{H^4}{L\veps^2},
\]
which is the lower bound of \cref{prop:fresh}.

The result is the following proposition, with three restrictions. It concerns the number of samples $n$ per batch, so that fresh-batch FQI consumes $Kn$ samples in total. It covers batch sizes above a threshold $n_0$, which is needed for the empirical masses to concentrate. It assumes initialization at a cycle function; we do not combine it with the arbitrary initialization of \cref{thm:fqi}. The iterates no longer alternate between two fixed functions, but they alternate between the two cycle policies, and the output is $\pi_{h_0}$ or $\pi_{h_1}$ for every $K$.

\begin{proposition}[Fresh batches]
\label{prop:fresh}
Let FQI draw an independent batch of $n$ i.i.d.\ samples from $\mu$ at every iteration, and let $\gamma\in[3/4,1)$, $\veps\in(0,\tfrac1{10}]$, $\delta\in(0,1/2)$ and $K\ge1$. There exist $L=O(\ln(K/\delta))$, an MDP $\fqiM^{(L)}$ with $\abs\cS=L+5$ and $\abs\cA=3$, a data distribution $\mu$, and a class $\cF_l$ with $\abs{\cF_l}=O(H+L)$ such that:
\begin{itemize}
    \item $\cF_l$ satisfies \cref{assu:realizability,assu:completeness}; \cref{assu:concentrability} holds with $C\le18$.
    \item $\cF_l$ contains $4L$ cycle functions, each inducing $\pi_{h_0}$ or $\pi_{h_1}$, with $\Jstar-J(\pi_{h_p})>\veps\Vmax$ for $p\in\{0,1\}$.
\end{itemize}

Let FQI be initialized at a cycle function. There are an absolute constant $c$ and a threshold $n_0(L,K,\delta)=O\bigl(L^2\ln(LK/\delta)\bigr)$ such that, if the batch size satisfies
\[
n_0(L,K,\delta)\ \le\ n\ \le\ c\,\frac{H^4}{L\veps^2},
\]
then with probability at least $1-\delta$ over the $K$ batches, every iterate $f_1,\dots,f_K$ is a cycle function, so that $\pi_K$ is not $\veps\Vmax$-optimal. Hence, among batch sizes $n\ge n_0(L,K,\delta)$, fresh-batch FQI initialized at a cycle function returns an $\veps\Vmax$-optimal policy with probability $1-\delta$ only if it uses $n>c\,H^4/(L\veps^2)$ samples per batch, that is, $\Omega(H^4/\veps^2)$ per batch up to the factor $L=O(\ln(K/\delta))$, and $Kn$ samples in total. The window is nonempty as soon as $H^4/\veps^2\gtrsim L^3\ln(LK/\delta)$.
\end{proposition}

Throughout, $\nu\ldef\veps\Vmax/(c_0H^2)$ as in the proof of \cref{thm:fqi}, and we use the notation and results of \cref{app:fqi}. We introduce the construction in \cref{app:batch_instance}, derive the probability of the per-batch event in \cref{app:batch_event}, and then prove the proposition in \cref{app:batch_proof}. 
\subsection{The Instance \texorpdfstring{$\fqiM^{(L)}$}{M-fqi-(L)}}
\label{app:batch_instance}
Let $L\ge4$, and $\fqiM^{(L)}$ be $\fqiM$ with $x$ replaced by $L$ \emph{probes} $x_1,\dots,x_L$, each with the dynamics of $x$ (reward $0$, transition to $u_+$ or $u_-$ with probability $\tfrac12$), so that $\abs\cS=L+5$. Let $\mu^{(L)}$ put mass $\tfrac1{2L}$ on each probe and $\tfrac1{18}$ on each cell of $\cX_d$. For $\ell\in[L]$ and $\varsigma\in\{+1, -1\}$, the \emph{variant} $h_p^{\ell,\varsigma}$ agrees with $h_p$ on $\cX_d$ and at $u_\pm$, and has
\[
h_p^{\ell,\varsigma}(x_\ell,\cdot)=\varsigma\nu,\qquad h_p^{\ell,\varsigma}(x_{\ell'},\cdot)=0\quad(\ell'\ne\ell).
\]
FQI may select any variant of $h_p$, as all variants agree on the reachable states, thus each of them induces the greedy policy $\pi_{h_p}$. Furthermore, $\cT$ returns $0$ at every probe (\cref{eq:anchor_backup}), thus all variants of $h_p$ have the same Bellman update, $\cT h_p$; it vanishes at every probe and equals the $\cT h_p$ of \cref{lem:closure} elsewhere. Therefore, adding the variants costs nothing in completeness. Let
\begin{equation}
\label{eq:app_FL}
\cF_l\ldef\{h_p^{\ell,\varsigma}:p\in\{0,1\},\,\ell\in[L],\,\varsigma\in\{+1,-1\}\} \ \cup\ \{\cT^mh_p^{1,+}:p\in\{0,1\},\,m\ge1\}, \qquad\abs{\cF_l}=4L+2\mstar+1=O(H+L).
\end{equation}

For a batch $\cD$, define the anchor quantities of \cref{eq:lambda} separately at each probe. For $\ell\in[L]$,
\[
n_\ell\ldef\#\{i:s_i=x_\ell\},\qquad
\wh\mu_\ell\ldef\frac{n_\ell}n,\qquad
Z_\ell\ldef\frac1{n_\ell}\sum_{i:\,s_i=x_\ell}\sigma_i,\qquad
\lambda_\ell\ldef\gamma bHZ_\ell ,
\]
These are $n_x$, $\wh\mu_x$, $Z$ and $\lambda$ with $x_\ell$ in place of $x$. We define the per-batch event that some probe is usable and the carrier cells are covered:
\begin{equation}
\label{eq:app_EL}
\cE^{(L)}(\cD)\ldef\Bigl\{\exists\ell\in[L]:\ \tfrac1{4L}\le\wh\mu_\ell\le\tfrac1L,\ \abs{\lambda_\ell}\ge\tfrac{L\nu}2\Bigr\}\cap\Bigl\{0<\wh\mu_\cD(s_p,\textit{move})\le\tfrac1{12}\ \text{for }p\in\{0,1\}\Bigr\}.
\end{equation}

\begin{lemma}[Assumptions and one fresh-batch step]
\label{lem:fresh_step}
Under \cref{eq:params}, $\gamma\ge3/4$ and $\gamma H\nu\le2b$:
\begin{enumerate}
\item[(i)] $(\fqiM^{(L)},\mu^{(L)},\cF_l)$ satisfies \cref{assu:realizability,assu:completeness}, and \cref{assu:concentrability} with $C\le18$.
\item[(ii)] On $\cE^{(L)}(\cD)$, for every variant $f$ of $h_{1-p}$, every minimizer of $\hL_\cD(\cdot\,;f)$ over $\cF_l$ is a variant of $h_p$.
\end{enumerate}
\end{lemma}

\begin{proof}
(i) Realizability: $\Qstar=\cT^{\mstar+1}h_p^{1,+}\in\cF_l$. Completeness: $\cT h_p^{\ell,\varsigma}=\cT h_p^{1,+}\in\cF_l$, and $\cT(\cT^mh_p^{1,+})=\cT^{m+1}h_p^{1,+}\in\cF_l$.

(ii) Every member of $\cF_l$ equals $\pm bH$ at $u_\pm$, thus the argument of \cref{lem:instance}(iii) applies at each probe separately, and $\cT f=\cT h_{1-p}$ on $\cX_d$ for every variant $f$ of $h_{1-p}$. Up to a term that does not depend on the candidate $g$,
\[
\hL_\cD(g;f)=\sum_{\ell\in[L]}\wh\mu_\ell\bigl(g(x_\ell)-\lambda_\ell\bigr)^2+L_d(g;h_{1-p}),
\]
with $L_d$ in \cref{eq:Ld}. Let $x_{\ell^\star}$ be a usable probe and $\hvarStar$ be the variant of $h_p$ with $\varsigma^\star\ldef\operatorname{sign}(\lambda_{\ell^\star})$. Every member of $\cF_l$ is a variant of $h_p$, a variant of $h_{1-p}$, or vanishes at every probe. Let $g$ vanish at every probe. Then $g$ and $\hvarStar$ differ on the anchor only at $x_{\ell^\star}$, where $\hvarStar$ has the advantage (\cref{eq:anchor_adv}) with $(\wh\mu_{\ell^\star},\abs{\lambda_{\ell^\star}})$ in place of $(\wh\mu_x,\lambda)$. On the decision component, $L_d(\hvarStar;h_{1-p})=\wh\mu_\cD(s_{1-p},\textit{move})\,\nu^2$ by \cref{eq:cycle_identity}, and $L_d(g;h_{1-p})\ge0$. Hence, on $\cE^{(L)}(\cD)$,
\[
\hL_\cD(g;f)-\hL_\cD(\hvarStar;f)\ \ge\ \wh\mu_{\ell^\star}\nu\bigl(2\abs{\lambda_{\ell^\star}}-\nu\bigr)-\wh\mu_\cD(s_{1-p},\textit{move})\,\nu^2\ \ge\ \frac{(L-1)\nu^2}{4L}-\frac{\nu^2}{12}\ \ge\ \Bigl(\frac3{16}-\frac1{12}\Bigr)\nu^2\ >\ 0,
\]
using $L\ge 4$ and the threshold $L\nu/2$. For every $\ell,\varsigma$, the variants $h_{1-p}^{\ell,\varsigma}$ and $h_p^{\ell,\varsigma}$ have the same anchor terms, and $L_d(h_p;h_{1-p})<L_d(h_{1-p};h_{1-p})$ by \cref{lem:decision_sel}, since $\wh\mu_\cD(s_{1-p},\textit{move})>0$ on $\cE^{(L)}(\cD)$. Thus every minimizer is a variant of $h_p$.
\end{proof}

\subsection{Probability of the Per-Batch Event}
\label{app:batch_event}
A probe $x_\ell$ is usable when its mass is typical and $\abs{\lambda_\ell}\ge\tfrac{L\nu}2$. Let $S_\ell\ldef n_\ell Z_\ell$ be the sum of the $n_\ell$ signs at the probe, which has standard deviation $\sqrt{n_\ell}$. Since $\lambda_\ell=\tfrac\gamma2\Vmax S_\ell/n_\ell$,
\begin{equation}
\label{eq:app_fresh_t}
\abs{\lambda_\ell}\ge\tfrac{L\nu}2\quad\Longleftrightarrow\quad\abs{S_\ell}\ge t_\ell\sqrt{n_\ell},\qquad\text{where}\qquad t_\ell\ldef\frac{L\nu\sqrt{n_\ell}}{\gamma\Vmax}\ \le\ \frac{\nu\sqrt{Ln}}{\gamma\Vmax}=\frac{10\,\veps\sqrt{Ln}}{\gamma H^2}
\end{equation}
for a probe of typical mass, which receives $n_\ell\le n/L$ samples. The threshold is thus $t_\ell$ standard deviations, in either direction, and $t_\ell\le\tfrac12$ as soon as
\begin{equation}
\label{eq:app_fresh_window}
n\ \le\ \frac{9}{6400}\cdot\frac{H^4}{L\veps^2},
\end{equation}
using $\gamma\ge\tfrac34$. In that case \cref{lem:pz} gives probability at least $\tfrac3{16}$ for each probe, and with $L$ independent probes the condition fails for all of them only with probability $e^{-\Theta(L)}$.

\begin{lemma}[Probability of the per-batch event]
\label{lem:fresh_event}
Let $\gamma\ge3/4$, $L\ge4$, and let $n$ satisfy \cref{eq:app_fresh_window}. Then $\Pr\bigl(\cE^{(L)}(\cD)^c\bigr)\le e^{-3L/16}+2Le^{-n/(8L^2)}+4e^{-n/648}$.
\end{lemma}
\begin{proof}
The event $\cE^{(L)}(\cD)$ fails only if some probe has an atypical mass, a carrier cell is badly covered, or all probe masses are typical and no probe has a large error.

By \cref{lem:hoeffding} and a union bound, with deviation $\tfrac1{4L}$ for the $L$ probes and $\tfrac1{36}$ for the two carrier cells,
\[
\Pr\bigl(\exists\ell:\ \wh\mu_\ell\notin[\tfrac1{4L},\tfrac3{4L}]\bigr)\ \le\ 2Le^{-n/(8L^2)},\quad
\Pr\bigl(\exists p:\ \wh\mu_\cD(s_p,\textit{move})\notin(0,\tfrac1{12}]\bigr)\ \le\ 2e^{-n/648}+2\bigl(\tfrac{17}{18}\bigr)^n\ \le\ 4e^{-n/648}.
\]

Now condition on the state-action pairs, with every probe mass in $[\tfrac1{4L},\tfrac3{4L}]$, so that $1\le n_\ell\le n/L$. By \cref{lem:anchor}(iii), the sign sums $S_\ell$ are independent across probes, each a sum of $n_\ell$ i.i.d.\ Rademacher signs. By \cref{eq:app_fresh_t,eq:app_fresh_window}, the probe $x_\ell$ has a large error whenever $\abs{S_\ell}\ge\tfrac12\sqrt{n_\ell}$, which by \cref{lem:pz} has conditional probability at least $\tfrac3{16}$. Hence no probe has a large error with probability at most $(1-\tfrac3{16})^L\le e^{-3L/16}$.
\end{proof}

In this bound, only the first term, $e^{-3L/16}$, reflects the construction: it is the probability that none of the $L$ probes offers a large error, and it is what the choice $L=\Theta(\ln(K/\delta))$ makes small. The other two terms account for atypical masses, and are small only when $n$ is at least of order $L^2\ln(LK/\delta)$, which is the lower limit on $n$ in \cref{prop:fresh}.

\subsection{Proof of the Proposition}
\label{app:batch_proof}
\begin{proof}[Proof of \cref{prop:fresh}]
Fix $\gamma\in[3/4,1)$, $\veps\le\tfrac1{10}$, $\delta\in(0,1/2)$ and $K\ge1$. Let 
\[
L\ldef\max\bigl\{4,\lceil\tfrac{16}3\ln(3K/\delta)\rceil\bigr\}=O(\ln(K/\delta)),
\]
and take the instance $\fqiM^{(L)}$, $\mu^{(L)}$, $\cF_l$ constructed above. It has $\abs\cS=L+5$ and $\abs\cA=3$, and $\abs{\cF_l}=4L+2\mstar+1=O(H+L)$ by \cref{eq:app_FL}. The reward-range condition $\gamma H\nu\le2b$ holds for $\veps\le\tfrac1{10}$ as in \cref{app:ramp_proof}, thus \cref{lem:fresh_step}(i) gives \cref{assu:realizability,assu:completeness}, and \cref{assu:concentrability} with $C\le18$. Furthermore, the $4L$ variants $h_p^{\ell,\varsigma}$ belong to $\cF_l$ and agree with $h_p$ on the reachable states, each inducing $\pi_{h_p}$. The decision component and $d_0$ are unchanged, so $\Jstar-J(\pi_{h_p})>c_0\nu H^2=\veps\Vmax$ by \cref{eq:cycle_loss}.

We choose the following $L$ and $n_0$ such that each of the three terms of \cref{lem:fresh_event} is at most $\delta/(3K)$
\[
n_0(L,K,\delta)\ldef\max\bigl\{8L^2\ln(6LK/\delta),\ 648\ln(12K/\delta)\bigr\}=O\bigl(L^2\ln(LK/\delta)\bigr),\qquad n_0\ \le\ n\ \le\ \frac9{6400}\cdot\frac{H^4}{L\veps^2}.
\]
By a union bound over the $K$ batches, the event $\cE^{(L)}(\cD_k)$ holds for every $k\le K$ with probability at least $1-\delta$. On this event every iterate is a cycle function: if $f_0$ is a variant of $h_{1-p}$, then by \cref{lem:fresh_step}(ii) and induction on $k$, $f_k$ is a variant of $h_p$ for odd $k$ and of $h_{1-p}$ for even $k$. The greedy policies therefore alternate between $\pi_{h_0}$ and $\pi_{h_1}$, and $\pi_K$ is not $\veps\Vmax$-optimal. Therefore, for every $n$ in the range above, FQI fails with probability at least $1-\delta>\delta$. Consequently, for $n\ge n_0$, fresh-batch FQI returns an $\veps\Vmax$-optimal policy with probability $1-\delta$ only if $n>\tfrac9{6400}H^4/(L\veps^2)$, thus only with the following samples per batch: 
\[
n=\Omega\bigl(H^4/(L\veps^2)\bigr).
\]
This range of $n$ is nonempty as soon as $H^4/\veps^2\gtrsim L^3\ln(LK/\delta)$, which is the regime of interest.
\end{proof}

\section{The Reverse-Order Policy}
\label{app:reverse}
It is known in the literature that a non-stationary output can improve the horizon dependence of AVI. Consider value iteration with errors, $v_k=\cT v_{k-1}+\epsilon_k$ with $\nrm{\epsilon_k}_\infty\le\epsilon$, and let $\pi_k$ be greedy for $v_k$. The stationary policy $\pi_k$ satisfies the classical bound \citep[Theorem~1]{scherrer2012}
\[
\limsup_k\nrm{v^\star-v^{\pi_k}}_\infty\le\frac{2\gamma}{(1-\gamma)^2}\epsilon,
\]
which is tight \citep[Example~1]{scherrer2012}. \citet[Theorem~2]{scherrer2012} show that the non-stationary policy that plays the last $m$ greedy policies in reverse order, $\pi_k,\pi_{k-1},\dots,\pi_{k-m+1}$, and repeats, improves this to
\[
\frac{2\gamma}{(1-\gamma)(1-\gamma^m)}\epsilon,
\]
up to a term that vanishes geometrically in $k$; with $m=k$ the bound tends to $\frac{2\gamma}{1-\gamma}\epsilon$. \citet{lesner2015} extend this to modified policy iteration and show that the non-stationary bounds are tight as well; they also give a bound for $L_2(\mu)$ errors under concentrability coefficients. Neither work considers sampling. \cref{sec:fqi_output} explains why the drift does not enter the bound for the reverse-order policy. \cref{thm:reverse} states this argument, which is \cref{eq:reverse_bound}, for a policy that plays each greedy policy once instead of repeating them, at the price of the term $2\gamma^K\Vmax$, and under \cref{assu:concentrability}.

We use the notation of \cref{sec:lower_bound,app:fqi}, in particular $\epsilon_k=f_k-\cT f_{k-1}$. For a non-stationary policy $\pi=(\rho_0,\rho_1,\dots)$, write $\E^\pi$ for the expectation $\E_{P,\pi}$ over its trajectories from $d_0$, $d^\pi_t$ for its state-action distribution at time $t$ under $d_0$ and $J_K(\pi)\ldef\E^\pi\sum_{t<K}\gamma^tr_t$ for its $K$-step value. For a stationary policy $\rho$, let $(\cT^\rho g)(s,a)\ldef R(s,a)+\gamma\E_{s'}[g(s',\rho(s'))]$, so that $\cT^\rho g\le\cT g$, with equality when $\rho$ is greedy for $g$.

\begin{theorem}[Linear amplification for the reverse-order policy]
\label{thm:reverse}
Consider any MDP with rewards in $[-b,b]$ and $\Vmax=2bH$. Let $f_0,\dots,f_K$ be any functions with values in $[-\Vmax/2,\Vmax/2]$, and let $\bar\pi_K$ play $\pi_{f_{K-t}}$ at time $t\in\{0,\dots,K-1\}$ and arbitrary actions afterwards. Under \cref{assu:concentrability},
\[
\Jstar-J(\bar\pi_K)\ \le\ 2\sqrt C\,H\max_{1\le k\le K}\nrm{\epsilon_k}_{2,\mu}+2\gamma^K\Vmax .
\]
\end{theorem}

\begin{proof}
Set $\psi_t\ldef f_{K-t}$ for $0\le t\le K$, so that $\epsilon_{K-t}=\psi_t-\cT \psi_{t+1}$. Let $\pi=(\rho_0,\rho_1,\dots)$ be any policy. Along a trajectory of $\pi$, $(\cT^{\rho_{t+1}}\psi_{t+1})(s_t,a_t)=\E[r_t+\gamma \psi_{t+1}(s_{t+1},a_{t+1})\mid s_t,a_t]$, so writing $\psi_t=\cT^{\rho_{t+1}}\psi_{t+1}+(\psi_t-\cT^{\rho_{t+1}}\psi_{t+1})$ and unrolling from $t=0$ to $K-1$ gives
\begin{equation}
\label{eq:app_telescope}
\E^\pi[\psi_0(s_0,a_0)]-J_K(\pi)=\sum_{t=0}^{K-1}\gamma^t\,\E_{d^\pi_t}\bigl[\psi_t-\cT^{\rho_{t+1}}\psi_{t+1}\bigr]+\gamma^K\E^\pi[\psi_K(s_K,a_K)].
\end{equation}

We apply \cref{eq:app_telescope} to $\bar\pi_K$ and to $\pistar$. For $\bar\pi_K$, the value $J_K(\bar\pi_K)$ depends only on the actions at times $t<K$, so we may take $\rho_K\ldef\pi_{\psi_K}$. Then $\rho_t$ is greedy for $\psi_t$ for every $0\le t\le K$, and
\begin{align}
\E_{s_0\sim d_0}\bigl[\max_a\psi_0(s_0,a)\bigr]-J_K(\bar\pi_K)
&=\E^{\bar\pi_K}[\psi_0(s_0,a_0)]-J_K(\bar\pi_K)&&\text{($\rho_0$ greedy for $\psi_0$)}\notag\\
&=\sum_{t=0}^{K-1}\gamma^t\,\E_{d^{\bar\pi_K}_t}\bigl[\psi_t-\cT^{\rho_{t+1}}\psi_{t+1}\bigr]+\gamma^K\E^{\bar\pi_K}[\psi_K(s_K,a_K)]&&\text{(by \cref{eq:app_telescope})}\notag\\
&=\sum_{t=0}^{K-1}\gamma^t\,\E_{d^{\bar\pi_K}_t}\bigl[\psi_t-\cT \psi_{t+1}\bigr]+\gamma^K\E^{\bar\pi_K}[\psi_K(s_K,a_K)]&&\text{($\rho_{t+1}$ greedy for $\psi_{t+1}$)}\notag\\
&=\sum_{t=0}^{K-1}\gamma^t\,\E_{d^{\bar\pi_K}_t}[\epsilon_{K-t}]+\gamma^K\E^{\bar\pi_K}[\psi_K(s_K,a_K)].\label{eq:app_rev_bar}
\end{align}
For $\pistar$, every $\rho_t$ is $\pistar$, which need not be greedy for $\psi_{t+1}$, and we only get an inequality:
\begin{align}
\E_{s_0\sim d_0}\bigl[\psi_0(s_0,\pistar(s_0))\bigr]-J_K(\pistar)
&=\sum_{t=0}^{K-1}\gamma^t\,\E_{d^{\pistar}_t}\bigl[\psi_t-\cT^{\pistar}\psi_{t+1}\bigr]+\gamma^K\E^{\pistar}[\psi_K(s_K,a_K)]&&\text{(by \cref{eq:app_telescope})}\notag\\
&\ge\sum_{t=0}^{K-1}\gamma^t\,\E_{d^{\pistar}_t}\bigl[\psi_t-\cT \psi_{t+1}\bigr]+\gamma^K\E^{\pistar}[\psi_K(s_K,a_K)]&&\text{($\cT^{\pistar}\psi_{t+1}\le\cT \psi_{t+1}$)}\notag\\
&=\sum_{t=0}^{K-1}\gamma^t\,\E_{d^{\pistar}_t}[\epsilon_{K-t}]+\gamma^K\E^{\pistar}[\psi_K(s_K,a_K)].\label{eq:app_rev_star}
\end{align}
Subtracting \cref{eq:app_rev_star} from \cref{eq:app_rev_bar},
\begin{align*}
J_K(\pistar)-J_K(\bar\pi_K)
\le\sum_{t=0}^{K-1}\gamma^t\Bigl(\E_{d^{\bar\pi_K}_t}[\epsilon_{K-t}]-\E_{d^{\pistar}_t}[\epsilon_{K-t}]\Bigr)
+\gamma^K\bigl(\E^{\bar\pi_K}[\psi_K]-\E^{\pistar}[\psi_K]\bigr),
\end{align*}
using $\psi_0(s_0,\pistar(s_0))\le\max_a\psi_0(s_0,a)$ for every $s_0$. Both $\bar\pi_K$ and $\pistar$ are policies in the sense of \cref{sec:background}, the first non-stationary, thus $d^\pi_t$ is admissible for $\pi\in\{\bar\pi_K,\pistar\}$ and $t<K$, and $d^\pi_t\le C\mu$ by \cref{assu:concentrability}. By Cauchy-Schwarz, $\abs{\E_{d^\pi_t}[\epsilon_k]}\le\sqrt C\,\nrm{\epsilon_k}_{2,\mu}$; the sum is therefore at most $2\sqrt C\,H\max_k\nrm{\epsilon_k}_{2,\mu}$. The second term is at most $\gamma^K\Vmax$, as $\psi_K$ takes values in an interval of length $\Vmax$. Finally, since rewards lie in $[-b,b]$, $\abs{J(\pi)-J_K(\pi)}\le b\sum_{t\ge K}\gamma^t=\gamma^KbH=\gamma^K\Vmax/2$ for every $\pi$. Applying this to $\pistar$ and $\bar\pi_K$, and recalling $\Jstar=J(\pistar)$,
\[
\Jstar-J(\bar\pi_K)=\underbrace{J(\pistar)-J_K(\pistar)}_{\le\,\gamma^K\Vmax/2}+J_K(\pistar)-J_K(\bar\pi_K)+\underbrace{J_K(\bar\pi_K)-J(\bar\pi_K)}_{\le\,\gamma^K\Vmax/2}\ \le\ J_K(\pistar)-J_K(\bar\pi_K)+\gamma^K\Vmax ,
\]
which, with the bound on $J_K(\pistar)-J_K(\bar\pi_K)$ obtained above, gives the claim.
\end{proof}

\begin{proof}[Proof of \cref{prop:reverse}]
\cref{thm:reverse} is stated for rewards in $[-b,b]$ and functions with values in $[-\Vmax/2,\Vmax/2]$, whereas \cref{sec:background} has rewards in $[0,\Rmax]$ and $\cF\subseteq[0,\Vmax]^{\cS\times\cA}$. The two settings differ by the shift of \cref{lem:shift} with $b=\Rmax/2$, which changes neither the greedy policies of the iterates of FQI, nor $\Jstar-J(\pi)$ for any policy $\pi$, nor the concentrability coefficient, nor, by the identity $\cT_{M'}(f+bH)=\cT_Mf+bH$ in its proof, the regression errors $\epsilon_k=f_k-\cT f_{k-1}$. \cref{thm:reverse} therefore applies to the iterates of FQI in the setting of \cref{sec:background}. Under \cref{assu:completeness} and finite $\cF$, the regression bound \cref{eq:regression_upper} \citep{chen2019} holds simultaneously for all $k$ with probability $1-\delta$, and on this event
\begin{equation}
\label{eq:app_reverse_rate}
2\sqrt C\,H\max_{k\le K}\nrm{\epsilon_k}_{2,\mu}\ \le\ 2\sqrt C\,H\Vmax\sqrt{\frac{56\ln(\abs\cF^2/\delta)}{3n}}\ \le\ \tfrac12\veps\Vmax
\quad\text{when}\quad n\ \ge\ \frac{896}{3}\cdot\frac{CH^2\ln(\abs\cF^2/\delta)}{\veps^2},
\end{equation}
and $2\gamma^K\Vmax\le2e^{-K/H}\Vmax\le\tfrac12\veps\Vmax$ for $K\ge H\ln(4/\veps)$. By \cref{thm:reverse}, $\Jstar-J(\bar\pi_K)\le\veps\Vmax$. These are the conditions of \cref{prop:reverse} with explicit constants.
\end{proof}

In what follows, we show that the reverse-order policy only loses $\Theta(\nu H)$ on the cycle of $\fqiM$ (\cref{app:reverse_tight}), and compare it with the last-iterate output on the instance of \cref{thm:fqi} (\cref{app:reverse_proof}).

\subsection{The Bound on \texorpdfstring{$\fqiM$}{M-fqi} is Tight}
\label{app:reverse_tight}

\begin{proposition}[The linear factor is attained on $\fqiM$]
\label{prop:reverse_tight}
Consider FQI with the class $\cF_c$ from any $f_0\in\cF_c$, on $\cE_n$. Let $k_0\le2H$ be the first $k\ge1$ with $f_k\in\{h_0,h_1\}$, and for $K\ge k_0$ let $m\ldef K-k_0+1$ be the number of initial steps at which $\bar\pi_K$ plays the greedy policy of a cycle function. Then, for every choice of actions after time $K-1$,
\[
\tfrac12\gamma B+\tfrac{\nu H}4\bigl(1+\gamma-2\gamma^m\bigr)\ \le\ \Jstar-J(\bar\pi_K)\ \le\ \tfrac12\gamma B+\tfrac{\nu H}4\bigl(1+\gamma-2\gamma^m\bigr)+\gamma^{m+1}BH,
\]
while $\nrm{\epsilon_k}_{2,\mu}<\nu$ for every $k\le K$ with $f_{k-1},f_k\in\{h_0,h_1\}$. In particular, $\tfrac7{48}\nu H\le\Jstar-J(\bar\pi_K)\le\tfrac34\nu H+\tfrac12\gamma^m\nu H^2$. If $f_0$ is a cycle function, then $k_0=1$ and $m=K$.
\end{proposition}

\begin{proof}
On $\cE_n$, the iterates reach $\{h_0,h_1\}$ within $2H$ steps and alternate between the cycle functions thereafter (\cref{lem:fqi_cycle}), thus $k_0\le2H$ and $f_k\in\{h_0,h_1\}$ for every $k\ge k_0$; if $f_0$ is a cycle function then so is $f_1$, and $k_0=1$. The policy $\bar\pi_K$ plays $\pi_{f_{K-t}}$ at time $t$, which is the greedy policy of a cycle function for $t\le K-k_0$, that is, for the first $m$ steps. Let $f_K=h_p$, so that $\bar\pi_K$ plays $\pi_p$ at even times and $\pi_{1-p}$ at odd times $t<m$. Each of the two policies stays at its trap and moves at its carrier (\cref{lem:decision}(i)), and $s_p$ is the trap of $h_p$ and the carrier of $h_{1-p}$. Hence from $s_p$, the first action is \textit{stay}, with reward $-\gamma B$, and thereafter the policy in use is always at its carrier, thus every step $1\le t<m$ is \textit{move} with reward $-\zeta/2$. From $s_{1-p}$, every step $t<m$ is a \textit{move}. The cost $\gamma B$ is thus paid at most once during these steps, whereas the stationary policy pays it at every step.

All rewards are nonpositive and $\Jstar=0$, thus the loss is at least the cost of the first $m$ steps. The rewards on the decision component lie in $[-\gamma B,0]$, as $\gamma B\ge\zeta/2$ by the bound on $\gamma BH$ in the proof of \cref{lem:decision}(ii). The loss therefore exceeds this cost by at most $\gamma B\sum_{t\ge m}\gamma^t=\gamma^{m+1}BH$, whatever the later actions are, and $\gamma^{m+1}BH\le\gamma^mDH=\tfrac12\gamma^m\nu H^2$, as $\gamma B\le D=\tfrac{\nu H}2$. Averaging the two trajectories over $d_0$, and using $\zeta=\nu$ and $\sum_{t<m}\gamma^t=(1-\gamma^m)H$, the cost of the first $m$ steps is
\[
\tfrac12\Bigl(\gamma B+\tfrac\nu2\sum_{t=1}^{m-1}\gamma^t\Bigr)+\tfrac12\Bigl(\tfrac\nu2\sum_{t=0}^{m-1}\gamma^t\Bigr)
=\tfrac12\gamma B+\tfrac{\nu H}4\bigl(1+\gamma-2\gamma^m\bigr).
\]
It is at least $\tfrac12\gamma B\ge\tfrac7{48}\nu H$, by the same bound on $\gamma BH$, and at most $\tfrac12D+\tfrac{\nu H}2=\tfrac34\nu H$. For the regression error, let $f_{k-1}$ and $f_k$ be cycle functions, so that $f_k$ is fitted to the update of the other one. By \cref{eq:cycle_identity,eq:anchor_values,eq:anchor_backup}, $\epsilon_k$ thus equals $\nu$ at the carrier cell of $f_k$ and at $x$, and vanishes elsewhere. These have $\mu$-mass $\tfrac1{18}$ and $\tfrac12$ by \cref{eq:fqi_mu}, thus $\nrm{\epsilon_k}_{2,\mu}^2=\bigl(\tfrac12+\tfrac1{18}\bigr)\nu^2<\nu^2$.
\end{proof}

\subsection{Comparison on the Instance of \texorpdfstring{\cref{thm:fqi}}{Theorem \ref{thm:fqi}}}
\label{app:reverse_proof}

We prove \cref{cor:reverse_fqi}, which compares the two outputs on the same iterates.

\begin{proof}[Proof of \cref{cor:reverse_fqi}]
For \cref{cor:reverse_fqi}(1), we check the hypotheses of \cref{thm:reverse} on $(\fqiM,\mu,\cF_c)$. Rewards lie in $[-b,b]$ and $C\le18$ by \cref{lem:instance}. Every $f\in\cF_c$ takes values in $[-\Vmax/2,\Vmax/2]=[-bH,bH]$, since its anchor values are $0$, $\pm bH$ or $\nu\le bH$, and its entries on $\cX_d$ lie in $[-\gamma B,D]\subseteq[-b,b]$ by \cref{tab:h_vals,eq:app_closure,eq:app_ramp_g} and the ordering in the proof of \cref{lem:ramp_structure}(ii), as $D=10\veps b\le b$. The guarantee (\cref{eq:app_reverse_rate}) thus applies with $C\le18$. Since $\abs{\cF_c}\le(\kstar+1)(\mstar+2)\le2H^2$ by \cref{lem:ramp_structure}(iii), we have $\ln(\abs{\cF_c}^2/\delta)\le5\ln(H/\delta)$, and $\bar\pi_K$ is $\veps\Vmax$-optimal with probability at least $1-\delta$ whenever
\[
K\ \ge\ H\ln(4/\veps)\qquad\text{and}\qquad n\ \ge\ 26880\,\frac{H^2\ln(H/\delta)}{\veps^2}.
\]
For \cref{cor:reverse_fqi}(2), apply \cref{prop:reverse_tight} with $\nu=\veps\Vmax/(c_0H^2)=10\veps\Vmax/H^2$. On $\cE_n$, $k_0\le2H$, thus $m\ge K-2H+1\ge1$ for every $K\ge2H$, and for every choice of the actions after time $K-1$,
\[
\Jstar-J(\bar\pi_K)\ \ge\ \tfrac7{48}\nu H=\tfrac{35}{24}\cdot\frac{\veps\Vmax}H .
\]
For $K\ge2H+H\ln H$ we have $m\ge H\ln H$, thus $\gamma^m\le e^{-m/H}\le1/H$ and
\[
\Jstar-J(\bar\pi_K)\ \le\ \tfrac34\nu H+\tfrac12\gamma^m\nu H^2\ \le\ \tfrac54\nu H=\tfrac{25}2\cdot\frac{\veps\Vmax}H .
\]
On the same event, $\Jstar-J(\pi_K)>c_0\nu H^2=\veps\Vmax$ by \cref{eq:cycle_loss}, a factor of order $H$ more.
\end{proof}
\end{document}